\documentclass[10pt,twocolumn,letterpaper]{article}

\usepackage{arxiv}
\usepackage{bm}
\usepackage{tabularx,multirow,makecell,array}
\usepackage{ragged2e}
\usepackage{xurl}
\usepackage{pifont}
\usepackage{colortbl}

\newcolumntype{P}[1]{>{\RaggedRight\arraybackslash}p{#1}}
\newcolumntype{Y}{>{\RaggedRight\arraybackslash}X}
\definecolor{pilotteal}{HTML}{178A9A}
\newcommand{\ours}{\texorpdfstring{\pilotGradient{\pilotFont EventPilot}}{EventPilot}\xspace}
\pdfmapline{+exo2bi Exo2-BlackItalic <fonts/exo2-t1.enc <fonts/Exo2-BlackItalic.ttf}
\DeclareFontFamily{T1}{pilotexo}{}
\DeclareFontShape{T1}{pilotexo}{m}{it}{<-> s*[0.95] fonts/exo2bi}{}
\newcommand{\pilotFont}{\fontencoding{T1}\fontfamily{pilotexo}\fontseries{m}\fontshape{it}\selectfont}
\usepackage{tikz}
\definecolor{pilotA}{HTML}{0FA9B5}
\definecolor{pilotB}{HTML}{1583C4}
\definecolor{pilotC}{HTML}{3A5BCB}
\newsavebox{\pilotTextBox}
\newsavebox{\pilotShadeBox}
\DeclareRobustCommand{\pilotGradient}[1]{%
  \begingroup
  \sbox{\pilotTextBox}{#1}%
  \leavevmode
  \sbox{\pilotShadeBox}{%
    \pdfliteral page{q 7 Tr}%
    \rlap{\usebox{\pilotTextBox}}%
    \pdfliteral page{0 Tr}%
    \tikz[baseline=0pt,inner sep=0pt,outer sep=0pt]{%
      \path[use as bounding box] (0,{-\dp\pilotTextBox}) rectangle ({\wd\pilotTextBox},{\ht\pilotTextBox});
      \shade[left color=pilotA,middle color=pilotB,right color=pilotC]
        (0,{-\dp\pilotTextBox}) rectangle ({\wd\pilotTextBox},{\ht\pilotTextBox});
    }%
    \pdfliteral page{Q}%
  }%
  \pdfxform\pilotShadeBox
  \pdfrefxform\pdflastxform
  \endgroup
}
\newcommand{\oursvlm}{\texorpdfstring{\pilotGradient{\pilotFont EventPilot-VLM}}{EventPilot-VLM}\xspace}

\definecolor{oursrow}{HTML}{E4E0F9}
\definecolor{markerblue}{HTML}{245E7A}
\newcommand{\cnum}[1]{\textcolor{markerblue}{\textsuperscript{#1}}}
\definecolor{tablehead}{HTML}{F2F1FB}%
\definecolor{famA}{HTML}{1FA2B4}
\definecolor{famB}{HTML}{3E7CC9}
\definecolor{famC}{HTML}{38A17F}
\definecolor{famD}{HTML}{EE9124}
\definecolor{famE}{HTML}{E9806E}
\definecolor{famF}{HTML}{D9648F}
\newcommand{\famnum}[2]{\textsuperscript{\textbf{\textcolor{#1}{#2}}}}
\newcommand{\familymark}[2]{\tikz[baseline=-0.62ex]{\node[circle,fill=#1,text=white,inner sep=0pt,minimum size=1.08em,font=\scriptsize\pilotFont]{#2};}}
\newcommand{\familypara}[4]{\par\addvspace{1.5pt}\noindent\familymark{#1}{#2}\,\textbf{\textit{#3.}} #4\par}

\definecolor{tablestripe}{HTML}{FAF9FE}%
\definecolor{chipE}{HTML}{8E74D8}\definecolor{chipF}{HTML}{8DB8E8}\definecolor{chipV}{HTML}{64A6E2}
\definecolor{chipR}{HTML}{5F84C4}\definecolor{chipS}{HTML}{B2A4E4}
\definecolor{tagLLM}{HTML}{A0479B}\definecolor{tagDet}{HTML}{7A64A8}\definecolor{tagGT}{HTML}{2F6FB8}
\definecolor{tagJudge}{HTML}{A0479B}\definecolor{tagExact}{HTML}{2F6FB8}\definecolor{tagGen}{HTML}{6A6D85}\definecolor{tagDrive}{HTML}{4B4FC4}
\newcommand{\bchip}[2]{{\setlength{\fboxsep}{1.2pt}\colorbox{#1}{\textcolor{white}{\scriptsize\sffamily\bfseries\makebox[6.5pt]{\strut #2}}}}}
\newcommand{\btag}[2]{{\setlength{\fboxsep}{1.2pt}\colorbox{#1!13}{\textcolor{#1}{\scriptsize\sffamily\bfseries\strut #2}}}}
\newcommand{\inE}{\bchip{chipE}{E}}\newcommand{\inF}{\bchip{chipF}{F}}\newcommand{\inV}{\bchip{chipV}{V}}
\newcommand{\srcR}{\bchip{chipR}{R}}\newcommand{\srcS}{\bchip{chipS}{S}}

\usepackage{fontawesome5}
\newcommand{\ichip}[2]{{\setlength{\fboxsep}{1.2pt}\colorbox{#1}{\textcolor{white}{\makebox[6.5pt]{\vphantom{E}\tiny #2}}}}}
\newcommand{\iLLM}{\ichip{tagLLM}{\faRobot}}\newcommand{\iDet}{\ichip{tagDet}{\faCrosshairs}}\newcommand{\iGT}{\ichip{tagGT}{\faRuler}}
\newcommand{\iJudge}{\ichip{tagJudge!80!black}{\faBalanceScale}}\newcommand{\iExact}{\ichip{tagExact}{\faBullseye}}
\newcommand{\byes}{\textcolor{tabaccent!75!white}{\cmark}}
\newcommand{\bno}{\textcolor{black!28}{\xmark}}

\newcommand{\rev}[1]{#1}%
\newcommand{\revnew}[1]{#1}%

\newcommand{\figplaceholder}[2]{%
  \fbox{\parbox[c][#2][c]{0.97\linewidth}{\centering\small\color{red}#1}}}

\newcommand{\R}{\mathbb{R}}
\newcommand{\cmark}{\ding{51}}
\newcommand{\xmark}{\ding{55}}

\definecolor{tabaccent}{HTML}{4F4FC4}
\colorlet{tabhead}{tabaccent!7!white}
\newcolumntype{C}{>{\centering\arraybackslash}X}
\colorlet{tabgroup}{tabaccent!4!white}
\definecolor{oursvar}{HTML}{F1EFFC}
\definecolor{catGen}{HTML}{2F6FB8}
\definecolor{catDrive}{HTML}{4B4FC4}
\definecolor{catEvent}{HTML}{7A4AC0}
\definecolor{catNeutral}{HTML}{4A4E7A}
\newcommand{\rhead}[1]{\mbox{\fontsize{7.5}{9}\selectfont\sffamily\bfseries #1}}
\newcommand{\rgrp}[1]{\mbox{\fontsize{7.5}{9}\selectfont\sffamily\itshape #1}}
\newcommand{\tabcat}[3]{\rowcolor{tabgroup}\multicolumn{#1}{@{}l}{\textcolor{#2}{\textbf{\textit{#3}}}}\\}
\newcommand{\best}[1]{\textbf{#1}}
\newcommand{\second}[1]{\underline{\textit{#1}}}

\definecolor{linkblue}{rgb}{0.21,0.49,0.74}
\usepackage[breaklinks,colorlinks,allcolors=linkblue]{hyperref}

\newcommand{\famhead}[3]{\par\addvspace{4pt}\noindent\familymark{#1}{#2}\,\textbf{\textcolor{#1!80!black}{#3.}}\hspace{0.35em}\ignorespaces}
\newcommand{\qtype}[2]{\par\noindent\textcolor{#1}{\rule[0.12ex]{0.5em}{0.5em}}\hspace{0.35em}\textit{#2.}\hspace{0.15em}}

\title{\ours: Event Cameras for Dynamic Driving Reasoning and Planning}

\author{%
Dongyue Lu$^{1,2}$ \quad
Guian Fang$^{1}$ \quad
Ao Liang$^{1}$ \quad
Wei Chow$^{1}$ \\
Lingdong Kong$^{1,3}$ \quad
Camille Simon Chane$^{4}$ \quad
Wei Tsang Ooi$^{1,2}$ \\[6pt]
\normalsize $^{1}$National University of Singapore \quad $^{2}$IPAL, CNRS IRL 2955, Singapore \quad $^{3}$CNRS@CREATE \\
\normalsize $^{4}$ETIS UMR 8051, CY Cergy Paris University, ENSEA, CNRS, France \\[6pt]
\normalsize \faGlobe~\href{https://eventpilot-drive.github.io/}{Project Page} \quad
\faGithub~\href{https://github.com/DylanOrange/EventPilot}{Code} \quad
\faDatabase~\href{https://huggingface.co/datasets/dylanorange/EventPilot}{Dataset}
}

\begin{document}
\addtocontents{toc}{\protect\setcounter{tocdepth}{-1}}
\twocolumn[{%
\renewcommand\twocolumn[1][]{#1}%
\maketitle
\begin{center}
\captionsetup{type=figure}
\includegraphics[width=\linewidth]{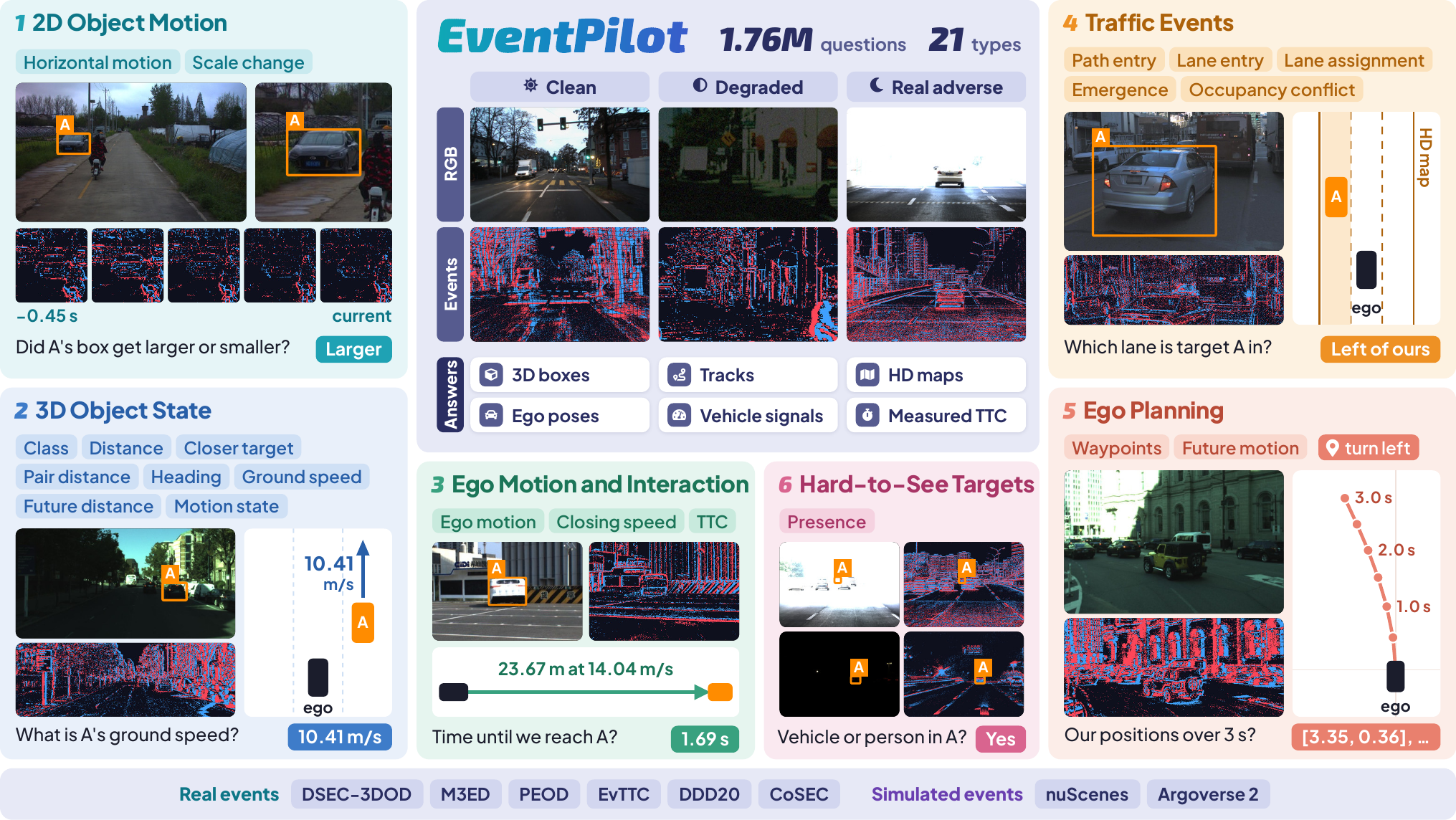}
\captionof{figure}{\textbf{Overview of \ours.} \rev{Six question families follow the driving loop, shown with real samples, marked targets, and answers. Questions are tested on clean, degraded, and real adverse frames, and answers are computed from ground truth; top views are schematic.}}
\label{fig:teaser}
\end{center}
}]

\begin{abstract}
Driving decisions are governed by how agents and the ego vehicle move and how the scene evolves. Event cameras capture these dynamics with microsecond latency and high dynamic range, even at night and under glare, where frames degrade. Existing event-language data, however, focus on scene content and coarse motion categories, cover few scenes and adverse conditions, and derive their answers from RGB frames via language models, so their questions are biased toward frame-visible content and offer limited evidence on the role of events in motion reasoning and planning. We present \ours, a large-scale benchmark for \textbf{dynamic driving reasoning and planning} with events \revnew{grounded solely in physical and geometric truth. Across eight real and simulated driving datasets, its 1.76M question-answer pairs over 21 types query metric motion, closing speed, time-to-collision, and future trajectories under matched clean, degraded, and real adverse frames. Built on this benchmark, \oursvlm integrates events into a pretrained VLM through \textbf{gated local event injection}, binding fine-grained motion to its corresponding image region while preserving pretrained visual semantics and token layout, alongside compact \textbf{global temporal tokens} for scene-level dynamics, enabling \textbf{single-stage training} with no separate alignment. Our model achieves state-of-the-art performance across all conditions over general, driving, and event-based VLMs. Compared against an identical RGB-only model, events yield substantial gains on degraded frames, real adverse scenes, and barely visible targets, while lowering open-loop planning error without ego status, showing that event streams recover both agent and ego dynamics where frames fail.}
\end{abstract}

\section{Introduction}
\label{sec:intro}

Vision-language models (VLMs) have emerged as a unifying paradigm for driving intelligence, coupling perception, reasoning, and planning through language~\cite{sima2024drivelm,tian2024drivevlm,hwang2024emma,zhou2025opendrivevla,liang2026worldlens}.
Short-horizon driving decisions are governed by how a scene evolves: whether a parked car has started to move, how rapidly the vehicle ahead is closing in, and whether a pedestrian is about to enter the ego path.
Video VLMs reliably capture scene content and coarse events, yet their perception of fine-grained motion remains limited: current models attain low accuracy on motion-level questions~\cite{hong2025motionbench} and fail to reliably distinguish clips that differ only in speed, magnitude, or direction~\cite{bhatia2026motionblind}.
Event cameras register such motion directly, reporting per-pixel brightness changes asynchronously with microsecond resolution, high dynamic range, and no exposure-induced blur~\cite{gallego2020event}, which renders them a natural complement to RGB under the fast motion, darkness, and glare of real driving~\cite{gehrig2021dsec,gehrig2024low}.

Recent work has introduced these sensors into vision-language models, ranging from general event-language models~\cite{liu2025eventgpt,li2025eventvl} and frame-event fusion~\cite{zhou2025llafea,liu2026revlm} to driving-specific grounding and question answering~\cite{kong2025talk2event,tao2026drivexqa,lu2026eventdrive}.
Nevertheless, several gaps remain.
\cnum{1}\textbf{Limited driving dynamics:} existing driving data emphasize scene content and motion categories, whereas metric motion quantities that directly inform decisions, such as the speed of a target, its closing rate, and its time to reach the ego vehicle, remain scarce, and the available data cover few scenes and sensors.
\cnum{2}\textbf{Frame-biased supervision:} since most answers are derived from RGB frames by language models and adverse conditions are underrepresented, the questions favor what frames already reveal and provide limited evidence for the contribution of events.
\cnum{3}\textbf{Decoupled event interface:} most models encode events as a separate stream, through dedicated tokens or a cross-attention branch~\cite{liu2025eventgpt,li2025eventvl,zhou2025llafea,lu2026eventdrive}, leaving the language model to associate each motion with its object, while aligning this new modality with language requires multi-stage training on event-text data~\cite{liu2025eventgpt,liu2026revlm,lu2026eventdrive}.

\revnew{To address these gaps, we present \ours, a large-scale benchmark and model suite for \textbf{dynamic reasoning and planning} with events in driving.
To capture fine-grained dynamics at scale, it organizes $1.76$M question-answer pairs over 21 types into six driving-loop families: \famnum{famA}{1}\textit{2D Object Motion}, \famnum{famB}{2}\textit{3D Object State}, \famnum{famC}{3}\textit{Ego Motion and Interaction}, \famnum{famD}{4}\textit{Traffic Events}, \famnum{famE}{5}\textit{Ego Planning}, and \famnum{famF}{6}\textit{Hard-to-See Targets}, more than $3.7\times$ larger than prior driving event benchmarks.
To eliminate frame-biased supervision, every answer is computed deterministically from geometric and physical ground truth across six real and two simulated datasets, with matched clean, degraded, and real adverse evaluations.
To move beyond decoupled event streams and multi-stage alignment, \oursvlm couples events with the current frame at two complementary scales.
\textbf{Gated local event injection} enriches each spatial visual token with motion from the same scene region so the language model reads appearance and dynamics together, while \textbf{global temporal tokens} encode coherent view-wide motion such as ego braking and turning.
Because event cues enter directly through the pretrained visual representations, a \textbf{single training stage} adapts the model across all tasks with no separate event-language pretraining.}

\revnew{Across all conditions, our model sets a new state of the art over general, driving, and event-based VLMs, with even its event-only variant outperforming every external baseline and surpassing our RGB-only counterpart on degraded and real adverse frames.
Against an identical RGB-only model, event gains appear even on clear frames and widen steadily as frames degrade or targets fade from view, demonstrating that event streams supply high-frequency motion cues critical for dynamic driving reasoning, especially under harsh visibility.
Conditioned solely on a navigation command without ego status, our planner outperforms all retrained planners across every dataset and condition, showing that ego motion can be recovered from events and offering a strong starting point for event-driven planning.}

In summary, our main contributions are as follows:
\begin{itemize}[leftmargin=*,itemsep=1pt,topsep=2pt]
    \item \revnew{We introduce \ours, a $1.76$M-pair benchmark for \textbf{dynamic reasoning and planning} over 21 types and eight datasets, grounded purely in physical truth with matched clean, degraded, and real adverse evaluations.}
    \item \revnew{We propose \oursvlm, which couples localized event motion with pretrained visual tokens via \textbf{gated local event injection} alongside \textbf{global temporal tokens}, enabling alignment-free \textbf{single-stage training} and real-time planning via a lightweight waypoint head.}
    \item \revnew{Our model achieves state-of-the-art performance across all imaging conditions, and controlled RGB-only comparisons demonstrate strong event gains in both dynamic motion reasoning under harsh visibility and open-loop planning without ego status.}
\end{itemize}

\section{Related Work}
\label{sec:related}

\begin{table}[t]
\centering
\caption{\textbf{Comparison with event-language benchmarks.} Inputs: \inE\ events, \inF\ one or \inV\ several RGB frames. Events: \srcR\ recorded, \srcS\ simulated. Labels from \iLLM\ a language model, \iDet\ a detector, or \iGT\ ground truth. Scoring: \iJudge\ language-model judge, \iExact\ accuracy or error. Questions: \textsuperscript{1}\textit{metric geometry}, \textsuperscript{2}\textit{metric motion}, \textsuperscript{3}\textit{agent prediction}, \textsuperscript{4}\textit{ego trajectory}, \textsuperscript{5}\textit{adverse scenes}.}
\label{tab:comparison}
\setlength{\tabcolsep}{1.6pt}
\renewcommand{\arraystretch}{1.1}
\footnotesize
\renewcommand{\btag}[2]{{\setlength{\fboxsep}{0.7pt}\colorbox{#1!13}{\textcolor{#1}{\scriptsize\sffamily\bfseries\strut #2}}}}%
\begin{tabularx}{\linewidth}{@{}l l l l l *{5}{>{\centering\arraybackslash}X} r@{}}
\toprule
\rowcolor{tablehead}
\multicolumn{5}{c}{\rgrp{Benchmark setup}} & \multicolumn{5}{c}{\rgrp{Questions}} & \\
\cmidrule(lr){1-5}\cmidrule(lr){6-10}
\rowcolor{tablehead}
\rhead{Benchmark} & \rhead{Input} & \rhead{Events} & \rhead{Labels} & \rhead{Score} & \rhead{1} & \rhead{2} & \rhead{3} & \rhead{4} & \rhead{5} & \rhead{\#QA} \\
\midrule
EventGPT~\cite{liu2025eventgpt} & \inE & \srcR\,\srcS & \iLLM & \iJudge & \bno & \bno & \bno & \bno & \bno & $1.1$M \\
\rowcolor{tablestripe}
EventVL~\cite{li2025eventvl} & \inE\,\inF & \srcR & \iLLM & \iJudge & \bno & \bno & \bno & \bno & \bno & $1.4$M \\
LLaFEA~\cite{zhou2025llafea} & \inE\,\inV & \srcR\,\srcS & \iLLM\,\iDet & \iJudge & \bno & \bno & \bno & \bno & \byes & $3.3$M \\
\rowcolor{tablestripe}
EventBench~\cite{liu2025eventbench} & \inE & \srcR\,\srcS & \iLLM\,\iGT & \iExact & \byes & \bno & \bno & \bno & \bno & $1.4$M \\
EventFlash~\cite{liu2026eventflash} & \inE & \srcR\,\srcS & \iLLM & \iJudge\,\iExact & \bno & \bno & \bno & \bno & \bno & $500$K \\
\rowcolor{tablestripe}
RE-VLM~\cite{liu2026revlm} & \inE\,\inF & \srcR\,\srcS & \iLLM & \iJudge & \bno & \bno & \bno & \bno & \byes & $125$K \\
DriveXQA~\cite{tao2026drivexqa} & \inE\,\inF & \srcS & \iLLM & \iJudge & \byes & \bno & \byes & \bno & \byes & $103$K \\
\rowcolor{tablestripe}
EventDrive~\cite{lu2026eventdrive} & \inE\,\inF & \srcR & \iLLM\,\iGT & \iExact & \bno & \bno & \byes & \byes & \byes & $471$K \\
\midrule
\rowcolor{oursrow}
\ours & \inE\,\inV & \srcR\,\srcS & \iGT & \iExact & \byes & \byes & \byes & \byes & \byes & $1.76$M \\
\bottomrule
\end{tabularx}
\end{table}

\noindent\textbf{Event Sensing for Autonomous Driving.}
Large automotive datasets such as Gen1 and 1Mpx~\cite{perot2020learning}, DSEC, MVSEC~\cite{zhu2018multi}, DDD20~\cite{hu2020ddd20}, and M3ED~\cite{chaney2023m3ed} have enabled event-based object detection~\cite{gehrig2023rvt,schaefer2022aegnn,li2023sodformer,peng2023get,wu2024leod,zubic2024state,peng2024scene}, semantic segmentation~\cite{alonso2019ev,sun2022ess,hamaguchi2023hierarchical,kong2025eventfly}, monocular depth estimation~\cite{hidalgocarrio2020learning,liu2024event}, and end-to-end steering prediction~\cite{maqueda2018event}.
Recurrent backbones retain a memory of past motion, which suits the continuous nature of the stream, and fusion with frames further improves detection under degraded conditions~\cite{tomy2022fusing,zhou2023rgb,cao2024embracing,cao2024chasing}.
Recent datasets target low light and overexposure~\cite{peod} and the time-to-collision of approaching targets~\cite{sun2025evttc}.
E-Deflare removes lens flare from event streams~\cite{han2025edeflare}.
These works address individual perception tasks with dedicated heads, whereas \ours converts their annotations into language questions on scene dynamics for driving reasoning and planning.

\noindent\textbf{Event-Based Motion Estimation.}
Since events register brightness changes as they occur, they have long been exploited to estimate motion at multiple levels.
Optical flow methods recover dense image motion~\cite{gehrig2021eraft,wan2022dceiflow,zhu2018ev,lee2020spike,li2023blinkflow,luo2025learning}, feature trackers follow scene points through the blind time between frames~\cite{gehrig2020eklt,messikommer2023data,zhang2021object,zhang2024frame,wang2024event,apps2025asynchronous}, and motion segmentation separates independently moving objects from ego motion~\cite{mitrokhin2019evimo,zhou2021emsgc,georgoulis2024out}.
Visual odometry recovers camera motion under fast rotation and difficult lighting~\cite{klenk2024devo,zhao2025full,niu2025esvo2}, and recent work forecasts future motion from event sequences~\cite{wu2024emotion}.
These methods produce flow fields, tracks, masks, or poses for a single task, and their motion cues seldom reach high-level reasoning. \rev{We bring such cues into a language model that answers questions on object state, interaction, and planning.}

\noindent\textbf{Vision-Language Models with Events.}
\rev{Driving VLMs answer questions and predict trajectories in text~\cite{qian2024nuscenesqa,chi2025impromptu}, and spatial question answering queries metric quantities derived from 3D annotations~\cite{cheng2024spatialrgpt,stride2025}.
EgoDyn-Bench derives ego-motion questions from vehicle kinematics~\cite{schaefer2026egodyn}.
Early event-language work aligns events with text for recognition and pretraining~\cite{wu2023eventclip,zhou2024eventbind,zhou2024exact,yang2025ezsr,yang2023event,klenk2024masked}, and EventGPT~\cite{liu2025eventgpt}, EventVL~\cite{li2025eventvl}, and EventFlash~\cite{liu2026eventflash} align event streams with language in multiple stages, evaluated by EventBench~\cite{liu2025eventbench}.
LLaFEA~\cite{zhou2025llafea} and RE-VLM~\cite{liu2026revlm} fuse frames and events as separate streams, and E-VLA~\cite{zhai2026evla} extends events to robotic manipulation.
In driving, Talk2Event~\cite{kong2025talk2event} grounds objects from events, DriveXQA~\cite{tao2026drivexqa} studies simulated adverse conditions, and EventDrive~\cite{lu2026eventdrive} addresses perception through planning.
In contrast, \ours derives answers from ground truth and evaluates on real adverse recordings, and our model injects events into the visual tokens and trains in a single stage without separate event-language alignment.}

\section{\ours: A Benchmark for Dynamic Reasoning with Events}
\label{sec:benchmark}

Our benchmark links events to the motion reasoning on which driving decisions rely: it queries how objects and the ego vehicle move, derives every answer from ground truth independent of the frames, and evaluates adverse conditions on real event recordings. \Cref{sec:bench_tasks,sec:bench_labels,sec:bench_protocol} define the questions, data, and evaluation.

\subsection{Question Families along the Driving Loop}
\label{sec:bench_tasks}

Short-horizon driving decisions depend on scene motion, which events capture at three levels: the motion of each object, the motion of the ego vehicle, and targets that remain visible when frames fail.
We therefore organize 21 question types into six families that follow the driving loop and query metric quantities wherever ground truth permits.

\begin{figure*}[t]
\centering
\includegraphics[width=0.98\linewidth]{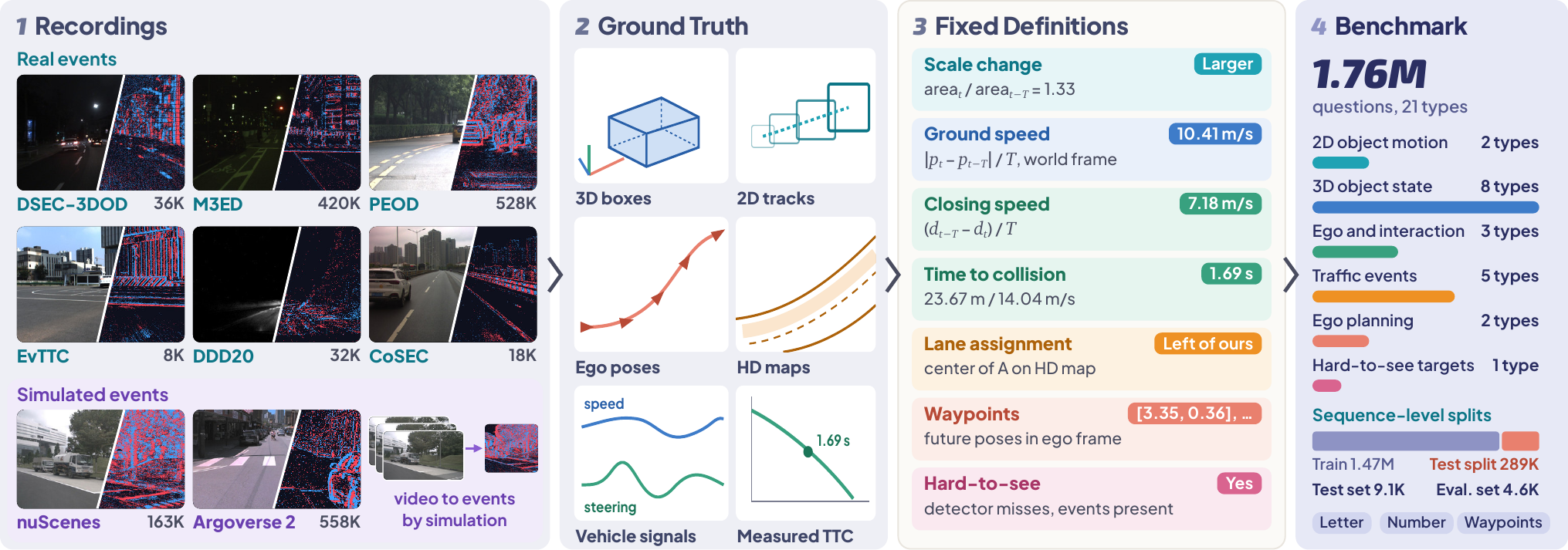}
\caption{\textbf{Data and annotation of \ours.} Real and simulated recordings supply ground truth, which fixed definitions turn into questions and answers. \rev{Examples in the definitions come from real samples.}}
\label{fig:data}
\end{figure*}

\familypara{famA}{1}{2D Object Motion}{Apparent motion is the most direct signal in an event stream. These questions ask how a marked target translates and scales in the image, which requires no 3D ground truth and covers every recording with 2D tracks, including low-light and overexposed scenes.}
\familypara{famB}{2}{3D Object State}{Planning relies on metric quantities, so this family queries the distance, heading, ground speed, and motion state of a target. Distance and heading are estimable from a single frame, whereas ground speed and motion state require temporal observation.}
\familypara{famC}{3}{Ego Motion and Interaction}{Events respond to ego motion across the entire field of view and to the relative motion between the ego vehicle and each target. This family queries the ego speed trend and heading change, the closing speed to a target, and the time-to-collision (TTC).}
\familypara{famD}{4}{Traffic Events}{Many safety-critical situations arise from a change in the relation between a target and the ego path. These questions cover path and lane entry, emergence from occlusion, and conflicts in future occupancy.}
\familypara{famE}{5}{Ego Planning}{Given a navigation command, with or without the ego history, the model predicts future ego positions over three seconds, together with the longitudinal and lateral trend of the future motion.}
\familypara{famF}{6}{Hard-to-See Targets}{Events retain contrast when a frame is underexposed or saturated. This family selects targets that an RGB detector misses but whose box contains event activity, and asks whether a vehicle or a person is present in a marked region.}

\subsection{Data Sources and Ground-Truth Labels}
\label{sec:bench_labels}

As shown in \cref{fig:data}, we cover diverse scenes, sensors, and conditions by combining \textbf{{six real event datasets}}, each contributing the questions its annotations support, with \textbf{{two large-scale driving datasets}} for which events are simulated.
\textsuperscript{1}\textit{DSEC}~\cite{gehrig2021dsec,dsec3dod} and \textsuperscript{2}\textit{M3ED}~\cite{chaney2023m3ed,pi3det} provide metric object state and interaction, \textsuperscript{3}\textit{PEOD}~\cite{peod} provides low-light, overexposed, and fast scenes, \textsuperscript{4}\textit{EvTTC}~\cite{sun2025evttc} provides measured TTC, \textsuperscript{5}\textit{DDD20}~\cite{hu2020ddd20} provides vehicle signals, and \textsuperscript{6}\textit{CoSEC}~\cite{peng2024cosec} provides night recordings.
\textsuperscript{7}\textit{nuScenes}~\cite{caesar2020nuscenes} and \textsuperscript{8}\textit{Argoverse~2}~\cite{wilson2021argoverse2} add scale, full 3D ground truth, and HD maps, with events simulated by v2e~\cite{hu2021v2e} at real sensor rates, while adverse conditions are tested on real events.

To keep answers independent of the frames, each question type follows a {\textit{fixed definition}} that maps ground truth to an answer.
Distances and headings are derived from 3D boxes, speeds from ego-motion-compensated tracks, lane relations from HD maps, and planning targets from ego poses or vehicle signals.
All question types use one text format, answered by an option letter, a number, or waypoints.

\subsection{Condition-Controlled Evaluation}
\label{sec:bench_protocol}

\begin{figure*}[t]
\centering
\includegraphics[width=0.98\linewidth]{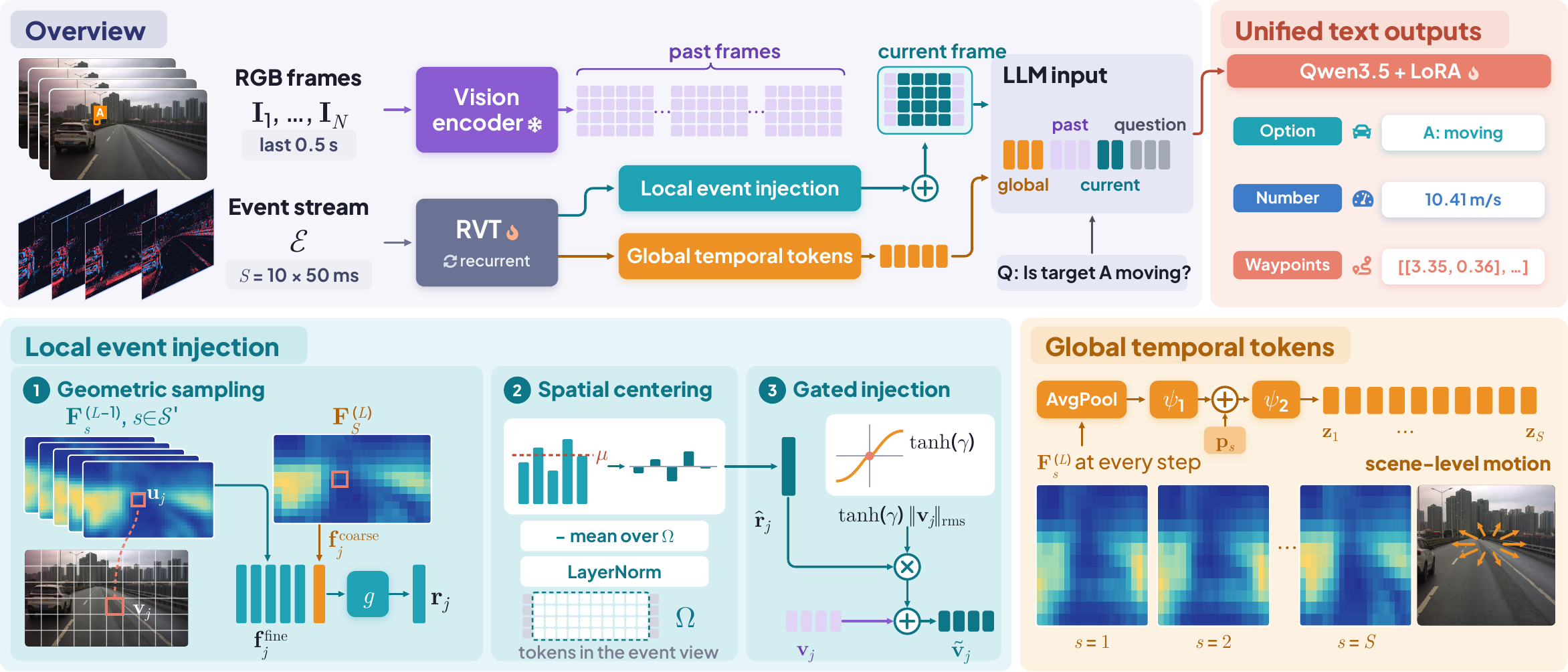}
\caption{\rev{\textbf{Overview of \oursvlm.} Event features feed two branches whose outputs join the visual and question tokens in one sequence for Qwen3.5 (top). Local event injection samples features at the location of each visual token of the current frame, centers them across the frame, and adds them through a zero-initialized gate (bottom left). Global temporal tokens summarize the scene motion at each step in order (bottom right). Feature maps are illustrative.}}
\label{fig:model}
\end{figure*}

\noindent\textbf{Splits and Balanced Test Sets.}
We split the data by sequence, using $1.47$M questions for training and reserving the remaining sequences for evaluation.
These questions are highly imbalanced, with some question types far larger than others and a single answer dominating many types, so plain accuracy would mainly reward the largest types and the most frequent answers.
We therefore sample a \textbf{{test set}} of $9.1$K questions that covers every question type with balanced answers, on which models are compared across the six families.
To reveal where events help under different imaging conditions, we further select the question types with real adverse recordings to form an \textbf{{evaluation set}} of $4.6$K questions in three parts sharing the same question types and answer distribution: \textit{Clean} with ordinary frames, \textit{Real Adverse} with frames captured at night, against the sun, or overexposed, and \textit{Degraded} with synthetic low light, overexposure, or motion blur applied to clean frames.
\rev{With the question mix held fixed, \textit{Degraded} controls the type and severity of degradation, while \textit{Real Adverse} evaluates the same question types under real sensor conditions, enabling a comparison of event gains across imaging conditions.}
Accuracy is averaged over question types, where an option is correct if it matches the label and a number if it lies within its tolerance.

\noindent\textbf{Scale and Coverage.}
As shown in \cref{tab:comparison}, \ours contains $1.76$M question-answer pairs, about 3.7 times the largest existing event-language driving benchmark, comprising $1.04$M questions on real events and $721$K on simulated events.
To our knowledge, it is the first such benchmark to query metric motion, with $93$K ground-speed, $111$K closing-speed, $4.1$K TTC, and $88$K waypoint questions.
\section{\oursvlm: Spatiotemporal\texorpdfstring{\\}{ }Event Grounding}
\label{sec:method}

\rev{We ground the driving reasoning of a VLM in the motion recorded by events.}
Existing event-based VLMs encode events as a separate token stream or cross-attention branch~\cite{liu2025eventgpt,li2025eventvl,zhou2025llafea,lu2026eventdrive}, \rev{leaving the language model to associate motion with objects.}
As shown in \cref{fig:model}, our model instead anchors events in the visual tokens through \textbf{local event injection} and \textbf{global temporal tokens} (\cref{sec:method_injection}), which permits single-stage training (\cref{sec:method_training}).

\subsection{\rev{Where Motion Meets Appearance}}
\label{sec:method_overview}

\noindent\rev{\textbf{Problem Formulation.} At the current time $t$, the model receives $N$ RGB frames $\{I_i\}_{i=1}^{N}$ from a short preceding window, each with its time relative to $t$, the event stream $\mathcal{E}$ over the same window, and a question $q$ whose queried objects are marked by boxes, and generates the answer $a$ as text.
The frames are encoded by the frozen vision encoder of Qwen3.5~\cite{qwen35}, and we denote the visual tokens of the current frame $I_N$ by $\{\mathbf{v}_j\}$.
Following prior work~\cite{gehrig2023rvt,lu2024flexevent}, $\mathcal{E}$ is converted into histograms of $S$ steps, which a pretrained recurrent vision transformer~\cite{gehrig2023rvt} encodes into feature maps $\{\mathbf{F}^{(l)}_s\}_{l=1}^{L}$ that accumulate the motion up to step $s$.}

\noindent\rev{\textbf{Design Principles.} Frames convey the appearance a pretrained VLM understands but degrade under poor exposure, whereas events record motion with little appearance.
\rev{A separate event token sequence leaves the language model to infer which motion belongs to which object, so we follow \textit{scale alignment}: object motion joins the visual token at its location, and only the motion of the whole view, which belongs to no object, enters as a few scene tokens.
Full-strength event features can overwhelm the pretrained tokens, so we follow \textit{pretraining preservation} and add them as bounded residuals starting at zero.
Local event injection realizes both, and global temporal tokens add scene motion.}}

\subsection{Dual-Scale Event Fusion}
\label{sec:method_injection}

Driving dynamics unfold at two scales: agents move independently, while ego maneuvers shift the entire view.

\noindent\textbf{Local Event Injection.}
Since the visual tokens $\mathbf{v}_j$ of the current frame encode the appearance at each location, we enrich each with the events at the same location, \rev{so that each token encodes what is there and how it moves.}

\noindent\textit{(1) Geometric sampling.}
To give each token its own motion history and context, we project the center of $\mathbf{v}_j$ into the event image at $\mathbf{u}_j$ via camera calibration and bilinearly sample two levels.
The finer level $L-1$ is sampled at a set $\mathcal{S}'$ of evenly spaced steps to obtain $\mathbf{F}^{(L-1)}_{\mathcal{S}'}(\mathbf{u}_j)$, which we concatenate into the local motion history $\mathbf{f}^{\mathrm{fine}}_j$, and the coarsest level $L$ at the last step, with a larger receptive field, yields the surrounding motion $\mathbf{f}^{\mathrm{coarse}}_j=\mathbf{F}^{(L)}_S(\mathbf{u}_j)$.
An MLP $g$ fuses the two into the token dimension,
\begin{equation}
\mathbf{r}_j=g\big(\texttt{concat}(\mathbf{f}^{\mathrm{fine}}_j,\mathbf{f}^{\mathrm{coarse}}_j)\big).
\label{eq:sampling}
\end{equation}

\noindent\textit{(2) \rev{Spatial centering}.}
Adding $\mathbf{r}_j$ directly would shift all visual tokens along a common, location-independent direction, whose magnitude can far exceed that of the visual tokens during training.
To retain only what distinguishes one location from another, we subtract the mean over the set $\Omega$ of tokens inside the event image and normalize each token,
\begin{equation}
\hat{\mathbf{r}}_j=\mathtt{LayerNorm}\Big(\mathbf{r}_j-\tfrac{1}{|\Omega|}\textstyle\sum_{k\in\Omega}\mathbf{r}_k\Big).
\label{eq:centering}
\end{equation}

\noindent\textit{(3) Gated injection.}
To preserve the pretrained semantics, we rescale the residual to the magnitude of the corresponding visual token by its root mean square $\lVert\mathbf{v}_j\rVert_{\mathrm{rms}}$ and weight it by $\tanh(\gamma)$ with a learned scalar $\gamma$ initialized to zero,
\begin{equation}
\tilde{\mathbf{v}}_j=\mathbf{v}_j+\tanh(\gamma)\,\lVert\mathbf{v}_j\rVert_{\mathrm{rms}}\,\hat{\mathbf{r}}_j,\qquad j\in\Omega.
\label{eq:injection}
\end{equation}
The event term is thus bounded by the visual token it augments, training is initialized at the pretrained VLM, and each injected token carries the appearance of its location from RGB together with its recent motion from events.

\noindent\textbf{Global Temporal Tokens.}
Ego maneuvers such as turning and braking alter the events coherently across the whole view and over time.
To capture scene-level motion, we average-pool each coarsest map $\mathbf{F}^{(L)}_s$ and project it with a learned step embedding $\mathbf{p}_s$ through an MLP $(\psi_1,\psi_2)$,
\begin{equation}
\mathbf{z}_s=\psi_2\big(\psi_1(\mathtt{AvgPool}(\mathbf{F}^{(L)}_s))+\mathbf{p}_s\big),\qquad s=1,\dots,S.
\label{eq:tokens}
\end{equation}
Prepending $\mathbf{z}_1,\dots,\mathbf{z}_S$ to the frame and question tokens provides the language model with an ordered summary of the scene at minimal sequence overhead.

\begin{table}[t]
\centering
\caption{\textbf{Comparison with existing methods.} Accuracy (\%) on the three parts of the evaluation set and averaged over the six families of the test set (Avg.), per family in the supplement. Inputs: \inV\ RGB frames, \inE\ events. \rev{Best in bold, second best underlined.}}
\label{tab:main_comparison}
\setlength{\tabcolsep}{1.2pt}
\renewcommand{\arraystretch}{1.08}
\small
\begin{tabularx}{\linewidth}{@{}l c CCCC@{}}
\toprule
\rowcolor{tabhead}
 & & \multicolumn{3}{c}{\rgrp{Evaluation set}} & \rgrp{Test set} \\
\rowcolor{tabhead}
\rhead{Method} & \rhead{Input} & \rhead{Clean} & \rhead{Real Adv.} & \rhead{Degr.} & \rhead{Avg.} \\
\midrule
\tabcat{6}{catGen}{General VLMs}
Gemini 3.8 Flash~\cite{gemini38} & \inV & 57.3 & 53.8 & 51.2 & 56.9 \\
GPT-6.1~\cite{gpt61} & \inV & 56.4 & 49.7 & 43.9 & 56.8 \\
Qwen3.5-9B~\cite{qwen35} & \inV & 41.9 & 40.3 & 29.6 & 42.3 \\
Qwen3.8-27B~\cite{qwen38} & \inV & 42.3 & 41.7 & 32.1 & 42.1 \\
Gemma-4-31B~\cite{gemma4} & \inV & 38.6 & 39.5 & 30.6 & 44.7 \\
Muse-Glimmer~\cite{museglimmer} & \inV & 33.5 & 32.7 & 31.8 & 35.8 \\
\midrule
\tabcat{6}{catDrive}{Driving VLMs}
ReCogDrive~\cite{li2025recogdrive} & \inV & 36.7 & 40.2 & 32.4 & 37.1 \\
Qwen-Drive~\cite{zhou2026qwendrive} & \inV & 33.4 & 35.5 & 30.7 & 38.2 \\
MiMo-Embodied~\cite{hao2025mimoembodied} & \inV & 30.1 & 35.5 & 29.8 & 37.1 \\
Alpamayo2~\cite{alpamayo2} & \inV & 27.1 & 30.4 & 26.8 & 33.7 \\
\midrule
\tabcat{6}{catEvent}{Event-based methods}
EventGPT-Plus~\cite{liu2025eventbench} & \inE & 24.1 & 23.9 & 24.3 & 32.2 \\
EvQA~\cite{lou2025evqa} & \inE & 34.5 & 32.7 & 32.4 & 42.8 \\
EvQA~\cite{lou2025evqa} & \inV\,\inE & 39.4 & 41.6 & 28.8 & 44.3 \\
\midrule
\rowcolor{oursvar}
Ours (RGB) & \inV & \second{70.7} & 65.7 & 61.6 & \second{64.8} \\
\rowcolor{oursvar}
Ours (events) & \inE & 69.3 & \second{66.2} & \second{69.0} & 64.4 \\
\rowcolor{oursrow}
\textbf{Ours} & \inV\,\inE & \best{72.6} & \best{71.4} & \best{69.5} & \best{68.4} \\
\bottomrule
\end{tabularx}
\end{table}

\subsection{Single-Stage Joint Training}
\label{sec:method_training}

\rev{Since events reach the language model mainly through the pretrained visual tokens, they require no separate alignment with language.}
We freeze the vision encoder and jointly train the event encoder, both modules, and the low-rank adapters~\cite{hu2022lora} of the language model in a single stage with the next-token loss on the answer, which preserves pretrained knowledge and keeps training simple and efficient.

\noindent\textbf{Type and Answer Balancing.}
Question types differ in size by more than two orders of magnitude and a few answers dominate within each type.
To prevent the model from favoring large types and frequent answers, we sample both question types and answers within each type from flattened frequency distributions.

\noindent\textbf{\rev{Frame Degradation}.}
\rev{Since clear frames dominate training, the model leans on RGB and loses accuracy on degraded frames, while real degraded recordings are scarce.
We therefore degrade some frames with low light, overexposure, or motion blur to make the model rely on events.}

\section{Experiments}
\label{sec:experiments}

\revnew{We first outline our setup in \cref{sec:exp_setup}, then compare \oursvlm against general, driving, and event-based VLMs in \cref{sec:exp_main}, ablate key components in \cref{sec:exp_ablation}, and evaluate open-loop planning in \cref{sec:exp_planning}.}

\begin{figure}[t]
\centering
\includegraphics[width=0.98\linewidth]{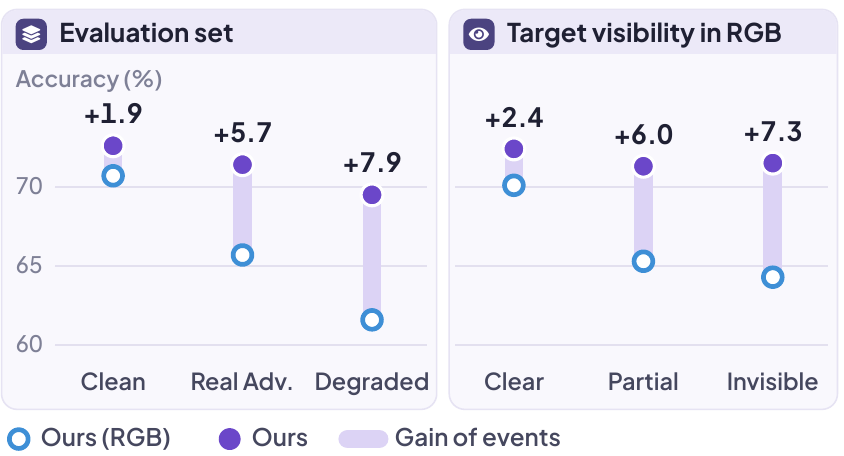}
\caption{\rev{\textbf{Gain of events over frames.} Accuracy (\%) on the three parts of the evaluation set and by target visibility in RGB.}}
\label{fig:gain}
\end{figure}

\begin{table}[t]
\centering
\caption{\textbf{Results on the EventDrive benchmark.} Each task averages its sub-metrics, and other results are from~\cite{lu2026eventdrive}.}
\label{tab:eventdrive}
\setlength{\tabcolsep}{3pt}
\renewcommand{\arraystretch}{1.0}
\footnotesize
\begin{tabularx}{\linewidth}{@{}l CCCCC@{}}
\toprule
\rowcolor{tabhead}
\rhead{Method} & \rhead{Perc.} & \rhead{Und.} & \rhead{Pred.} & \rhead{Plan.} & \rhead{L2 (m)}\,$\downarrow$ \\
\midrule
\tabcat{6}{catGen}{Frame-based}
LLaVA-OV-1.5~\cite{an2025llavaonevision15} & 79.9 & 25.7 & 49.1 & 57.5 & 9.19 \\
InternVL3~\cite{zhu2025internvl3} & 79.8 & 21.1 & 47.8 & 68.2 & 9.84 \\
Qwen2.5-VL~\cite{bai2025qwen25vl} & 72.4 & 57.8 & 45.1 & 63.4 & 8.78 \\
\midrule
\tabcat{6}{catEvent}{Event-based}
EventGPT~\cite{liu2025eventgpt} & 52.9 & 17.5 & 46.6 & 52.5 & 11.42 \\
EventDrive-VLM~\cite{lu2026eventdrive} & 64.0 & 48.5 & 58.5 & 63.6 & 6.89 \\
\rowcolor{oursvar}
Ours (events) & \second{93.9} & 27.1 & \second{74.2} & \second{79.1} & \second{1.62} \\
\midrule
\tabcat{6}{catDrive}{Event + frame}
EventDrive-VLM~\cite{lu2026eventdrive} & 83.7 & \second{70.3} & 65.0 & 74.7 & 3.66 \\
\rowcolor{oursrow}
\textbf{Ours} & \best{96.6} & \best{77.3} & \best{75.2} & \best{84.3} & \best{1.28} \\
\bottomrule
\end{tabularx}
\end{table}

\begin{figure*}[t]
\centering
\includegraphics[width=0.98\linewidth]{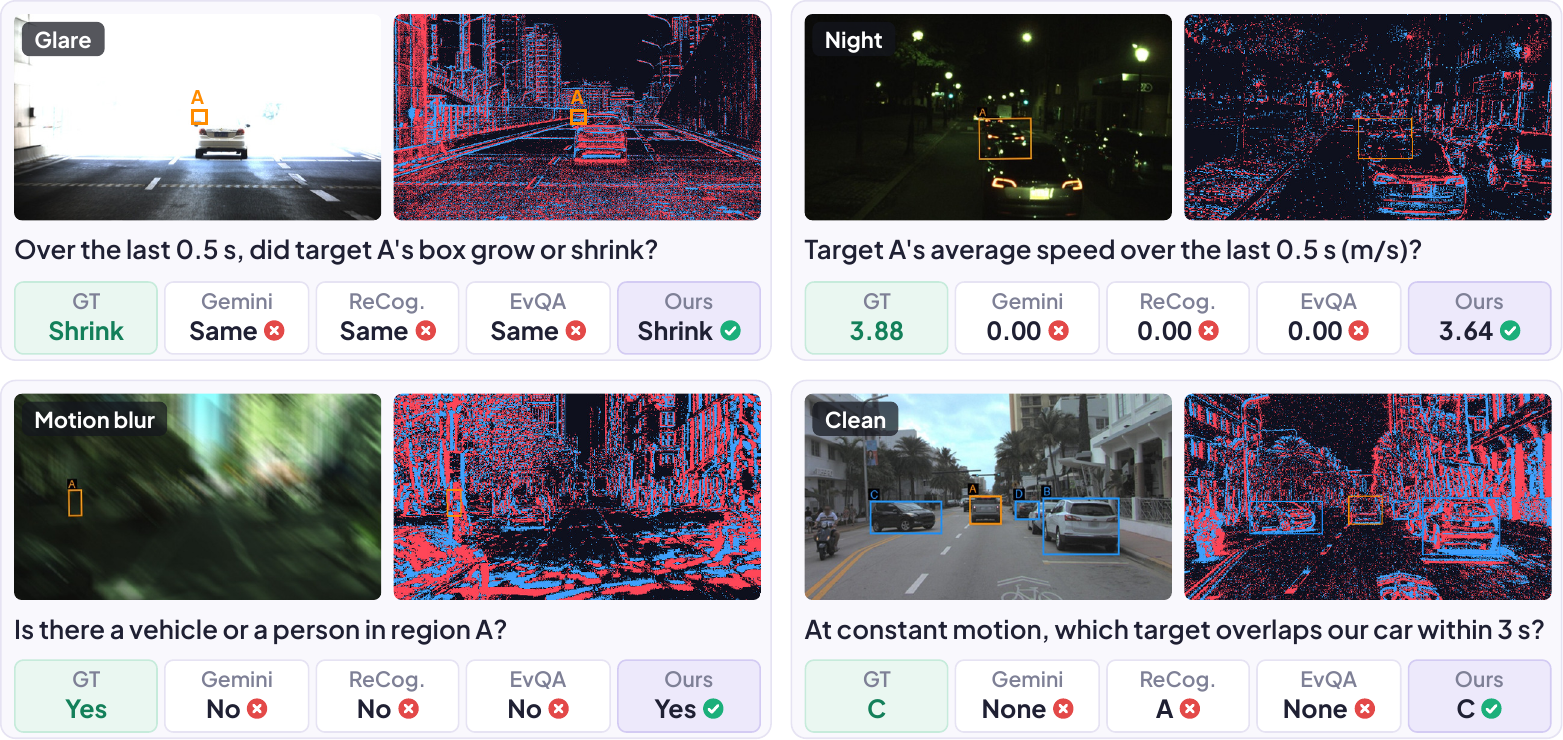}
\caption{\rev{\textbf{Qualitative comparison.} Each card shows the frame, the events, a shortened question with its ground truth (GT), and the answers of Gemini~3.8 Flash, ReCogDrive, EvQA, and Ours.}}
\label{fig:qualitative}
\end{figure*}
\begin{figure}[t]
\centering
\includegraphics[width=0.98\linewidth]{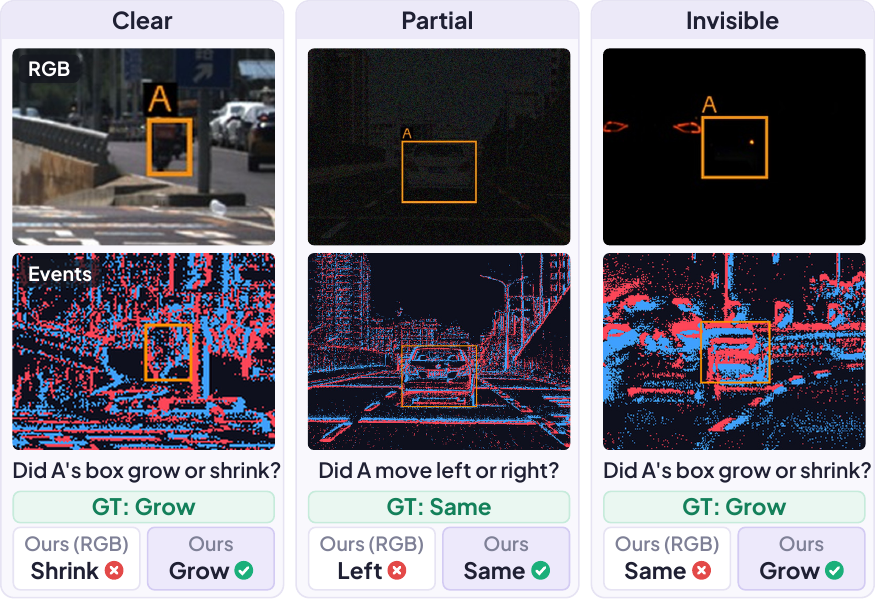}
\caption{\rev{\textbf{Examples at the three visibility levels of \cref{fig:gain}.} Frames and events are cropped around target A.}}
\label{fig:vis_examples}
\end{figure}

\subsection{Experimental Setup}
\label{sec:exp_setup}

\noindent\rev{\textbf{Baselines.} We compare zero-shot with general VLMs, driving VLMs, and \rev{the only open-source event-based VLMs}: EventGPT-Plus~\cite{liu2025eventbench}, which reads only rendered events, and EvQA~\cite{lou2025evqa}, which answers from frames reconstructed by E2VID~\cite{rebecq2019e2vid}. Our RGB-only and event-only variants isolate the role of events, and on EventDrive~\cite{lu2026eventdrive} we fine-tune our model for one epoch and use the official scoring.}

\noindent\rev{\textbf{Implementation Details.} Each question uses $N=4$ frames from the last 0.5\,s and events binned into $S=10$ steps of 50\,ms. The low-rank adapters have rank 64, and training runs for 12,500 steps with AdamW and a cosine schedule, degrading the frames of 30\% of the samples.}

\noindent\rev{\textbf{Planning Evaluation.} We re-split the waypoint and future-motion questions of nuScenes, Argoverse~2, M3ED, and DDD20 by their official splits and train a planning model whose MLP head regresses six waypoints over 3\,s. As the ego status alone yields a low open-loop error~\cite{li2024egostatus}, the prompt provides only a navigation command, requiring the model to infer its own motion, which events record. \revnew{We evaluate average L2 over 1 to 3\,s~\cite{hu2022stp3} against retrained Impromptu-VLA~\cite{chi2025impromptu}, FSDrive~\cite{zeng2025fsdrive}, and PWM~\cite{zhao2025pwm}; see the supplement for details.}}

\subsection{\rev{Comparative Study}}
\label{sec:exp_main}

\noindent\textbf{Comparisons with General and Driving VLMs.} \revnew{As shown in \cref{tab:main_comparison}, our model achieves the highest accuracy under every condition, outperforming the strongest general VLM, Gemini~3.8 Flash, by over 15 points across imaging conditions and 11.5 points on the test average. Driving VLMs score even lower, confirming that static appearance understanding and conventional driving QA do not yield metric motion reasoning.}

\noindent\textbf{Comparisons with Event-Based Methods.} \revnew{Existing open-source event VLMs lag far behind in \cref{tab:main_comparison}. EventGPT-Plus remains near 24\% across all imaging conditions, while EvQA with E2VID-reconstructed frames trails even RGB-only Qwen3.5-9B on Clean and Degraded. Converting asynchronous events into rendered or reconstructed images discards fine-grained dynamics, underscoring the need to encode events natively and ground them in visual tokens.}

\noindent\textbf{Events versus Frames.} \revnew{Comparing our model with Ours (RGB) under identical data isolates the value of events. In \cref{tab:main_comparison}, the event gain rises from +1.9 points on Clean to +7.9 on Degraded, and degrading events alongside frames costs only 1.0 point (see appendix). Even Ours (events) alone outperforms every external baseline and beats Ours (RGB) on adverse and degraded frames. Stratifying by target visibility in \cref{fig:gain} (examples in \cref{fig:vis_examples}), the gain widens from +2.4 on clear to +7.3 on invisible targets, confirming that events supply motion cues frames fail to capture.}

\noindent\textbf{Generalization to EventDrive.}
\label{sec:exp_eventdrive}%
\revnew{Our spatiotemporal representation transfers effectively to external benchmarks. In \cref{tab:eventdrive}, fine-tuning for one epoch on EventDrive~\cite{lu2026eventdrive} outperforms all published methods on every task, surpassing EventDrive-VLM by 7.0 to 12.9 points in accuracy while cutting trajectory L2 error nearly threefold (3.66 to 1.28\,m). Even Ours (events) alone outperforms multimodal EventDrive-VLM on three of four tasks.}

\noindent\revnew{\textbf{Qualitative Assessments.} \Cref{fig:qualitative} highlights scenes where frames lose the target or its motion. Under glare and at night, compared baselines miss changes in target scale or speed, whereas events preserve crisp contours and dynamics so our model answers accurately. Under motion blur, our model detects the smeared target, and on clear frames it resolves crossing interactions that baselines confuse.}

\begin{figure}[t]
\centering
\includegraphics[width=0.98\linewidth]{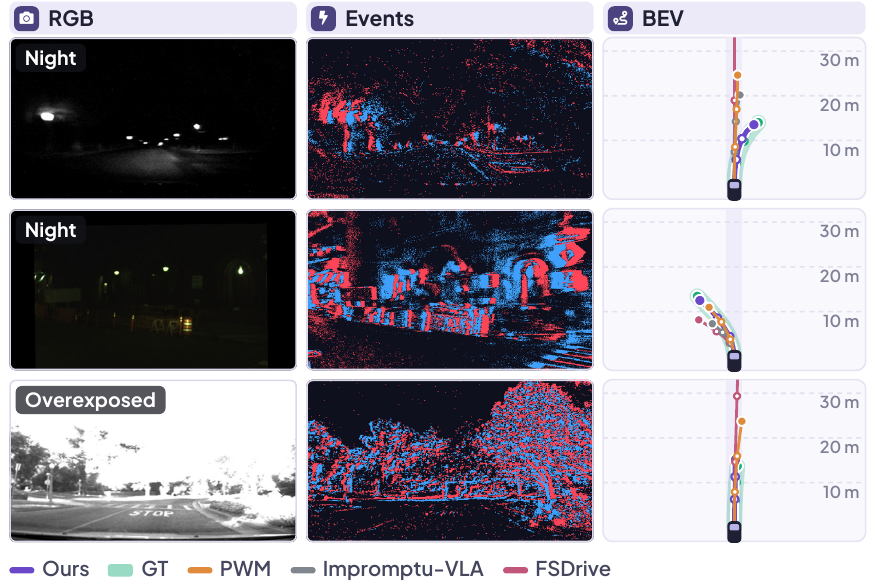}
\caption{\rev{\textbf{Planning results.} Each row shows the frame, the events, and the trajectories in bird's-eye view, for real recordings of DDD20 and M3ED at night and of DDD20 under overexposure.}}
\label{fig:planning_qual}
\end{figure}
\subsection{Ablation Study}
\label{sec:exp_ablation}

\rev{To verify the contribution of each design, we remove or replace one component at a time in \cref{tab:ablation_fusion}, training each variant and our model for half of the schedule.}

\begin{table}[t]
\centering
\caption{\rev{\textbf{Ablations of our model.} Accuracy (\%) on the evaluation set; each row changes one part.}}
\label{tab:ablation_fusion}
\setlength{\tabcolsep}{3pt}
\renewcommand{\arraystretch}{1.0}
\footnotesize
\begin{tabularx}{\linewidth}{@{}l CCC@{}}
\toprule
\rowcolor{tabhead}
\rhead{Variant} & \rhead{Clean} & \rhead{Real Adv.} & \rhead{Degr.} \\
\midrule
\rowcolor{oursrow}
\textbf{Ours} & 67.4 & 65.8 & 62.4 \\
\midrule
\tabcat{4}{catDrive}{Fusion}
\quad w/o local injection & 62.4 & 63.1 & 57.8 \\
\quad \rev{w/ Q-Former } & 66.8 & 60.9 & 58.4 \\
\quad w/o global tokens & 65.6 & 64.8 & 61.5 \\
\quad w/o \rev{centering} \& gate & 51.9 & 49.0 & 50.3 \\
\quad \rev{w/ learned gate} & 64.3 & 66.7 & 62.3 \\
\midrule
\tabcat{4}{catEvent}{Training}
\quad \rev{w/o frame degradation} & 70.2 & 65.0 & 60.5 \\
\quad w/o RVT pretraining & 62.4 & 60.2 & 56.2 \\
\quad \rev{w/o balanced data} & 62.2 & 62.5 & 57.6 \\
\midrule
\tabcat{4}{catGen}{\rev{RGB only}}
\rowcolor{oursvar}
\quad \rev{w/ frame degradation} & 66.1 & 60.6 & 60.0 \\
\rowcolor{oursvar}
\quad \rev{w/o frame degradation} & 61.1 & 59.9 & 53.3 \\
\bottomrule
\end{tabularx}
\end{table}

\noindent\textbf{Analysis of Event Integration.} \revnew{The Fusion block of \cref{tab:ablation_fusion} confirms that spatial grounding into visual tokens drives event robustness. Replacing our dual-scale fusion with a 32-token Q-Former keeps Clean close but drops Real Adverse by 4.9 and Degraded by 4.0 points back to RGB-only levels, proving that decoupled event tokens fail when frames degrade. Removing local injection similarly falls below Ours (RGB) on Clean and Degraded, while removing centering and gating causes a collapse of over 12 points as unscaled residuals corrupt pretrained visual features. Global temporal tokens add steady gains across all parts, and a learned gate lowers the three-part mean, supporting our scalar gate.}

\noindent\textbf{\rev{Events versus Frame Degradation}.} \revnew{We next examine whether training-time frame degradation can substitute for events in \cref{tab:ablation_fusion}. For Ours (RGB), degradation raises synthetic Degraded accuracy (53.3 to 60.0) but lifts Real Adverse by only 0.7 points, showing that augmentation alone fails to generalize to real night and glare. Adding events without degradation already reaches 65.0 on Real Adverse, and combining both maximizes robustness while preserving the overall mean. We degrade frames only, since jointly degrading events performs on par in the supplement.}

\noindent\textbf{\rev{Encoder Pretraining and Data Balancing}.} \revnew{The remaining Training rows of \cref{tab:ablation_fusion} confirm our training recipe. Training RVT from scratch loses 5.0 to 6.2 points, highlighting the value of pretrained spatiotemporal event features, while sampling by raw frequency costs 3.3 to 5.2 points as frequent static categories overwhelm dynamic metric tasks.}

\subsection{Planning}
\label{sec:exp_planning}

\begin{table}[t]
\centering
\caption{\rev{\textbf{Planning results.} Average L2 (m) over 1 to 3\,s as in ST-P3~\cite{hu2022stp3}. Real adverse frames exist only in M3ED and DDD20.}}
\label{tab:planning_nuscenes}
\setlength{\tabcolsep}{1pt}
\renewcommand{\rhead}[1]{\mbox{\fontsize{7}{8.5}\selectfont\sffamily\bfseries #1}}
\renewcommand{\arraystretch}{1.0}
\footnotesize
\begin{tabularx}{\linewidth}{@{}l CCCCC@{}}
\toprule
\rowcolor{tabhead}
\rhead{Frames} & \rhead{Impromptu} & \rhead{FSDrive} & \rhead{PWM} & \rhead{Ours (RGB)} & \rhead{Ours} \\
\midrule
\tabcat{6}{catNeutral}{nuScenes}
\hspace{0.6em}Clean & 2.26 & 2.08 & 0.84 & \cellcolor{oursvar}\second{0.79} & \cellcolor{oursrow}\best{0.73} \\
\hspace{0.6em}Degraded & 4.41 & 6.07 & 3.30 & \cellcolor{oursvar}\second{1.22} & \cellcolor{oursrow}\best{0.87} \\
\midrule
\tabcat{6}{catNeutral}{Argoverse~2}
\hspace{0.6em}Clean & 2.40 & 2.31 & 1.01 & \cellcolor{oursvar}\second{0.94} & \cellcolor{oursrow}\best{0.89} \\
\hspace{0.6em}Degraded & 5.72 & 4.58 & 3.43 & \cellcolor{oursvar}\second{1.44} & \cellcolor{oursrow}\best{1.02} \\
\midrule
\tabcat{6}{catNeutral}{M3ED}
\hspace{0.6em}Clean & 2.25 & 2.86 & \second{0.76} & \cellcolor{oursvar}0.77 & \cellcolor{oursrow}\best{0.73} \\
\hspace{0.6em}Degraded & 3.28 & 4.21 & 1.09 & \cellcolor{oursvar}\second{0.92} & \cellcolor{oursrow}\best{0.81} \\
\hspace{0.6em}Real Adv. & 1.54 & 2.18 & 0.81 & \cellcolor{oursvar}\second{0.62} & \cellcolor{oursrow}\best{0.56} \\
\midrule
\tabcat{6}{catNeutral}{DDD20}
\hspace{0.6em}Clean & 4.73 & 5.11 & \second{4.19} & \cellcolor{oursvar}4.83 & \cellcolor{oursrow}\best{3.83} \\
\hspace{0.6em}Degraded & 10.36 & 10.03 & 9.35 & \cellcolor{oursvar}\second{6.22} & \cellcolor{oursrow}\best{3.53} \\
\hspace{0.6em}Real Adv. & 7.32 & 6.93 & \second{5.32} & \cellcolor{oursvar}5.35 & \cellcolor{oursrow}\best{4.90} \\
\bottomrule
\end{tabularx}
\end{table}

\noindent\revnew{\textbf{Comparison with Retrained Planners.} In \cref{tab:planning_nuscenes}, our planner achieves the lowest L2 error across all ten dataset-condition settings without ego status, while Impromptu-VLA and FSDrive lag far behind. Under degradation, PWM worsens by over $3\times$ on nuScenes and Argoverse~2, whereas our planner remains nearly unchanged. Relative to Ours (RGB), events reduce error in every setting, cutting Degraded error by 29\% on nuScenes and Argoverse~2 and by 43\% on high-speed DDD20 (6.22 to 3.53\,m), showing that ego motion can be recovered directly from events.}

\noindent\textbf{Efficiency.} \revnew{With its lightweight regression head, our planner runs in 161\,ms per sample on a single GPU, $23\times$ faster than autoregressive waypoint decoding (3.8\,s) while adding only 47\,ms over Ours (RGB), making event-augmented planning practical for real-time driving.}

\noindent\revnew{\textbf{Qualitative Results.} \Cref{fig:planning_qual} compares trajectories on real night and overexposed recordings where frames obscure the road. On nighttime curves, baseline planners drift straight or undershoot the turn, and under overexposure PWM and FSDrive continue forward while Impromptu-VLA halts. Our planner tracks the ground truth in all three cases as events preserve road structure and ego motion.}

\section{Conclusion}
\label{sec:conclusion}

We presented \ours, \rev{a large-scale benchmark for dynamic driving reasoning with events and ground-truth answers, and a model} that grounds events in the visual tokens through gated local event injection and global temporal tokens.
\rev{Events are most valuable where frames fail and reduce the planning error without the ego status. We hope our benchmark brings event sensing to the reasoning and planning of autonomous driving.}

\appendix
\setcounter{figure}{0}
\setcounter{table}{0}
\renewcommand{\thefigure}{S\arabic{figure}}
\renewcommand{\thetable}{S\arabic{table}}
\renewcommand{\theHfigure}{S\arabic{figure}}
\renewcommand{\theHtable}{S\arabic{table}}
\renewcommand{\contentsname}{Appendix}
{\small\tableofcontents}
\addtocontents{toc}{\protect\setcounter{tocdepth}{2}}

\section{Benchmark Details}
\label{sec:app_benchmark}

We first establish a unified notation and define all 21 question types in \cref{sec:app_notation,sec:app_definitions}.
We then detail the processing of each source dataset and our calibrated event simulation in \cref{sec:app_sources,sec:app_simulation}.
Next, \cref{sec:app_pipeline,sec:app_filtering} trace how raw recordings are converted into filtered questions, \cref{sec:app_splits} describes the sequence-level splits and evaluation sets, and \cref{sec:app_examples} presents visual examples for every family.

\subsection{Notation}
\label{sec:app_notation}

\newcommand{\aCat}{\ichip{tagDrive}{\faListUl}}\newcommand{\aNum}{\ichip{tagGT}{\faHashtag}}\newcommand{\aTraj}{\ichip{tagLLM}{\faRoute}}
\newcommand{\dtag}[2]{{\setlength{\fboxsep}{1pt}\colorbox{#1!14}{\textcolor{#1!85!black}{\scriptsize\sffamily\bfseries\strut #2}}}}
\newcommand{\dR}[1]{\dtag{chipR}{#1}}\newcommand{\dS}[1]{\dtag{chipE}{#1}}
\newcommand{\famrow}[3]{\rowcolor{tabgroup}\multicolumn{5}{@{}l}{\familymark{#1}{#2}\,\textcolor{#1}{\textbf{\textit{#3}}}}\\}
\begin{table*}[t]
\centering
\caption{\textbf{Question types of \ours.} Each type is anchored at the current time $t$ and computed from the listed ground truth. Answers: \aCat\ options, \aNum\ number, \aTraj\ six waypoints. Sources: \dR{Real} events and \dS{Simulated} events.}
\label{tab:task_taxonomy}
\setlength{\tabcolsep}{4pt}
\renewcommand{\arraystretch}{1.1}
\footnotesize
\begin{tabularx}{\textwidth}{@{}l Y l l l@{}}
\toprule
\rowcolor{tablehead}
\rhead{Type} & \rhead{Question (abridged)} & \rhead{Answer} & \rhead{Ground truth} & \rhead{Sources} \\
\midrule
\famrow{famA}{1}{2D Object Motion}
\quad Horizontal motion & Did target A move left, right, or stay about the same in the image? & \aCat & 2D tracks & \dR{CoSEC}\,\dR{PEOD} \\
\rowcolor{tablestripe}
\quad Scale change & Did target A's box get larger, smaller, or stay about the same? & \aCat & 2D tracks & \dR{CoSEC}\,\dR{PEOD} \\
\famrow{famB}{2}{3D Object State}
\quad Class & What is target A? & \aCat & manual labels & \dR{CoSEC} \\
\rowcolor{tablestripe}
\quad Distance & How far is target A from our car? & \aNum & 3D boxes, depth & \dR{CoSEC}\,\dR{DSEC} \\
\quad Closer target & Which is closer to our car, target A or target B? & \aCat & 3D boxes & \dR{DSEC} \\
\rowcolor{tablestripe}
\quad Pair distance & How far apart are target A and target B? & \aNum & 3D boxes & \dR{DSEC} \\
\quad Heading & Is target A facing the same direction as our car, the opposite direction, or crosswise? & \aCat & 3D boxes & \dR{DSEC}\,\dR{M3ED}\,\dS{nuScenes}\,\dS{AV2} \\
\rowcolor{tablestripe}
\quad Ground speed & What was target A's average speed, ignoring our own motion? & \aNum & 3D tracks, ego poses & \dR{M3ED} \\
\quad Future distance & How will the distance to target A change in the next 1\,s? & \aNum & future 3D tracks, poses & \dR{M3ED} \\
\rowcolor{tablestripe}
\quad Motion state & Is target A moving or stationary, ignoring our own motion? & \aCat & 3D tracks, poses, labels & \dR{CoSEC}\,\dR{M3ED} \\
\famrow{famC}{3}{Ego Motion and Interaction}
\quad Ego motion & Was our car speeding up or slowing down? How many degrees did it turn? & \aCat\,\aNum & ego poses & \dR{M3ED}\,\dS{nuScenes}\,\dS{AV2} \\
\rowcolor{tablestripe}
\quad Closing speed & How fast was target A getting closer to our car? & \aNum & 3D tracks, poses & \dR{M3ED} \\
\quad Time to collision & How many seconds until we reach target A? Will we reach the car ahead within 3\,s? & \aNum\,\aCat & measured TTC & \dR{EvTTC} \\
\famrow{famD}{4}{Traffic Events}
\quad Path entry & Did target A move into our driving path ahead? & \aCat & 3D tracks, poses & \dR{M3ED} \\
\rowcolor{tablestripe}
\quad Lane entry (2\,s) & Did target A move from a neighboring lane into our lane? & \aCat & 3D tracks, HD map & \dS{AV2} \\
\quad Lane assignment & Which lane is target A in? & \aCat & 3D boxes, HD map & \dS{AV2} \\
\rowcolor{tablestripe}
\quad Emergence & Did target A emerge from behind another object? & \aCat & tracks, occlusion & \dR{M3ED}\,\dR{PEOD} \\
\quad Occupancy conflict & If both keep their velocities, will our car and target A overlap within 3\,s? & \aCat & 3D boxes, tracks, poses & \dR{M3ED}\,\dS{AV2} \\
\famrow{famE}{5}{Ego Planning}
\quad Waypoints & Predict six future positions of our car over the next 3\,s. & \aTraj & future poses, vehicle signals & \dR{M3ED}\,\dR{DDD20}\,\dS{nuScenes}\,\dS{AV2} \\
\rowcolor{tablestripe}
\quad Future motion & Predict the speed and turning trends over the next 3\,s. & \aCat & future poses & \dR{M3ED}\,\dS{nuScenes}\,\dS{AV2} \\
\famrow{famF}{6}{Hard-to-See Targets}
\quad Class, presence & Is target A a vehicle or a person? Is there a vehicle or a person in region A? & \aCat & manual and LiDAR boxes & \dR{DSEC}\,\dR{M3ED}\,\dR{PEOD} \\
\bottomrule
\end{tabularx}
\end{table*}

Every question is anchored at the timestamp $t$ of a real RGB frame and covers the observation window $\mathcal{W}=[t-T,t]$ with $T=0.5$\,s.
At time $\tau$, the ego vehicle is described in a world frame by its reference position $\mathbf{p}_e(\tau)$, speed $v_e(\tau)$, and yaw $\theta_e(\tau)$.
Each target $o$ has a 2D bounding box $\mathbf{b}_o(\tau)$ in the current image, characterized by its horizontal center $u_o(\tau)$ and area $A_o(\tau)$.
When 3D annotations are available, the target also has a world-frame box center $\mathbf{c}_o(\tau)$ and yaw $\theta_o(\tau)$.
We denote by $\bar{\mathbf{x}}=(\bar{x},\bar{y})$ the ground-plane coordinates of a world point $\mathbf{x}$ in the ego frame at time $t$, with $\bar{x}$ pointing forward and $\bar{y}$ to the left.
The Euclidean distance between target $o$ and the ego vehicle is $d_o(\tau)=\lVert\mathbf{c}_o(\tau)-\mathbf{p}_e(\tau)\rVert$.
Every question type maps these ground-truth quantities to its answer through a deterministic rule, ensuring that labels never depend on the visual quality of the RGB frames.
\Cref{tab:task_taxonomy} summarizes all 21 types, and the examples in \cref{sec:app_examples} show their full prompts.

\subsection{Question Definitions}
\label{sec:app_definitions}

\famhead{famA}{1}{2D Object Motion}
This family evaluates how a marked target moves in the image plane over the preceding 0.5\,s.
Because answers derive purely from 2D boxes, the family covers every dataset with box annotations, including the low-light and overexposed sequences of PEOD.

\qtype{famA}{Horizontal motion}
This type asks whether the target shifted left or right in the image.
We compute the horizontal center displacement $\Delta u=u_o(t)-u_o(t-T)$, assigning right for $\Delta u>0$ and left for $\Delta u<0$.
Because image motion mixes object and ego motion, this type has a reduced sampling weight in training.

\qtype{famA}{Scale change}
This type asks whether the box of the target grew or shrank in the image.
We compute the log-area change $\Delta s=\log A_o(t)-\log A_o(t-T)$, assigning larger for $\Delta s>0$ and smaller for $\Delta s<0$.

\famhead{famB}{2}{3D Object State}
This family queries the metric state of a target at the current time: its semantic class, position, orientation, and speed.
Distance and heading are observable from a single frame, whereas ground speed, future distance, and motion state require temporal motion.

\qtype{famB}{Class}
This type asks for the category of the target among the annotated classes of the dataset.

\qtype{famB}{Distance}
This type asks for the distance from the ego vehicle to the target in meters, defined as $d_o(t)$ from the ego reference point to the 3D box center.

\qtype{famB}{Closer target}
This type asks which of two marked targets is closer to the ego vehicle, and the answer is the one with the smaller distance.
Questions are generated only when $|d_A(t)-d_B(t)|$ exceeds the combined annotation uncertainty of the two boxes.

\qtype{famB}{Pair distance}
This type asks for the distance between two marked targets in meters, given by $\lVert\mathbf{c}_A(t)-\mathbf{c}_B(t)\rVert$.

\qtype{famB}{Heading}
This type asks whether the target faces the same direction as the ego vehicle, the opposite direction, or crosswise.
Given the relative yaw $\Delta\theta=\theta_o(t)-\theta_e(t)\in(-180^\circ,180^\circ]$, the label is same direction for $|\Delta\theta|<30^\circ$, opposite for $|\Delta\theta|>150^\circ$, and crosswise for $60^\circ\le|\Delta\theta|\le120^\circ$.
Intermediate angles outside these ranges are omitted.
We restrict this type to vehicles, whose box yaw is reliable unlike that of pedestrians, and include stationary vehicles, since the yaw comes from the box.

\qtype{famB}{Ground speed}
This type asks for the average speed of the target in the world frame over the preceding 0.5\,s, which excludes the ego motion:
\begin{equation}
v_o=\frac{1}{T}\int_{t-T}^{t}\lVert\dot{\mathbf{c}}_o(\tau)\rVert\,d\tau.
\label{eq:ground_speed}
\end{equation}
Speeds below the empirical noise floor measured on stationary objects in each dataset are clamped to zero.

\qtype{famB}{Future distance}
This type asks how the distance between the target and the ego vehicle changes over the next 1\,s.
The label is $d_o(t+1)-d_o(t)$, negative for an approaching target.

\qtype{famB}{Motion state}
This type asks whether the target is moving or stationary, independent of the ego motion.
A target is labeled moving when $v_o$ exceeds a dataset threshold, while CoSEC supplies manual labels.

\famhead{famC}{3}{Ego Motion and Interaction}
This family assesses ego-vehicle motion and relative approach dynamics, which event streams capture directly across the entire field of view.

\qtype{famC}{Ego motion}
This type asks whether the ego vehicle accelerated, decelerated, or kept its speed over the window, and by how many degrees it turned.
The speed trend follows $\Delta v=v_e(t)-v_e(t-T)$, with speeding up for $\Delta v>0$ and slowing down for $\Delta v<0$.
The turn angle is the heading change $\theta_e(t)-\theta_e(t-T)$, defined as positive to the left.

\qtype{famC}{Closing speed}
This type asks how fast the target approached the ego vehicle over the window, in meters per second.
The label is $-\big(d_o(t)-d_o(t-T)\big)/T$, which is negative when the target recedes.

\qtype{famC}{Time to collision}
This type asks how many seconds remain until the ego vehicle reaches the target at the current relative speed, and whether this happens within 3\,s.
Answers use the optical-axis time-to-collision $\tau_o$ measured by EvTTC, with $\tau_o<3$\,s defining the binary variant.
Each question marks the target or refers to ``the car ahead''.

\famhead{famD}{4}{Traffic Events}
This family detects safety-critical changes in the spatial relationship between surrounding agents and the ego path.

\qtype{famD}{Path entry}
This type asks whether the target entered the driving corridor ahead within the window.
We define the corridor as $\mathcal{C}=\{0<\bar{x}<30\,\text{m},\ |\bar{y}|<w/2\}$ of single-lane width $w$ in front of the ego vehicle, and label a sample positive if the target center $\bar{\mathbf{c}}_o$ enters $\mathcal{C}$.

\qtype{famD}{Lane entry}
This type asks whether the target moved from an adjacent lane into the ego lane over the preceding 2\,s.
Using the HD-map lanes $\ell_o$ of the target and $\ell_e$ of the ego vehicle, a sample is positive if $\ell_o$ transitioned from an immediate neighbor of $\ell_e$ into $\ell_e$.

\qtype{famD}{Lane assignment}
This type asks whether the target is in the ego lane, the lane immediately to the left, or the lane immediately to the right.

\qtype{famD}{Emergence}
This type asks whether the target emerged from behind an occluding object during the window.
A positive sample requires the target track to begin within the window, with its initial box overlapping a foreground target that has remained visible for at least 1\,s.
To rule out identity switches, the initial box must lie away from the image border and no nearby track may have terminated during the preceding second.
Negatives are targets visible for at least 1\,s or newly entering from the border.

\qtype{famD}{Occupancy conflict}
This type asks which marked target, if any, will overlap with the ego vehicle within 3\,s if all keep their current velocities.
We extrapolate the ego footprint $\mathcal{F}_e$ (a $4.08\times1.73$\,m rectangle) and each target footprint $\mathcal{F}_o$ using velocities estimated from past poses and tracks over the window.
A conflict occurs if
\begin{equation}
\exists\,k\in\{1,\dots,30\}:\ \mathcal{F}_e(t+k\delta)\cap\mathcal{F}_o(t+k\delta)\neq\emptyset,\quad \delta=0.1\,\text{s},
\label{eq:occupancy}
\end{equation}
and the answer names the conflicting target or none.

\famhead{famE}{5}{Ego Planning}
This family predicts the ego vehicle's motion over the next 3\,s.
As detailed in \cref{sec:app_planning_protocol}, every prompt gives a navigation command, and adding ego status includes past trajectory, acceleration, speed, and yaw rate.

\qtype{famE}{Waypoints}
This type asks for the six future ego positions $\{\bar{\mathbf{p}}_e(t+0.5k)\}_{k=1}^{6}$ in meters as a JSON array.

\qtype{famE}{Future motion}
This type asks for the longitudinal speed trend (increasing, decreasing, or about constant) and the lateral turning direction (left, right, or about straight) of the ego vehicle over the next 3\,s.

\famhead{famF}{6}{Hard-to-See Targets}
This family targets annotated objects missed by an off-the-shelf RGB detector, defined by an IoU below 0.3 against all detections.
Their RGB boxes have low brightness or contrast but clear event activity.

\qtype{famF}{Class}
This type asks whether the marked target is a vehicle or a pedestrian, and the answer is its annotated class.

\qtype{famF}{Presence}
This type asks whether a marked region contains a vehicle or a person.
Negatives are regions of the same frame that match the positives in position and size.

\noindent\textbf{Dead Zones.}
Every directional question type includes a neutral option (``about the same'', or constant and straight for future motion).
A continuous quantity $x$ such as $\Delta u$ or $\Delta v$ therefore maps to a directional label only when it exceeds a dead-zone threshold $\epsilon$:
\begin{equation}
a(x)=
\begin{cases}
\text{positive direction}, & x>\epsilon,\\
\text{negative direction}, & x<-\epsilon,\\
\text{about the same}, & |x|\le\epsilon.
\end{cases}
\label{eq:deadzone}
\end{equation}
Each threshold $\epsilon$ is fixed per question type and dataset above the corresponding label noise floor.

\subsection{Source Datasets and Processing}
\label{sec:app_sources}

\begin{table*}[t]
\centering
\caption{\textbf{Data sources of \ours.} Event resolution is that of the sensor, and high-resolution streams are downsampled by two before encoding. Sequences and questions are counted after filtering and sequence-level splitting (train / test).}
\label{tab:sources}
\setlength{\tabcolsep}{4pt}
\renewcommand{\arraystretch}{1.1}
\footnotesize
\begin{tabularx}{\textwidth}{@{}l l l Y Y r r@{}}
\toprule
\rowcolor{tablehead}
\rhead{Dataset} & \rhead{Event camera} & \rhead{Resolution} & \rhead{Ground truth used} & \rhead{Conditions} & \rhead{Sequences} & \rhead{Questions} \\
\midrule
\tabcat{7}{catNeutral}{Real events}
\quad DSEC-3DOD~\cite{gehrig2021dsec,dsec3dod} & stereo Gen3.1 & 640$\times$480 & human 3D boxes & urban, day and night & 27 / 7 & 27,722 / 7,998 \\
\rowcolor{tablestripe}
\quad M3ED~\cite{chaney2023m3ed} & EVK4 HD & 1280$\times$720 & human and LiDAR 3D boxes, tracks, poses & urban, day and night & 10 / 2 & 308,692 / 111,061 \\
\quad PEOD~\cite{peod} & coaxial, pixel-aligned & 1280$\times$720 & human 2D boxes, tracks & low light, overexposure, fast motion & 99 / 19 & 437,545 / 90,949 \\
\rowcolor{tablestripe}
\quad EvTTC~\cite{sun2025evttc} & high resolution & 1280$\times$720 & measured TTC, target boxes & vehicle and pedestrian approaches & 21 / 11 & 5,588 / 2,576 \\
\quad DDD20~\cite{hu2020ddd20} & DAVIS346 & 346$\times$260 & vehicle speed and steering & highway and urban, day and night & 19 / 5 & 27,354 / 4,992 \\
\rowcolor{tablestripe}
\quad CoSEC~\cite{peng2024cosec} & coaxial stereo & 600$\times$312 & manual targets, filtered depth & day and night & 8 / 4 & 13,548 / 4,067 \\
\tabcat{7}{catNeutral}{Simulated events (v2e~\cite{hu2021v2e}, calibrated to real event rates)}
\quad nuScenes~\cite{caesar2020nuscenes} & front camera & 640$\times$360 & 3D boxes, tracks, poses & Boston and Singapore, day and night & 780 / 70 & 148,597 / 14,304 \\
\rowcolor{tablestripe}
\quad Argoverse 2~\cite{wilson2021argoverse2} & front camera & 640$\times$360 & 3D boxes, tracks, poses, HD maps & six US cities, day & 766 / 84 & 505,776 / 52,558 \\
\midrule
\rowcolor{oursrow}
\textbf{Total} & & & & & \textbf{1,730 / 202} & \textbf{1,474,822 / 288,505} \\
\bottomrule
\end{tabularx}
\end{table*}

\Cref{tab:sources} summarizes the eight source datasets and the question types supported by each.
We convert every source into a unified canonical format with synchronized clocks, calibrated camera geometry, boxes, tracks, and ego poses or vehicle signals, allowing a single codebase to generate all question types consistently.

\noindent\textbf{DSEC and DSEC-3DOD.}
DSEC~\cite{gehrig2021dsec} captures urban driving in Switzerland with synchronized stereo 640$\times$480 event cameras and 20\,Hz RGB cameras.
DSEC-3DOD~\cite{dsec3dod} adds 3D bounding-box annotations across 34 subsequences covering day, dusk, and night.
We reserve seven subsequences covering all three lighting conditions for testing and exclude them from every DSEC training source.
DSEC-3DOD contributes distance, closer target, pair distance, heading, and hard-to-see target questions.

\noindent\textbf{M3ED.}
M3ED~\cite{chaney2023m3ed} pairs 1280$\times$720 event streams with RGB video, 64-beam LiDAR, and accurate ego poses.
We use its twelve urban driving sequences and designate two sequences recorded along the same route by day and by night as the test split.
We construct 3D tracks by combining human annotations from Pi3DET~\cite{pi3det} with high-confidence LiDAR detections linked across frames.
Because LiDAR geometry remains equally accurate in daylight and darkness, M3ED is our primary source for metric 3D state and interaction questions under real adverse conditions.

\noindent\textbf{PEOD.}
PEOD~\cite{peod} provides coaxial, pixel-aligned 1280$\times$720 event and 30\,Hz RGB cameras with human-annotated 2D boxes, which we link into tracks via box overlap.
All of its challenge sequences covering low light, overexposure, and fast motion are reserved for the test split.
Because PEOD lacks depth annotations, it supplies the questions that 2D tracks can answer, namely 2D motion and emergence, together with hard-to-see targets.

\noindent\textbf{EvTTC.}
EvTTC~\cite{sun2025evttc} records controlled vehicle and pedestrian approach scenarios at multiple speeds with measured time-to-collision ground truth.
We match each measured target to its bounding box in the RGB frame and split the dataset by sequence.
For ``the car ahead'' questions, the target box is used only for size filtering and never drawn.

\noindent\textbf{DDD20.}
DDD20~\cite{hu2020ddd20} logs a DAVIS346 sensor alongside vehicle speed, steering, throttle, and brake signals across long day and night drives.
We integrate speed and steering through a bicycle model to obtain future ego waypoints for planning, excluding intervals with timestamp gaps.

\noindent\textbf{CoSEC.}
CoSEC~\cite{peng2024cosec} captures coaxial stereo event and RGB streams with extensive night driving.
Its manual annotations supply class, motion state, and 2D image motion, while consistency-filtered depth provides metric distance.

\noindent\textbf{nuScenes.}
nuScenes~\cite{caesar2020nuscenes} comprises 1,000 20\,s scenes from Boston and Singapore recorded with six cameras, LiDAR, and radars, with 3D boxes and tracks annotated at 2\,Hz.
We use front-camera frames, boxes, tracks, and ego poses from the 850 training and validation scenes.
Its dense urban and night traffic contributes heading, ego motion, and planning questions, while its validation split serves as the standard open-loop planning benchmark.

\noindent\textbf{Argoverse 2.}
The Argoverse~2 sensor dataset~\cite{wilson2021argoverse2} contains 1,000 15\,s scenarios across six US cities with seven 20\,Hz cameras, dual LiDARs, 3D tracks, and HD maps.
We use the front camera across the 850 training and validation scenarios and crop its 1550$\times$2048 portrait frames to a 16:9 band.
Its HD maps enable lane-level questions, and its dense traffic yields occupancy conflicts.
Because neither nuScenes nor Argoverse~2 records physical events, we synthesize calibrated front-camera events as described next.

\subsection{Event Simulation}
\label{sec:app_simulation}

\begin{figure*}[t]
\centering
\includegraphics[width=\linewidth]{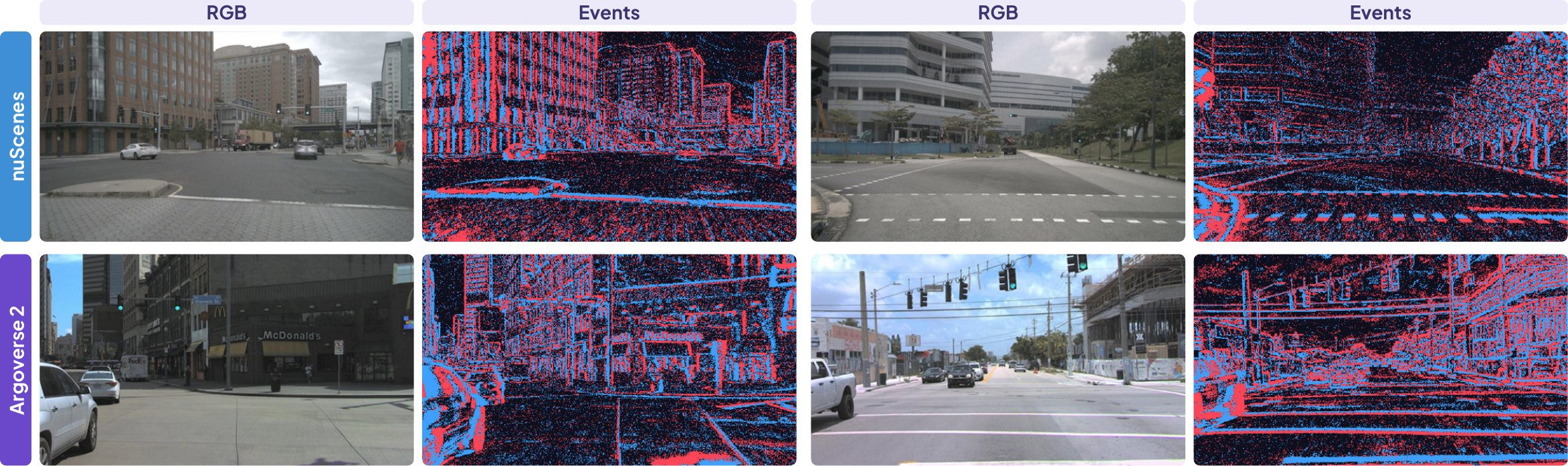}
\caption{\textbf{Simulated events.} Front-camera frames from nuScenes and Argoverse~2 paired with events over the preceding 50\,ms generated by our calibrated v2e pipeline.}
\label{fig:sim_events}
\end{figure*}

To ensure that models trained on simulated data transfer reliably to physical sensors, we generate front-camera events for nuScenes and Argoverse~2 using v2e~\cite{hu2021v2e} calibrated to real automotive event rates.
\Cref{fig:sim_events} illustrates representative simulated streams.

\noindent\textbf{Causality and Timing.}
Every sample is anchored to a real camera frame, and events at time $t$ are synthesized strictly from frames up to $t$, preserving causality across each video.
We retain the original irregular frame timestamps and apply adaptive interpolation so that no step exceeds 2.5\,ms.
Events are always generated from clean video before any RGB degradation is applied.

\begin{table}[t]
\centering
\caption{\textbf{Parameter ranges for v2e simulation.} One set is sampled per scene, with thresholds drawn log-uniformly.}
\label{tab:v2e_params}
\setlength{\tabcolsep}{3pt}
\renewcommand{\arraystretch}{1.1}
\footnotesize
\begin{tabularx}{\linewidth}{@{}l CC@{}}
\toprule
\rowcolor{tablehead}
\rhead{Parameter} & \rhead{Day} & \rhead{Night} \\
\midrule
Contrast threshold & 0.05--0.07 & 0.06--0.09 \\
\rowcolor{tablestripe}
Positive/negative ratio & 0.9--1.1 & 0.9--1.1 \\
Threshold mismatch $\sigma$ & 0.02--0.04 & 0.02--0.04 \\
\rowcolor{tablestripe}
Leak rate (Hz) & 0.1--0.5 & 0.1--0.5 \\
Shot noise rate (Hz) & 0.5--1 & 1--2 \\
\rowcolor{tablestripe}
Photoreceptor cutoff (Hz) & off or 50--100 & 25--40 \\
\bottomrule
\end{tabularx}
\end{table}

\noindent\textbf{Sensor Parameters.}
As listed in \cref{tab:v2e_params}, one parameter set is sampled per scene from narrow ranges seeded by the scene identifier.
Night scenes receive higher contrast thresholds, stronger shot noise, and lower photoreceptor bandwidth.
We also apply causal exposure compensation over the past 2\,s, per-frame denoising at night, and a log-intensity offset that suppresses uniform noise blobs in dark regions.
Frames are converted to 640$\times$360 grayscale, with Argoverse~2 first cropped to a centered 16:9 band.

\noindent\textbf{Calibration to Real Event Rates.}
On moving segments, physical event rates at the model input average roughly 40 (day) and 67 (night) events per pixel per second on DSEC, and about 27 on M3ED after downsampling.
Our calibrated simulation yields a median rate of 22 events per pixel per second by day (10th--90th percentile: 10--45) and 16.6 at night on nuScenes, where higher contrast thresholds and per-frame denoising suppress uninformative dark-region background noise, and 38.8 (20--75) on Argoverse~2, peaking during turns and near roadside structures.

\noindent\textbf{High-Resolution Sensors.}
For the 1280$\times$720 sensors in PEOD, M3ED, and EvTTC, we spatially downsample events by a factor of two using an integrate-and-fire scheme, following standard event-detection practice to match the event density of 640-pixel sensors.

\subsection{From Recordings to Questions}
\label{sec:app_pipeline}

Each canonical recording is converted into multimodal QA samples through three steps: temporal sampling, cross-modal target alignment, and unified prompt serialization.

\noindent\textbf{Temporal Sampling.}
We sample candidate anchors every 0.5\,s along each sequence and generate a question only when valid ground truth covers both its observation window and any future prediction horizon.
Each sample pairs the event stream with the four real RGB frames closest to $t-0.5$, $t-0.33$, $t-0.17$, and $t$\,s, or four frames spaced evenly across 2\,s for lane entry.

\noindent\textbf{Target Grounding and Alignment.}
Before visual prompting, we unify all targets and events in the current RGB camera frame.
For 3D box annotations, we project all eight corners into the image and take the enclosing 2D rectangle, while 3D point annotations are completed with projected boxes and visually verified across every group.
For non-coaxial sensors, event coordinates are warped into the RGB frame using the calibrated camera geometry.
Following Set-of-Mark prompting~\cite{yang2023setofmark}, we draw a colored box and letter on every RGB frame containing the target after any degradation, referring to it as ``target A''.

\noindent\textbf{Unified Prompt Format.}
Every prompt expresses the grounded targets and time window in plain driving language such as ``our car'' and ``target A'', avoiding coordinate-axis names, thresholds, or dataset jargon.
Categorical prompts list all answer options, numeric prompts specify units, and trajectory prompts request a JSON array, unifying all 21 types under one text format.
The examples in \cref{sec:app_examples} show the full prompt of every type.

\subsection{Data Cleaning}
\label{sec:app_filtering}

Candidate questions pass through three filtering stages covering target geometry, prior shortcuts, and answer balance, yielding 1,474,822 training and 288,505 test questions.

\noindent\textbf{Target Size and Truncation.}
We measure referenced targets on the current frame resized to a 768-pixel longer side.
A question is discarded if any referenced target has a shorter side below 20 pixels, or below 12 pixels for motion questions whose answers depend on temporal change.
Truncated targets are discarded for 2D-box questions, since border clipping corrupts the box extent, but retained for 3D-ground-truth questions whenever the visible region has a shorter side of at least 40 pixels.
A 3D box is truncated if projected corners exit the frame, and a 2D box if an edge lies within two pixels of the border.

\noindent\textbf{Blind Probe.}
To eliminate questions solvable from linguistic or prior shortcuts alone, a blind probe evaluates every balanced test group using blank gray frames.
Any group where the probe's balanced accuracy exceeds $1/K+0.10$ for $K$ options, or exceeds the best constant predictor by 0.10 for numeric types, is flagged and its correctly guessed questions are removed before balancing so that evaluation scores reflect genuine visual and motion reasoning.

\noindent\textbf{Answer Distribution.}
For ground speed, zero-speed answers are capped at 30\% of sampled training questions while the test split preserves its natural distribution.

\subsection{Splits and Test Sets}
\label{sec:app_splits}

We build our evaluation hierarchy in three tiers: sequence-level splits, a class-balanced test set for per-family scoring, and a matched evaluation set.

\begin{table}[t]
\centering
\caption{\textbf{Statistics of \ours.} Question counts after filtering and sequence-level splitting, broken down by family, event source, and metric question types.}
\label{tab:stats}
\setlength{\tabcolsep}{3pt}
\renewcommand{\arraystretch}{1.1}
\footnotesize
\begin{tabularx}{\linewidth}{@{}l CCC@{}}
\toprule
\rowcolor{tablehead}
 & \rhead{Train} & \rhead{Test} & \rhead{Total} \\
\midrule
\tabcat{4}{catNeutral}{By question family}
\quad \familymark{famA}{1} 2D object motion & 412,054 & 62,576 & 474,630 \\
\rowcolor{tablestripe}
\quad \familymark{famB}{2} 3D object state & 669,484 & 122,808 & 792,292 \\
\quad \familymark{famC}{3} Ego motion, interaction & 168,484 & 41,066 & 209,550 \\
\rowcolor{tablestripe}
\quad \familymark{famD}{4} Traffic events & 94,084 & 17,293 & 111,377 \\
\quad \familymark{famE}{5} Ego planning & 109,040 & 15,125 & 124,165 \\
\rowcolor{tablestripe}
\quad \familymark{famF}{6} Hard-to-see targets & 21,676 & 29,637 & 51,313 \\
\tabcat{4}{catNeutral}{By event source}
\quad Real events & 820,449 & 221,643 & 1,042,092 \\
\rowcolor{tablestripe}
\quad Simulated events & 654,373 & 66,862 & 721,235 \\
\tabcat{4}{catNeutral}{Metric question types}
\quad Ground speed & 64,954 & 28,352 & 93,306 \\
\rowcolor{tablestripe}
\quad Closing speed & 83,108 & 28,351 & 111,459 \\
\quad Future distance & 66,264 & 23,069 & 89,333 \\
\rowcolor{tablestripe}
\quad Time to collision & 2,794 & 1,288 & 4,082 \\
\quad Waypoints & 76,651 & 10,959 & 87,610 \\
\rowcolor{tablestripe}
\quad Future motion & 32,389 & 4,166 & 36,555 \\
\midrule
\rowcolor{oursrow}
\textbf{All questions} & \textbf{1,474,822} & \textbf{288,505} & \textbf{1,763,327} \\
\bottomrule
\end{tabularx}
\end{table}

\noindent\textbf{Sequence-Level Splits.}
Every dataset is partitioned strictly by whole sequences so that no recording appears in both training and testing.
We re-split the simulated datasets and PEOD so that every group retains at least 1,500 test candidates while keeping all original test sequences in testing.
As summarized in \cref{tab:stats}, the training split comprises 1,474,822 questions over 298,479 distinct frames from 1,730 sequences, and the test split comprises 288,505 questions over 47,093 frames from 202 sequences.

\noindent\textbf{Balanced Test Set.}
Each group is defined by a unique combination of dataset, question type, and variant.
To compare models evenly across all six families without letting large datasets or frequent answers dominate, we draw class-balanced samples across 44 groups from the test split, forming the 9,088-question test set behind the per-family scores in the main paper.
All samples are selected exclusively from data attributes, never from model predictions.

\noindent\textbf{Evaluation Set.}
To isolate imaging quality under an identical question mix, we select the 13 real-event groups containing physical adverse footage and form three matched parts (Clean, Real Adverse, and Degraded) of 1,536 questions each, totaling 4,608 questions with identical groups and answer distributions.
Eleven groups are scored by accuracy, while the two trajectory groups from M3ED and DDD20 are scored by L2 error.
Real Adverse comprises physical sensor frames classified by whole-frame statistics as night, backlit, or overexposed, excluding all simulated events.
Degraded applies six synthetic corruptions (low light, overexposure, and motion blur at two severity levels each) to clean frames, rotating them within each group and answer class so every class sees the same mix.
The remaining 31 groups of the test set contribute the other 4,480 questions across Clean, Degraded, and Real Adverse frames.

\subsection{Examples}
\label{sec:app_examples}

\newcommand{\suppexamples}[2]{%
\begin{figure*}[tp]
\centering
\IfFileExists{assets/supp/examples_#1.pdf}{\includegraphics[width=\linewidth]{assets/supp/examples_#1.pdf}}{\figplaceholder{Examples: #2}{0.8\textheight}}
\caption{\textbf{Examples of #2.} Each card shows the frame, preceding 50\,ms events, question, and answer.}
\label{fig:examples_#1}
\end{figure*}}
\suppexamples{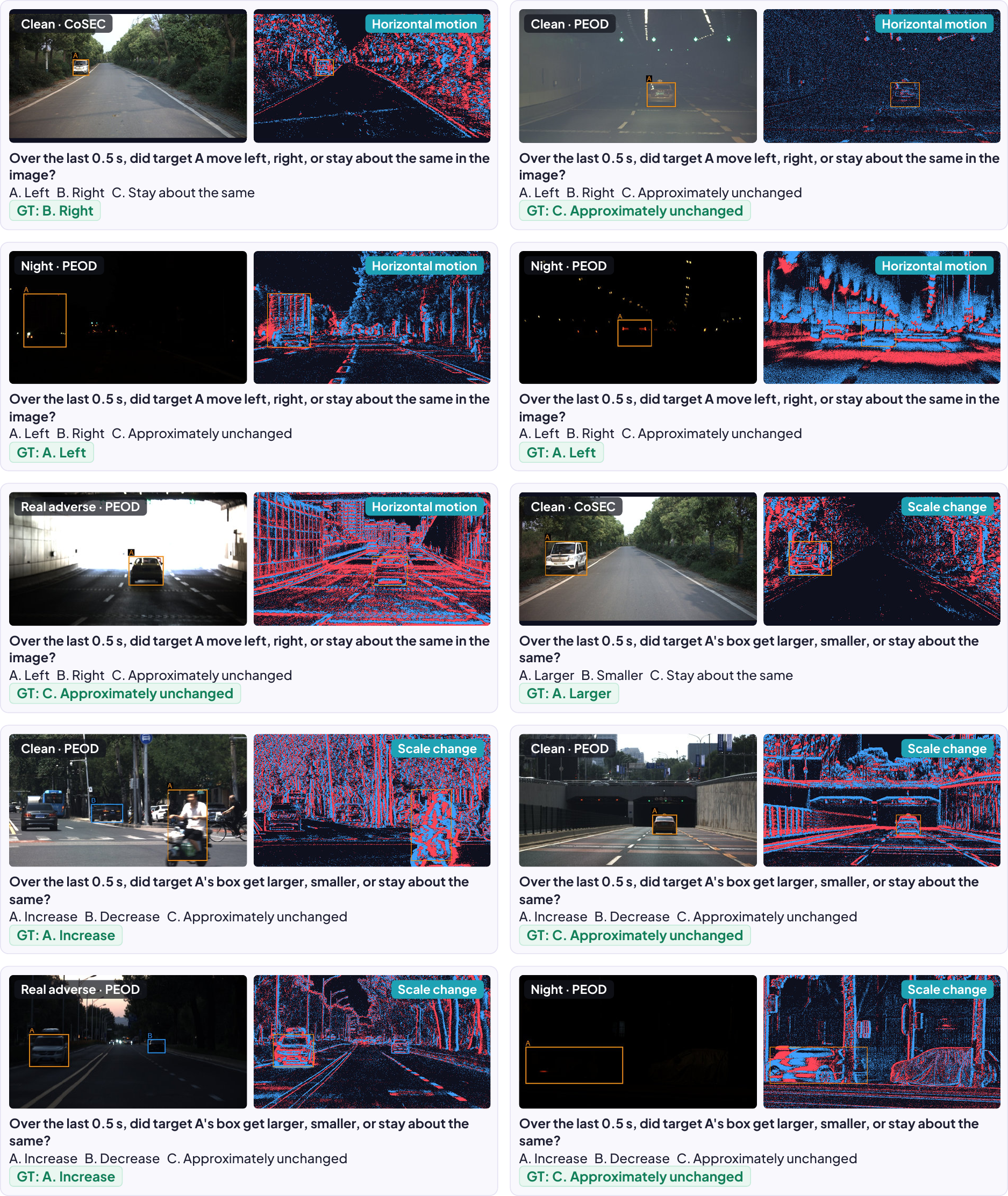}{2D object motion}
\suppexamples{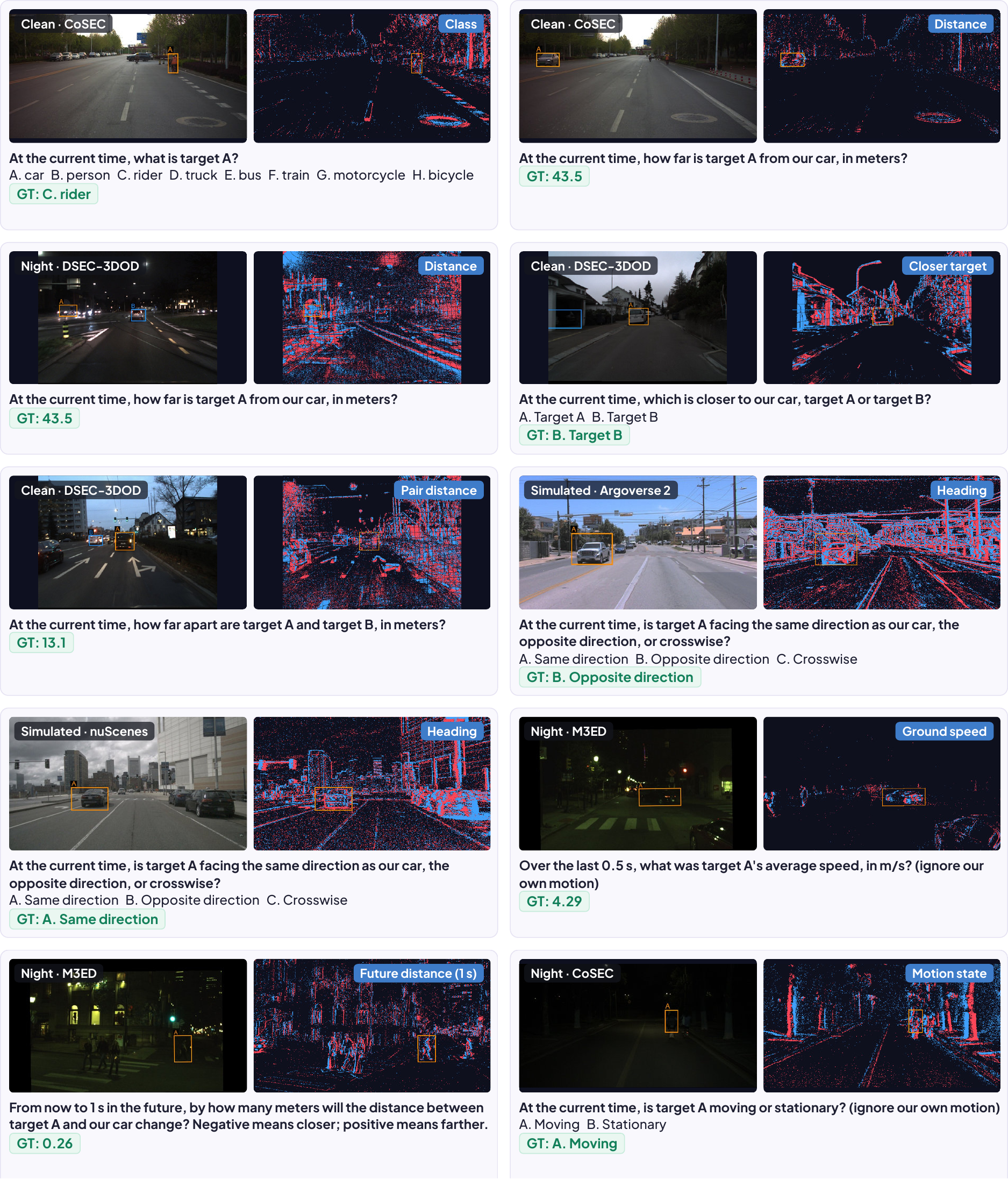}{3D object state}
\suppexamples{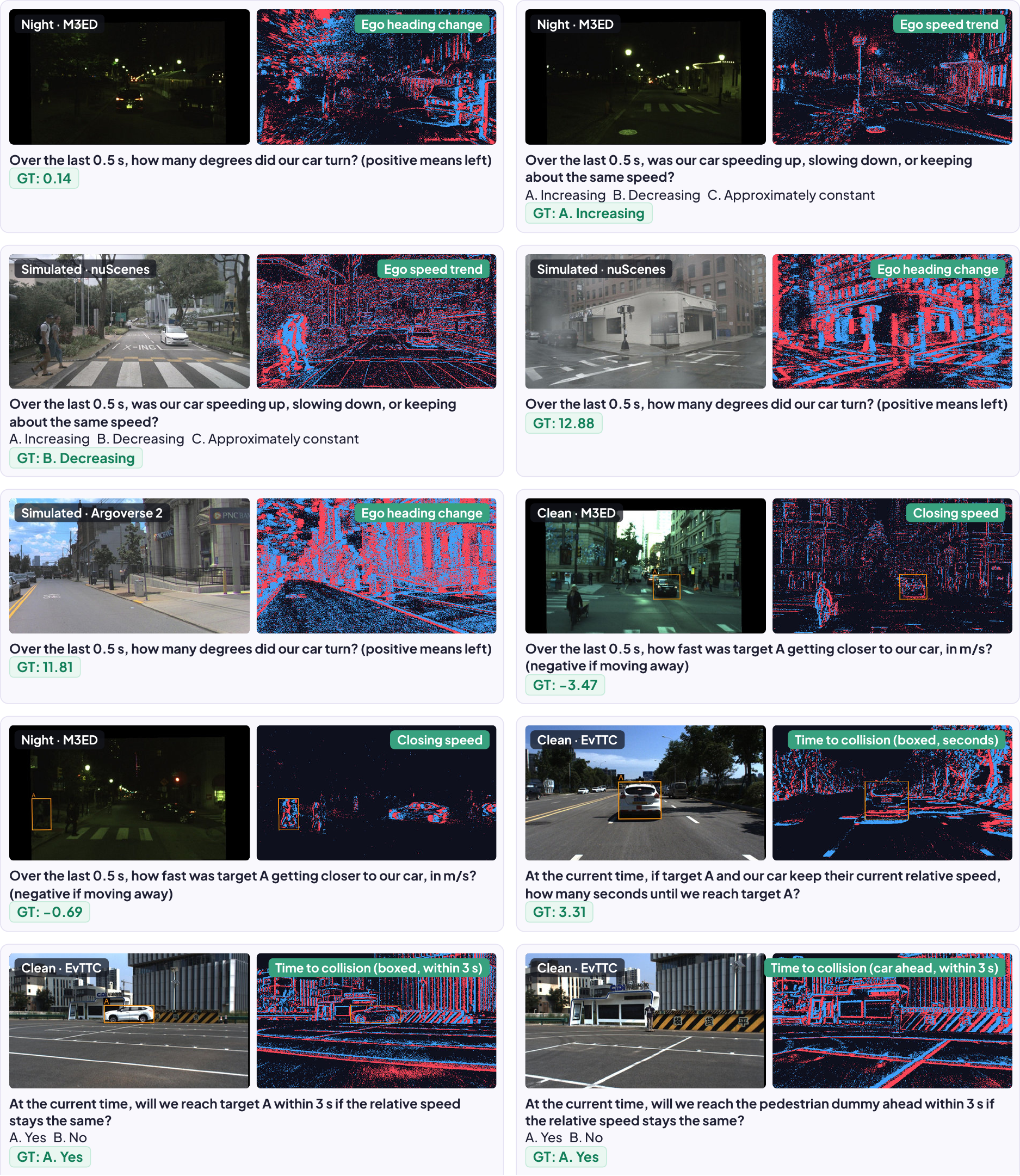}{ego motion and interaction}
\suppexamples{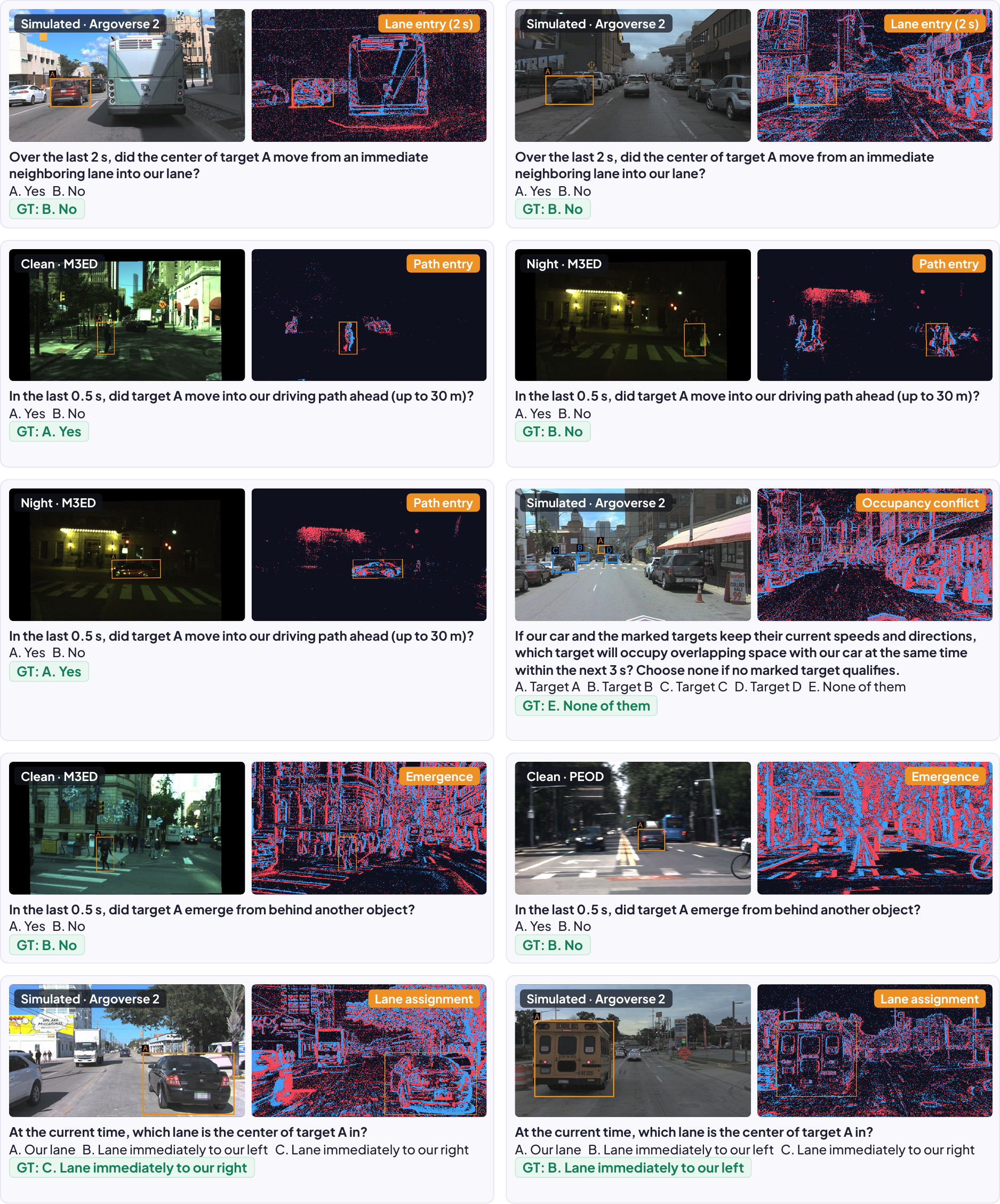}{traffic events}
\suppexamples{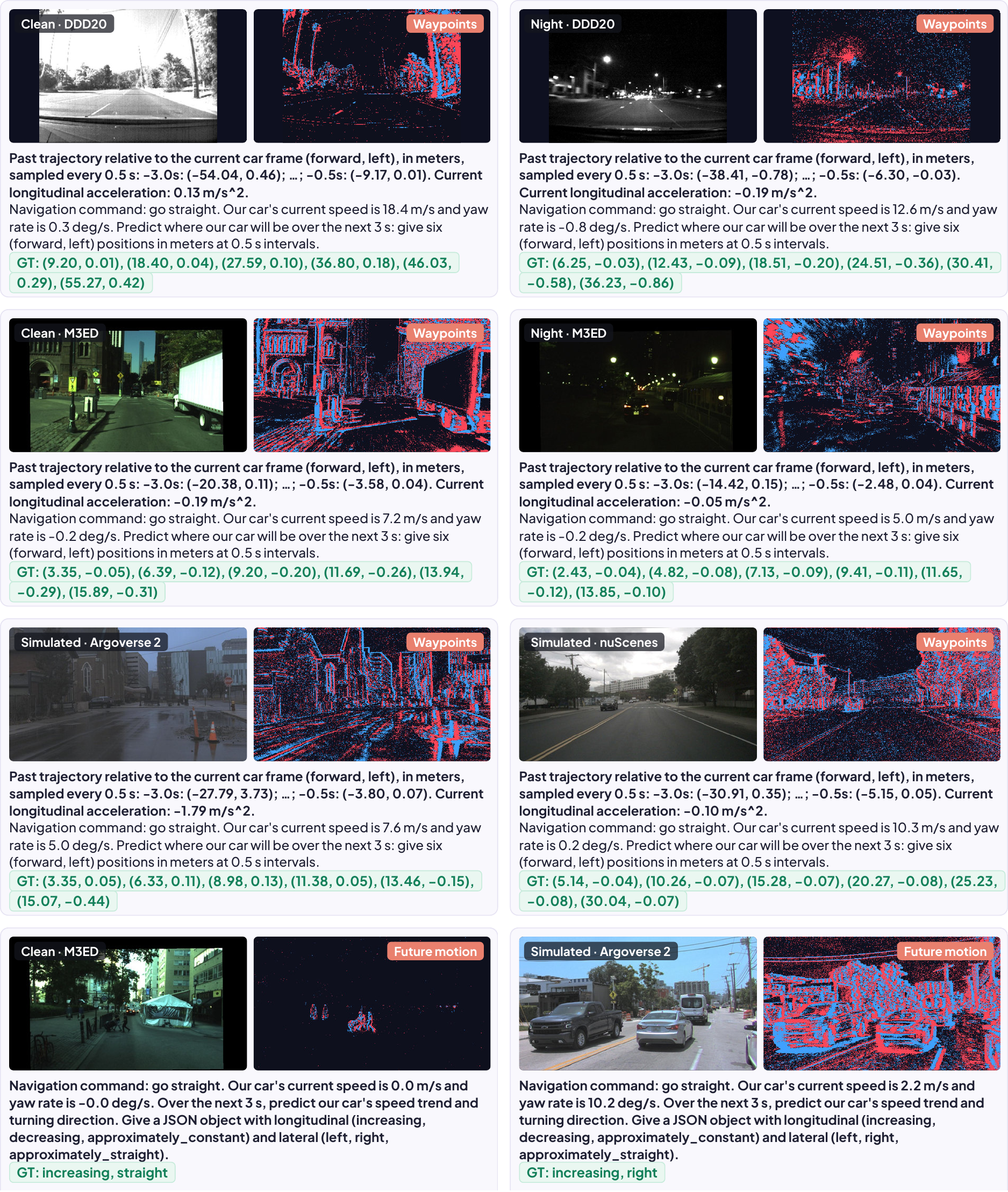}{ego planning}
\suppexamples{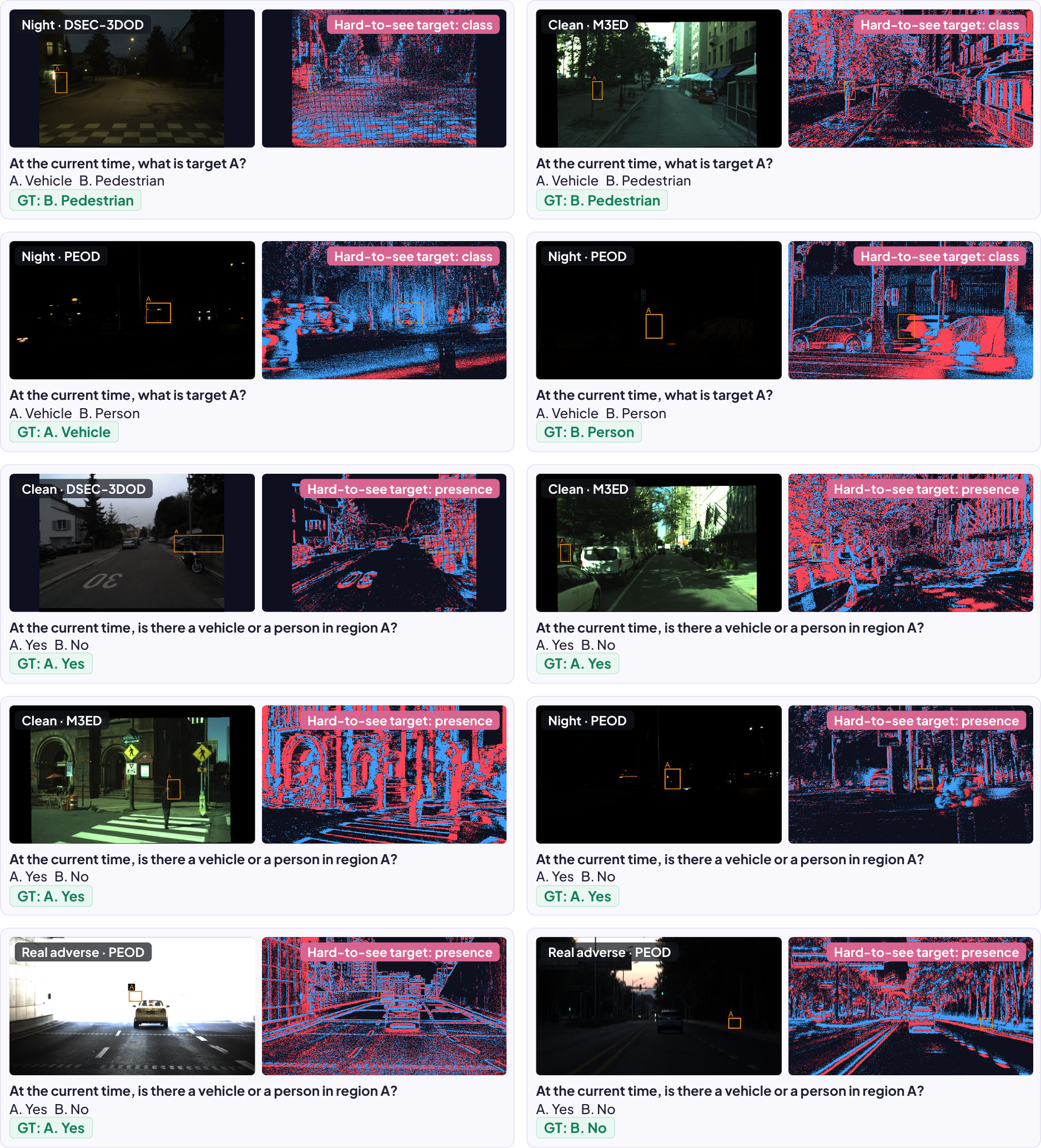}{hard-to-see targets}

\Cref{fig:examples_famA,fig:examples_famB,fig:examples_famC,fig:examples_famD,fig:examples_famE,fig:examples_famF} present benchmark examples from all six families across sensors and imaging conditions, displaying each current frame, the preceding 50\,ms of events, the question, and the ground-truth answer.

\section{Method Details}
\label{sec:app_method}

This section details \oursvlm: the event encoder in \cref{sec:app_encoder}, dual-scale fusion in \cref{sec:app_fusion}, training in \cref{sec:app_training}, and the planning model in \cref{sec:app_planning_model}.

\begin{table}[t]
\centering
\caption{\textbf{Tolerances for numeric answers.} An answer counts as correct when its absolute error falls within the threshold, with reported accuracy using the standard level. Here $y$ denotes the ground truth, and speed tolerances enforce the listed floor in m/s.}
\label{tab:tolerances}
\setlength{\tabcolsep}{2.5pt}
\renewcommand{\arraystretch}{1.1}
\footnotesize
\begin{tabularx}{\linewidth}{@{}l CCC@{}}
\toprule
\rowcolor{tablehead}
\rhead{Quantity} & \rhead{Strict} & \rhead{Standard} & \rhead{Loose} \\
\midrule
Distance & $0.10|y|$ & $0.25|y|$ & $0.50|y|$ \\
\rowcolor{tablestripe}
TTC & $0.10|y|$ & $0.25|y|$ & $0.50|y|$ \\
Speed & $0.10|y|$, $\geq0.2$ & $0.25|y|$, $\geq0.5$ & $0.50|y|$, $\geq1$ \\
\rowcolor{tablestripe}
Heading change & 5$^\circ$ & 10$^\circ$ & 20$^\circ$ \\
\bottomrule
\end{tabularx}
\end{table}

\begin{table}[t]
\centering
\caption{\textbf{Planning data splits.} Question counts under the official training and validation or test splits. Every test waypoint question is evaluated both with and without ego status.}
\label{tab:planning_splits}
\setlength{\tabcolsep}{3pt}
\renewcommand{\arraystretch}{1.1}
\footnotesize
\begin{tabularx}{\linewidth}{@{}l CCC@{}}
\toprule
\rowcolor{tablehead}
 & \multicolumn{2}{c}{\rgrp{Train}} & \rgrp{Test} \\
\cmidrule(lr){2-3}\cmidrule(l){4-4}
\rowcolor{tablehead}
\rhead{Dataset} & \rhead{Waypoints} & \rhead{Future motion} & \rhead{Waypoints} \\
\midrule
nuScenes & 22,430 & 13,996 & 4,809 \\
\rowcolor{tablestripe}
Argoverse 2 & 17,579 & 11,994 & 3,757 \\
M3ED & 5,098 & 3,780 & 1,591 \\
\rowcolor{tablestripe}
DDD20 & 27,354 & -- & 4,992 \\
\midrule
\textbf{Total} & \textbf{72,461} & \textbf{29,770} & \textbf{15,149} \\
\bottomrule
\end{tabularx}
\end{table}

\subsection{Event Representation and Encoder}
\label{sec:app_encoder}

To give the language model both fine-grained motion timing and spatially localized object features, we convert raw events into sub-step polarity histograms and encode them with a detection-pretrained recurrent backbone.

\noindent\textbf{Event Histograms.}
We partition the observation window into $S=T/\Delta$ steps of $\Delta=50$\,ms and accumulate the events $\mathcal{E}_s$ within step $s$ into a polarity histogram $\mathbf{H}_s\in\R^{2B\times H\times W}$ over $B=10$ bins of 5\,ms on a 512$\times$640 grid:
\begin{equation}
\mathbf{H}_s(p,b,x,y)=\sum_{e_k\in\mathcal{E}_s}\delta(p-p_k)\,\delta(b-b_k)\,\delta(x-x_k,y-y_k),
\label{eq:histogram}
\end{equation}
where $e_k=(x_k,y_k,\tau_k,p_k)$ denotes an individual event and $b_k$ indexes the bin of $\tau_k$ within step $s$.
These 5\,ms bins keep sub-step event order for the first convolution.

\noindent\textbf{Recurrent Encoder.}
We adopt RVT-B~\cite{gehrig2023rvt} initialized from its 1\,Mpx automotive detection checkpoint~\cite{perot2020learning}, which processes the steps in order with a recurrent state $\mathbf{h}_s$:
\begin{equation}
\big(\{\mathbf{F}^{(l)}_s\}_{l=1}^{4},\,\mathbf{h}_s\big)=\Phi\big(\mathbf{H}_s,\mathbf{h}_{s-1}\big).
\label{eq:rvt}
\end{equation}
Each feature map at step $s$ therefore accumulates motion across all preceding steps.
Detection pretraining equips these maps with strong object localization.

\subsection{Fusion Modules}
\label{sec:app_fusion}

Our fusion design injects object-level motion directly into the current frame's visual tokens while summarizing whole-scene motion in a compact token sequence, preserving the pretrained visual layout for single-stage training.

\noindent\textbf{Local Event Injection.}
Across the $L=4$ encoder stages, geometric sampling in \cref{eq:sampling} of the main paper bilinearly reads third-stage features at steps $\mathcal{S}'=\{2,4,6,8,10\}$ together with fourth-stage features at the final step at each projected token center $\mathbf{u}_j$.
The MLP $g$ then projects their concatenation into the language model's hidden dimension.
In \cref{eq:centering} of the main paper, the active set $\Omega$ collects all visual tokens of the current frame whose centers project inside the event canvas, leaving all other tokens unchanged.
Restricting injection to the current frame preserves earlier frames as clean appearance context.

\noindent\textbf{Global Temporal Tokens.}
To capture whole-view motion such as ego acceleration and turning, we prepend one global temporal token per step to the frame and question tokens, yielding ten tokens for a 0.5\,s window.
For the 2\,s lane-entry window, the learned step embeddings $\mathbf{p}_s$ are interpolated to match the larger step count.

\noindent\textbf{Language Model.}
Our backbone is Qwen3.5-9B~\cite{qwen35}, which interleaves linear-attention and full-attention layers, with input RGB frames resized to a maximum longer side of 768 pixels.
We attach low-rank adapters~\cite{hu2022lora} with rank 64 and scaling factor 128 to the query, key, value, and output projections of full-attention layers, the input and output projections of linear-attention layers, and all MLP layers.

\subsection{Training}
\label{sec:app_training}

Our single-stage training recipe is designed to prevent both dataset-imbalance shortcuts and RGB-only shortcuts so the model learns balanced motion reasoning from events.

\noindent\textbf{Type and Answer Balancing.}
Group sizes differ by more than two orders of magnitude, and a few answers dominate many groups.
To keep the largest groups and the most frequent answers from dominating training, we sample groups, and answer classes within each categorical group, from flattened frequency distributions, and draw questions uniformly within each class.

\noindent\textbf{Frame Degradation.}
Clear RGB frames alone allow a multimodal model to ignore events on many tasks, so we degrade all RGB frames of a training sample with probability 0.3 using one of three uniformly chosen corruptions.
Low light scales intensity by a linear factor in $[0.005, 0.05]$ with shot and read noise followed by 8-bit quantization, overexposure scales intensity by a factor in $[30, 150]$, and motion blur convolves along a random angle with kernel length equal to 3--8\% of the image width.
Target marks are drawn after degradation so every queried object stays visible.

\noindent\textbf{Optimization and Decoding.}
We train for 12{,}500 steps in bf16 using AdamW with weight decay 0.01, a 250-step linear warmup, and cosine learning-rate decay.
Learning rates are $2\times10^{-4}$ for LoRA, $6\times10^{-5}$ for the event encoder, and $4\times10^{-4}$ for the injection MLP and token projection.
At inference, answers use greedy decoding, with the first token of categorical questions restricted to valid options.

\subsection{Planning Model}
\label{sec:app_planning_model}

To plan trajectories without slow text decoding, we extend \oursvlm with a lightweight regression head trained under the official planning splits.

\noindent\textbf{Regression Head.}
The planning variant retains the full architecture of our method and attaches an MLP regression head to the final-layer hidden state at the last prompt token.
This head predicts six future waypoints alongside two auxiliary kinematic targets, current ego speed and yaw rate, estimated strictly from poses over the past 0.5\,s so no future information leaks into supervision.
Each target is normalized by a factor of 10 (in m, m/s, or deg/s), and its smooth-$\ell_1$ loss is combined with the next-token cross-entropy loss at weight 0.5.
At inference time, reading waypoints directly from this head requires only one forward pass, avoiding autoregressive coordinate decoding.

\noindent\textbf{Training and Ego-History Dropout.}
Because the QA model trains on nuScenes scenes that overlap with the official planning validation split, the planning model initializes directly from pretrained Qwen3.5 and RVT weights.
It is trained for 6{,}250 steps with group-balanced sampling on the official planning training splits described in \cref{sec:app_planning_protocol}.
During training, we remove the ego status, that is, the past trajectory, acceleration, speed, and yaw rate, from half of the planning prompts, leaving only the navigation command, so that one model plans both with and without ego status.

\section{Experimental Details}
\label{sec:app_exp}

This section extends \cref{sec:exp_setup} of the main paper with our baseline configurations in \cref{sec:app_baselines}, answer parsing and scoring protocols in \cref{sec:app_eval}, open-loop planning setup in \cref{sec:app_planning_protocol}, and transfer protocol to EventDrive in \cref{sec:app_eventdrive_protocol}.

\subsection{Compared Methods}
\label{sec:app_baselines}

We organize all baselines into three categories matching the main paper: general VLMs, driving VLMs, and event-based methods.
Every baseline receives the same marked inputs and question as our model, in the input format it supports.

\noindent\textbf{General VLMs.}
We benchmark leading general-purpose VLMs released within one year of evaluation, covering both API-hosted models (Gemini~3.8 Flash~\cite{gemini38}, GPT-6.1~\cite{gpt61}, DeepSeek-V4-Flash~\cite{deepseekv4}, and Kimi-K2.6~\cite{kimik26}) and open-weight models (Qwen3.5~\cite{qwen35}, Qwen3.8~\cite{qwen38}, Gemma-4~\cite{gemma4}, MiniCPM-V-4.7~\cite{minicpmv47}, Muse-Glimmer~\cite{museglimmer}, and GLM-4.6V-Flash~\cite{glm45v}).
All models are evaluated zero-shot with direct answering (thinking disabled or set to the minimum level) and greedy decoding where supported, using the same prompt format as our model.

\noindent\textbf{Driving VLMs.}
We evaluate four driving-specialized VLMs under the same zero-shot direct-answering protocol.
ReCogDrive~\cite{li2025recogdrive} is a reinforced cognitive vision-language framework for end-to-end autonomous driving, and Qwen-Drive~\cite{zhou2026qwendrive} is a Qwen-based driving foundation model whose VLM module we evaluate.
MiMo-Embodied~\cite{hao2025mimoembodied} is an embodied foundation model covering autonomous driving tasks, and Alpamayo2~\cite{alpamayo2} is a multi-camera driving VLM built on Qwen3-VL-32B whose backbone we evaluate on front-camera inputs.

\begin{table*}[t]
\centering
\caption{\textbf{Full comparison with existing methods.} Accuracy (\%) on the three parts of the evaluation set and on each question family of the test set. Inputs: \inV\ RGB frames, \inE\ events. Best in bold, second best underlined. $^\dagger$Does not follow the answer format of family \protect\familymark{famE}{5}.}
\label{tab:main_comparison_full}
\setlength{\tabcolsep}{3pt}
\renewcommand{\arraystretch}{1.08}
\footnotesize
\begin{tabularx}{\linewidth}{@{}l c *{9}{C}@{}}
\toprule
\rowcolor{tabhead}
 & & \multicolumn{3}{c}{\rgrp{Evaluation set}} & \multicolumn{6}{c}{\rgrp{Test set by question family}} \\
\cmidrule(lr){3-5}\cmidrule(l){6-11}
\rowcolor{tabhead}
\rhead{Method} & \rhead{Input} & \rhead{Clean} & \rhead{Real Adv.} & \rhead{Degraded} & \familymark{famA}{1} & \familymark{famB}{2} & \familymark{famC}{3} & \familymark{famD}{4} & \familymark{famE}{5} & \familymark{famF}{6} \\
\midrule
\tabcat{11}{catGen}{General VLMs}
Gemini 3.8 Flash~\cite{gemini38} & \inV & 57.3 & 53.8 & 51.2 & 68.7 & 58.8 & 51.0 & 62.7 & 20.4 & 79.8 \\
GPT-6.1~\cite{gpt61} & \inV & 56.4 & 49.7 & 43.9 & 67.9 & 53.4 & 61.0 & 64.1 & 23.1 & 71.0 \\
DeepSeek-V4-Flash~\cite{deepseekv4} & \inV & 41.3 & 42.2 & 35.5 & 39.4 & 48.4 & 30.2 & 47.5 & 18.9 & 72.2 \\
Kimi-K2.6~\cite{kimik26} & \inV & 38.3 & 36.1 & 32.8 & 48.3 & 43.4 & 38.4 & 58.0 & 21.3 & 70.0 \\
Qwen3.5-9B~\cite{qwen35} & \inV & 41.9 & 40.3 & 29.6 & 45.3 & 45.5 & 22.9 & 57.6 & 15.7 & 66.7 \\
Qwen3.5-27B~\cite{qwen35} & \inV & 35.7 & 34.6 & 30.6 & 45.3 & 41.6 & 25.4 & 50.8 & 13.5 & 73.8 \\
Qwen3.8-27B~\cite{qwen38} & \inV & 42.3 & 41.7 & 32.1 & 47.1 & 49.2 & 23.8 & 44.1 & 17.1 & 71.0 \\
Gemma-4-31B~\cite{gemma4} & \inV & 38.6 & 39.5 & 30.6 & 42.3 & 44.8 & 24.0 & 58.5 & 20.4 & 78.0 \\
MiniCPM-V-4.7~\cite{minicpmv47} & \inV & 36.8 & 39.1 & 33.6 & 47.3 & 42.0 & 30.1 & 55.5 & 24.1 & 69.6 \\
Muse-Glimmer~\cite{museglimmer} & \inV & 33.5 & 32.7 & 31.8 & 28.1 & 43.1 & 22.2 & 52.7 & 14.6 & 54.2 \\
GLM-4.6V-Flash~\cite{glm45v} & \inV & 27.2 & 33.4 & 26.9 & 41.7 & 32.1 & 24.5 & 39.2 & 20.4 & 76.8 \\
\midrule
\tabcat{11}{catDrive}{Driving VLMs}
ReCogDrive~\cite{li2025recogdrive} & \inV & 36.7 & 40.2 & 32.4 & 40.7 & 39.2 & 21.9 & 51.7 & 0.2$^\dagger$ & 68.8 \\
Qwen-Drive~\cite{zhou2026qwendrive} & \inV & 33.4 & 35.5 & 30.7 & 45.9 & 41.7 & 21.7 & 31.6 & 21.5 & 66.9 \\
MiMo-Embodied~\cite{hao2025mimoembodied} & \inV & 30.1 & 35.5 & 29.8 & 38.9 & 32.8 & 24.5 & 47.6 & 13.6 & 65.4 \\
Alpamayo2~\cite{alpamayo2} & \inV & 27.1 & 30.4 & 26.8 & 36.3 & 36.6 & 21.9 & 49.3 & 0.0$^\dagger$ & 57.9 \\
\midrule
\tabcat{11}{catEvent}{Event-based methods}
EventGPT-Plus~\cite{liu2025eventbench} & \inE & 24.1 & 23.9 & 24.3 & 45.2 & 32.4 & 22.0 & 43.6 & 0.0$^\dagger$ & 50.0 \\
EvQA~\cite{lou2025evqa} & \inE & 34.5 & 32.7 & 32.4 & 43.6 & 41.2 & 24.9 & 53.1 & 16.7 & 77.1 \\
EvQA~\cite{lou2025evqa} & \inV\,\inE & 39.4 & 41.6 & 28.8 & 45.2 & 45.4 & 23.6 & 52.9 & 14.5 & 83.9 \\
\midrule
\rowcolor{oursvar}
Ours (RGB) & \inV & \second{70.7} & 65.7 & 61.6 & 68.6 & \second{67.3} & 65.3 & 65.4 & \second{33.9} & \second{88.5} \\
\rowcolor{oursvar}
Ours (events) & \inE & 69.3 & \second{66.2} & \second{69.0} & \second{68.8} & 63.6 & \best{77.4} & \best{68.7} & 25.7 & 82.1 \\
\rowcolor{oursrow}
\textbf{Ours} & \inV\,\inE & \best{72.6} & \best{71.4} & \best{69.5} & \best{70.7} & \best{69.8} & \second{75.8} & \second{65.6} & \best{39.3} & \best{89.3} \\
\bottomrule
\end{tabularx}
\end{table*}

\noindent\textbf{Event-Based Methods.}
We compare with the only event-based VLMs whose code and weights are public, which represent the two ways prior work feeds events to a language model: as rendered event images and as frames reconstructed from events.
EventGPT-Plus~\cite{liu2025eventbench} pairs a CLIP ViT-L/14 event encoder with Qwen2.5-1.5B and reads events only.
Following its official pipeline, we partition the 0.5\,s window into eight segments, render the densest 25\,ms of each segment as a red-blue polarity image warped to the current RGB geometry with target marks overlaid, and take the highest-probability option letter for categorical questions (greedy decoding otherwise).
EvQA~\cite{lou2025evqa} converts events into grayscale frames via E2VID~\cite{rebecq2019e2vid} every 25\,ms, retaining reconstructions at $-0.375$, $-0.25$, $-0.125$, and 0\,s warped and marked identically for our base model Qwen3.5-9B~\cite{qwen35} either alone or jointly with RGB.
EventDrive-VLM~\cite{lu2026eventdrive} is not publicly released, so we compare with its reported results on the EventDrive benchmark, as described in \cref{sec:app_eventdrive_protocol}.

\subsection{Evaluation Protocol}
\label{sec:app_eval}

All methods are evaluated through a single pipeline: unified answer parsing, task-specific scoring, unweighted group aggregation, and target-visibility stratification.

\noindent\textbf{Answer Parsing.}
Baselines answer in many formats, so all methods share one lenient parser, and scores reflect the content of an answer more than its format.
The parser strips reasoning blocks and extracts answers from boxed or fenced regions when present.
For categorical questions, it reads the leading option letter or the final ``answer is X'' phrase.
For numeric questions, it extracts a standalone number on the first or last line, falling back to the first number in the response.
For trajectories, it extracts the final JSON array of six coordinates, converting tuples and dictionaries to lists.
On the raw outputs of all open-source models, this parser gives the same scores as stricter extraction rules.

\noindent\textbf{Metrics.}
Categorical questions are scored by accuracy, trajectories by L2 error, and numeric answers by whether their absolute error falls within the standard tolerances in \cref{tab:tolerances}.
Unparseable outputs are counted as incorrect.

\noindent\textbf{Aggregation.}
For each part of the evaluation set, we compute accuracy within every group and take the unweighted mean across groups so that all question types contribute equally regardless of sample count.
Family scores average over the groups of each family in the test set, and the test-set score of the main paper averages all six families.

\noindent\textbf{Visibility Levels.}
The main paper splits the evaluation set by how well the queried target can be seen in the current RGB frame, to test whether the gain of events grows as the frames lose the target.
The levels are computed from the box statistics after a $5\times5$ mean filter, independently of any model.
A target is \textit{invisible} if its box shows neither structure nor bright spots, with a 5th-to-95th percentile range below 15 and a standard deviation below 10, or if at least 80\% of its pixels are saturated.
The other targets are \textit{clear} or, between the two, \textit{partial}.

\subsection{Planning Protocol}
\label{sec:app_planning_protocol}

\begin{table*}[t]
\centering
\caption{\textbf{Evaluation set by dataset.} Accuracy (\%) of Ours (RGB) and Ours with event gain ($\Delta$), excluding trajectory groups.}
\label{tab:per_dataset}
\setlength{\tabcolsep}{3pt}
\renewcommand{\arraystretch}{1.08}
\footnotesize
\begin{tabularx}{\linewidth}{@{}l cc *{9}{C}@{}}
\toprule
\rowcolor{tabhead}
 & & & \multicolumn{3}{c}{\rgrp{Clean}} & \multicolumn{3}{c}{\rgrp{Real Adverse}} & \multicolumn{3}{c}{\rgrp{Degraded}} \\
\cmidrule(lr){4-6}\cmidrule(lr){7-9}\cmidrule(l){10-12}
\rowcolor{tabhead}
\rhead{Dataset} & \rhead{Groups} & \rhead{Questions} & \rhead{RGB} & \rhead{Ours} & \rhead{$\Delta$} & \rhead{RGB} & \rhead{Ours} & \rhead{$\Delta$} & \rhead{RGB} & \rhead{Ours} & \rhead{$\Delta$} \\
\midrule
M3ED & 5 & 680 & 57.0 & 64.3 & $+7.3$ & 57.0 & 62.8 & $+5.8$ & 50.4 & 64.0 & $+13.6$ \\
\rowcolor{tablestripe}
PEOD & 2 & 300 & 76.3 & 79.0 & $+2.7$ & 68.0 & 73.7 & $+5.7$ & 68.3 & 74.3 & $+6.0$ \\
DSEC & 2 & 120 & 88.6 & 82.1 & $-6.5$ & 71.2 & 76.1 & $+5.0$ & 76.8 & 76.1 & $-0.7$ \\
\rowcolor{tablestripe}
CoSEC & 2 & 138 & 81.2 & 77.3 & $-3.8$ & 79.6 & 85.8 & $+6.2$ & 67.3 & 71.7 & $+4.4$ \\
\bottomrule
\end{tabularx}
\end{table*}

\noindent\textbf{Settings.}
With ego status, the prompt supplies the 3\,s past ego trajectory, current acceleration, speed, yaw rate, and a navigation command, from which the ego status alone already predicts most of the future path~\cite{li2024egostatus}.
Without ego status, as evaluated in the main paper, the prompt supplies only the navigation command, requiring each planner to infer ego motion directly from visual and event streams.
This command is derived from the future path in the current ego frame: we locate the point at 30\,m of arc length within 6\,s for nuScenes and Argoverse~2, or at 50\,m within 10\,s for M3ED and DDD20, using the window endpoint if shorter.
The chord angle assigns turn left above $30^\circ$, turn right below $-30^\circ$, and go straight otherwise.

\noindent\textbf{Official Splits and Conditions.}
As listed in \cref{tab:planning_splits}, we re-split all waypoint and future-motion questions strictly along each dataset's official partitions so no nuScenes or Argoverse~2 validation scene enters training.
Real Adverse applies the evaluation-set criterion, capturing 804 of the 819 questions of the M3ED night sequence and 2,787 of the 4,992 DDD20 test questions (predominantly night or overexposed).
Degraded applies the six synthetic corruptions of the evaluation set to the remaining clean frames.

\noindent\textbf{Metrics.}
The main paper follows ST-P3~\cite{hu2022stp3}, averaging L2 error over all waypoints up to each horizon and then across 1, 2, and 3\,s.
Several prior planners instead report the error at exactly each horizon, following UniAD~\cite{hu2023uniad}.

\noindent\textbf{Retrained Planners.}
To compare fairly under identical data and inputs, every retrained baseline trains on our planning split with the same front-camera frames, identical test samples, and each training sample paired once with and once without ego status to match our ego-history dropout.
Each planner follows its official recipe and is evaluated at its final checkpoint.
Impromptu-VLA~\cite{chi2025impromptu} fine-tunes all weights of Qwen2.5-VL-3B on the current frame for one epoch using its nuScenes configuration.
FSDrive~\cite{zeng2025fsdrive} first pretrains future-frame generation 0.5\,s ahead on 200K pairs from our training sequences, then fine-tunes on four frames with this visual chain of thought.
PWM~\cite{zhao2025pwm} trains for 50K steps on four frames cropped to 7:4 and resized to 448$\times$256 with future-frame auxiliary video supervision.
Ego-MLP~\cite{li2024egostatus} takes the exact ego status provided in our with-ego-status prompt.

\noindent\textbf{Latency.}
To quantify what the event encoder and the regression head cost at inference, we measure the median latency on one GPU in bf16 at batch size 1 over 100 nuScenes and 100 M3ED samples without ego status, after ten warm-up runs, and decode text waypoints greedily with a KV cache.

\subsection{Transfer to EventDrive}
\label{sec:app_eventdrive_protocol}

To test whether our event-vision representations generalize beyond \ours, we fine-tune our trained models for one epoch on the EventDrive~\cite{lu2026eventdrive} training split using uniform sampling, one RGB frame, and its paired event histograms, and score them with the official scripts.
For grounding, training targets follow Qwen3.5's 0--1000 corner coordinate convention and predicted boxes are mapped back to pixel coordinates prior to official scoring.

\section{Additional Results}
\label{sec:app_results}

To substantiate the aggregate gains reported in the main paper, we dissect performance by model and dataset in \cref{sec:app_res_full} and by imaging condition in \cref{sec:app_res_conditions}.
We then establish cross-benchmark transfer on EventDrive in \cref{sec:app_res_eventdrive}, validate architectural optimality and event-stream robustness through extended ablations in \cref{sec:app_res_ablation}, complete the planning evaluation with ego status, published references, and latency in \cref{sec:app_res_planning}, and show qualitative comparisons across all six families in \cref{sec:app_res_qual}.

\subsection{Question Answering by Family and Dataset}
\label{sec:app_res_full}

\begin{table}[t]
\centering
\caption{\textbf{Motion versus single-frame questions.} Evaluation-set accuracy (\%) across its eight motion and three distance groups.}
\label{tab:gain_by_type}
\setlength{\tabcolsep}{3pt}
\renewcommand{\arraystretch}{1.08}
\footnotesize
\begin{tabularx}{\linewidth}{@{}l CCC@{}}
\toprule
\rowcolor{tabhead}
\rhead{Questions} & \rhead{Clean} & \rhead{Real Adv.} & \rhead{Degraded} \\
\midrule
\tabcat{4}{catDrive}{Motion}
\rowcolor{oursvar}
\quad Ours (RGB) & 65.5 & 62.0 & 57.9 \\
\rowcolor{oursrow}
\quad \textbf{Ours} & \best{70.1} & \best{68.9} & \best{68.0} \\
\midrule
\tabcat{4}{catEvent}{Single-frame distance}
\rowcolor{oursvar}
\quad Ours (RGB) & \best{84.5} & 75.5 & 71.4 \\
\rowcolor{oursrow}
\quad \textbf{Ours} & 79.3 & \best{78.0} & \best{73.6} \\
\bottomrule
\end{tabularx}
\end{table}

\revnew{We expand the main comparison in \cref{tab:main_comparison} with additional general VLMs and disaggregate evaluation-set performance across all four real-event datasets.}

\noindent\textbf{All Compared Models.}
\revnew{\Cref{tab:main_comparison_full} extends our evaluation with five additional general VLMs and breaks down all six test families.
Our model ranks first across all three imaging conditions and on four of the six families, while our event-only variant leads the remaining two families (ego motion and interaction, and traffic events) that depend directly on whole-scene dynamics.
Even against the strongest zero-shot baseline, Gemini~3.8 Flash, our model maintains a commanding 15 to 18 point lead across imaging conditions and outperforms every baseline on every family, confirming that event grounding unlocks motion reasoning that large RGB-only models fail to acquire.}

\noindent\textbf{Results by Dataset.}
\revnew{\Cref{tab:per_dataset} verifies that our gains hold across distinct physical event sensors and driving environments.
Under Real Adverse conditions, events consistently lift accuracy across every dataset by 5.0 to 6.2 points, and deliver up to a +13.6-point gain on degraded M3ED frames.
On Clean frames, events bring clear gains on motion-rich M3ED (+7.3) and PEOD (+2.7), whereas DSEC and CoSEC favor RGB because three of their four evaluation groups ask single-frame distances that clear appearance already resolves.
Once lighting deteriorates under Real Adverse conditions, however, events recover the lost object contours and turn both datasets into strong net gains.}

\subsection{Imaging Conditions}
\label{sec:app_res_conditions}

In the main paper, the gain from events grows steadily from Clean to Real Adverse and Degraded.
We trace this progression along three questions: which reasoning types benefit, how the gain holds across synthetic degradation types and severities, and whether it transfers to realistic degradations unseen during training.

\noindent\textbf{Motion versus Single-Frame Questions.}
\revnew{To separate dynamic motion cues from appearance recovery, \cref{tab:gain_by_type} splits the 11 accuracy-scored evaluation groups into eight temporal motion groups and three single-frame distance groups.
On motion questions, events deliver decisive gains under every condition, rising from +4.6 points on Clean to +10.1 on Degraded, which proves that event streams provide fine-grained temporal cues missing even from uncorrupted RGB frames.
On single-frame distance questions, events contribute specifically when frames degrade (+2.5 on Real Adverse and +2.2 on Degraded), recovering target contours where RGB loses contrast.}

\begin{table}[t]
\centering
\caption{\textbf{Accuracy under each synthetic degradation.} Accuracy (\%) on the Degraded part of the evaluation set, split by the degradation applied to the frames, with the events unchanged. Moderate and strong levels: low light $\times0.05$ and $\times0.01$, overexposure $\times30$ and $\times150$, motion blur 3\% and 8\% of the image width. Gain: Ours over Ours (RGB).}
\label{tab:degradation_types}
\setlength{\tabcolsep}{1.5pt}
\renewcommand{\arraystretch}{1.0}
\footnotesize
\begin{tabularx}{\linewidth}{@{}l CCC@{}}
\toprule
\rowcolor{tabhead}
 & \rhead{Ours (RGB)} & \rhead{Ours} & \rhead{Gain} \\
\midrule
\tabcat{4}{catGen}{Low light}
\quad moderate & 59.2 & 66.3 & $+7.1$ \\
\quad strong & 58.4 & 72.2 & $+13.8$ \\
\tabcat{4}{catDrive}{Overexposure}
\quad moderate & 68.1 & 70.9 & $+2.8$ \\
\quad strong & 60.5 & 73.4 & $+12.9$ \\
\tabcat{4}{catEvent}{Motion blur}
\quad moderate & 61.8 & 68.8 & $+7.0$ \\
\quad strong & 59.5 & 65.9 & $+6.4$ \\
\midrule
\rowcolor{oursrow}
\textbf{All six} & 61.6 & \textbf{69.5} & $+7.9$ \\
\bottomrule
\end{tabularx}
\end{table}

\noindent\textbf{Kind and Strength of Degradation.}
\revnew{Because the Degraded split distributes six corruptions across disjoint question subsets, \cref{tab:degradation_types} evaluates the within-row event gain separately for each corruption type and severity.
Events consistently outperform Ours (RGB) across all six settings by 2.8 to 13.8 points, confirming that our aggregate lead reflects broad robustness instead of a single corruption mode.
The sharpest gains emerge under severe illumination failure, reaching +13.8 under strong low light and +12.9 under strong overexposure.
Since Ours (RGB) is trained with identical degradations, these gains stem directly from the high dynamic range of events.}

\begin{table}[t]
\centering
\caption{\textbf{Synthetic versus realistic test-time degradation.} Accuracy (\%) on the questions of the Degraded part, with the frames degraded by the synthetic degradations of the evaluation set or by realistic ones calibrated to real night frames. Degradation is applied at test time only, all models are unchanged, and the events are not degraded.}
\label{tab:realistic_degradation}
\setlength{\tabcolsep}{3pt}
\renewcommand{\arraystretch}{1.0}
\footnotesize
\begin{tabularx}{\linewidth}{@{}l CC@{}}
\toprule
\rowcolor{tabhead}
\rhead{Method} & \rhead{Synthetic} & \rhead{Realistic} \\
\midrule
\tabcat{3}{catGen}{General VLMs}
Gemini 3.8 Flash~\cite{gemini38} & 51.2 & 58.7 \\
GPT-6.1~\cite{gpt61} & 43.9 & 52.5 \\
DeepSeek-V4-Flash~\cite{deepseekv4} & 35.5 & 37.6 \\
Kimi-K2.6~\cite{kimik26} & 32.8 & 34.0 \\
Qwen3.5-9B~\cite{qwen35} & 29.6 & 34.1 \\
Qwen3.5-27B~\cite{qwen35} & 30.6 & 30.7 \\
Qwen3.8-27B~\cite{qwen38} & 32.1 & 35.6 \\
Gemma-4-31B~\cite{gemma4} & 30.6 & 32.8 \\
MiniCPM-V-4.7~\cite{minicpmv47} & 33.6 & 33.1 \\
Muse-Glimmer~\cite{museglimmer} & 31.8 & 32.8 \\
GLM-4.6V-Flash~\cite{glm45v} & 26.9 & 27.1 \\
\midrule
\tabcat{3}{catDrive}{Driving VLMs}
ReCogDrive~\cite{li2025recogdrive} & 32.4 & 34.9 \\
Qwen-Drive~\cite{zhou2026qwendrive} & 30.7 & 30.3 \\
MiMo-Embodied~\cite{hao2025mimoembodied} & 29.8 & 28.9 \\
Alpamayo2~\cite{alpamayo2} & 26.8 & 26.9 \\
\midrule
\tabcat{3}{catEvent}{Event-based methods}
EventGPT-Plus~\cite{liu2025eventbench} & 24.3 & 24.3 \\
EvQA~\cite{lou2025evqa} (\inE) & 32.4 & 33.0 \\
EvQA~\cite{lou2025evqa} (\inV\,\inE) & 28.8 & 33.6 \\
\midrule
\rowcolor{oursvar}
Ours (RGB) & 61.6 & 63.6 \\
\rowcolor{oursvar}
Ours (events) & \second{69.0} & \best{69.0} \\
\rowcolor{oursrow}
\textbf{Ours} & \best{69.5} & \second{68.5} \\
\bottomrule
\end{tabularx}
\end{table}

\begin{table*}[t]
\centering
\caption{\textbf{Full results on the EventDrive benchmark.} Perception reports QA accuracy on DSEC, M3ED, and PKU-DAVIS-SOD. Understanding reports QA accuracy, grounding accuracy at IoU 0.6, and mIoU, while prediction and planning report speed and path accuracy alongside planning L2 error. Baseline numbers are taken from~\cite{lu2026eventdrive}, where $^*$ denotes instruction tuning on EventDrive.}
\label{tab:eventdrive_full}
\setlength{\tabcolsep}{3pt}
\renewcommand{\arraystretch}{1.08}
\footnotesize
\begin{tabularx}{\linewidth}{@{}l *{11}{C}@{}}
\toprule
\rowcolor{tabhead}
 & \multicolumn{3}{c}{\rgrp{Perception}} & \multicolumn{3}{c}{\rgrp{Understanding}} & \multicolumn{2}{c}{\rgrp{Prediction}} & \multicolumn{3}{c}{\rgrp{Planning}} \\
\cmidrule(lr){2-4}\cmidrule(lr){5-7}\cmidrule(lr){8-9}\cmidrule(l){10-12}
\rowcolor{tabhead}
\rhead{Method} & \rhead{DSEC} & \rhead{M3ED} & \rhead{PKU} & \rhead{QA} & \rhead{Acc@0.6} & \rhead{mIoU} & \rhead{Speed} & \rhead{Path} & \rhead{Speed} & \rhead{Path} & \rhead{L2 (m)}\,$\downarrow$ \\
\midrule
\tabcat{12}{catEvent}{Event-based}
EventGPT~\cite{liu2025eventgpt} & 51.40 & 54.97 & 52.25 & 38.78 & 5.49 & 8.24 & 27.84 & 65.44 & 28.99 & 76.08 & 11.42 \\
EventDrive-VLM~\cite{lu2026eventdrive} & 62.51 & 67.07 & 62.39 & 54.21 & 43.43 & 47.82 & 34.68 & 82.25 & 42.56 & 84.64 & 6.89 \\
\rowcolor{oursvar}
Ours (events) & \second{90.89} & \second{95.95} & \second{94.98} & \second{66.95} & 2.58 & 11.9 & \second{56.23} & \second{92.17} & \second{62.63} & \best{95.64} & \second{1.62} \\
\midrule
\tabcat{12}{catGen}{Frame-based}
LLaVA-1.6~\cite{liu2024llavanext} & 58.65 & 59.24 & 50.05 & 40.37 & 15.02 & 29.0 & 18.22 & 29.68 & 9.89 & 87.51 & 8.13 \\
LLaVA-OV-1.5~\cite{an2025llavaonevision15} & 80.81 & 86.35 & 72.42 & 61.62 & 2.91 & 12.5 & 14.38 & 83.91 & 56.51 & 58.50 & 9.19 \\
InternVL2.5~\cite{chen2024internvl25} & 78.42 & 83.41 & 75.86 & 60.02 & 0.29 & 2.5 & 39.72 & 86.41 & 12.52 & 73.34 & 10.19 \\
InternVL3~\cite{zhu2025internvl3} & 78.61 & 86.27 & 74.37 & 60.60 & 0.24 & 2.31 & 4.41 & 91.25 & 52.04 & 84.34 & 9.84 \\
Qwen2.5-VL~\cite{bai2025qwen25vl} & 77.71 & 76.92 & 62.46 & 49.98 & 63.35 & 60.11 & 8.47 & 81.64 & 39.32 & 87.41 & 8.78 \\
Qwen2.5-VL$^*$~\cite{bai2025qwen25vl} & 81.52 & 84.69 & 75.88 & 58.44 & 69.94 & 67.19 & 36.84 & 84.94 & 53.87 & 89.44 & 4.54 \\
\midrule
\tabcat{12}{catDrive}{Event + frame}
EventDrive-VLM~\cite{lu2026eventdrive} & 85.44 & 86.64 & 78.89 & 65.46 & \second{72.86} & \second{72.56} & 42.44 & 87.49 & 57.03 & 92.35 & 3.66 \\
\rowcolor{oursrow}
\textbf{Ours} & \best{94.34} & \best{98.28} & \best{97.28} & \best{72.16} & \best{84.53} & \best{75.1} & \best{57.08} & \best{93.24} & \best{73.63} & \second{95.06} & \best{1.28} \\
\bottomrule
\end{tabularx}
\end{table*}

\noindent\textbf{Unseen Realistic Degradations.}
\revnew{To verify that our robustness does not overfit training-time corruptions, \cref{tab:realistic_degradation} evaluates all models strictly at test time under three unseen degradations calibrated to real night footage (histogram-matched night with color cast, local glare over dark foregrounds, and radial ego blur).
Our model preserves a decisive lead over every external baseline, outperforming Gemini~3.8 Flash by +9.8 points and Ours (RGB) by +4.9 points.
Because Ours (events) reads no RGB frames, it stays invariant to unseen visual corruptions at 69.0\%, and our multimodal model remains virtually tied at 68.5\%, demonstrating that our gated fusion resists out-of-distribution RGB failure.}

\subsection{Generalization to EventDrive}
\label{sec:app_res_eventdrive}

\revnew{EventDrive~\cite{lu2026eventdrive} features distinct question formats, grounding tasks, and planning metrics, offering a strong test of cross-benchmark transfer.
As shown in \cref{tab:eventdrive_full}, fine-tuning for just one epoch allows our model to sweep every metric except planning path accuracy, where our event-only variant takes first place.
Relative to EventDrive-VLM, our model lifts perception accuracy by 8.9 to 18.4 points, raises grounding by 11.7 points, and cuts planning L2 error nearly threefold (3.66 to 1.28\,m), showing that our event-vision representations generalize cleanly beyond \ours.
Even our event-only variant beats multimodal EventDrive-VLM on every metric except grounding, where gray frames limit one-epoch box regression; keeping RGB lifts grounding to 84.53\%.}

\subsection{Further Ablations}
\label{sec:app_res_ablation}

\newcommand{\blockrow}[1]{\rowcolor{tablehead}\multicolumn{4}{@{}l}{\textbf{#1}}\\}
\begin{table}[t]
\centering
\caption{\textbf{Further ablations.} Accuracy (\%) on the evaluation set, where each row modifies one component of our model. Realistic degradations are calibrated to real night statistics.}
\label{tab:ablation_all}
\setlength{\tabcolsep}{3pt}
\renewcommand{\arraystretch}{1.0}
\footnotesize
\begin{tabularx}{\linewidth}{@{}l CCC@{}}
\toprule
\rowcolor{tabhead}
\rhead{Variant} & \rhead{Clean} & \rhead{Real Adv.} & \rhead{Degraded} \\
\midrule
\blockrow{Full schedule}
\rowcolor{oursrow}
\textbf{Ours} & 72.6 & 71.4 & 69.5 \\
\tabcat{4}{catDrive}{Fusion}
\quad w/ events on every frame & 71.6 & 71.2 & 68.1 \\
\quad w/ 32 query tokens & 71.7 & 71.9 & 69.6 \\
\quad w/ cross-attention & 72.7 & 71.4 & 69.7 \\
\tabcat{4}{catEvent}{Training}
\quad w/ twice the schedule & 72.1 & 70.3 & 69.4 \\
\quad w/ degraded events & 72.1 & 71.1 & 70.5 \\
\midrule
\blockrow{Half schedule}
\rowcolor{oursrow}
\textbf{Ours} & 67.4 & 65.8 & 62.4 \\
\tabcat{4}{catEvent}{Training}
\quad w/ realistic degradation & 67.9 & 65.1 & 61.2 \\
\tabcat{4}{catNeutral}{Data and inputs}
\quad w/o simulated data & 65.3 & 66.0 & 62.2 \\
\quad w/ one RGB frame & 66.6 & 65.6 & 61.8 \\
\tabcat{4}{catGen}{RGB only}
\rowcolor{oursvar}
\quad Ours (RGB) & 66.1 & 60.6 & 60.0 \\
\rowcolor{oursvar}
\quad w/ realistic degradation & 68.3 & 60.4 & 56.6 \\
\rowcolor{oursvar}
\quad w/ one RGB frame & 53.4 & 54.1 & 50.9 \\
\bottomrule
\end{tabularx}
\end{table}

Extending the half-schedule ablations in \cref{tab:ablation_fusion} of the main paper, \cref{tab:ablation_all} validates fusion capacity and event robustness at full schedule alongside training degradations, data sources, and frame counts at half schedule, while \cref{tab:ablation_probes} probes how our trained model uses event timing.

\noindent\textbf{Fusion Capacity and Schedule.}
\revnew{Under the full 12{,}500-step schedule in \cref{tab:ablation_all}, injecting events into every frame or doubling training to 25{,}000 steps yields no gain, confirming that current-frame injection suffices and our schedule converges cleanly.
Heavier fusion designs, including 32 event query tokens and per-frame gated cross-attention, perform within seed variance of our model (within 0.2 points) while adding per-frame attention and parameter overhead.
Our lightweight dual-scale fusion therefore matches far heavier architectures at minimal sequence and compute cost.}

\noindent\textbf{Robustness to Event Degradation.}
\revnew{Because real event cameras also lose sensitivity and emit background noise in low light, we evaluate both our default model and the jointly trained \textit{w/ degraded events} variant on an additional simultaneous event-and-frame degradation test (not shown as a separate column in \cref{tab:ablation_all}).
Even when trained strictly on clean events, our unmodified model drops by only 1.0 point (69.5 to 68.5), maintaining a +6.9-point lead over Ours (RGB).
Jointly degrading events during training recovers this 1.0-point gap and lifts Degraded accuracy to 70.5 in \cref{tab:ablation_all} with minor dips on Clean and Real Adverse, confirming that our default recipe achieves the best balance without relying on noise-free events.}

\begin{table}[t]
\centering
\caption{\textbf{Event perturbation probes.} Accuracy (\%) on the evaluation set when altering only the event stream at test time.}
\label{tab:ablation_probes}
\setlength{\tabcolsep}{3pt}
\renewcommand{\arraystretch}{1.0}
\footnotesize
\begin{tabularx}{\linewidth}{@{}l CC@{}}
\toprule
\rowcolor{tabhead}
\rhead{Events at test time} & \rhead{Clean} & \rhead{Real Adv.} \\
\midrule
\rowcolor{oursrow}
\textbf{Ours} (unchanged) & 72.6 & 71.4 \\
\midrule
\tabcat{3}{catEvent}{Altered events}
\quad 5\,ms bins shuffled within each step & 71.1 & 68.3 \\
\quad time-reversed & 62.3 & 58.5 \\
\quad removed (all zero) & 50.0 & 51.0 \\
\midrule
\rowcolor{oursvar}
Ours (RGB) & 70.7 & 65.7 \\
\bottomrule
\end{tabularx}
\end{table}

\noindent\textbf{Training Degradation.}
\revnew{At half schedule in \cref{tab:ablation_all}, our default synthetic frame degradation outperforms realistic night-calibrated degradation on both Real Adverse and Degraded while remaining within 0.5 points on Clean.
For Ours (RGB), switching to realistic degradation similarly lowers Degraded accuracy and leaves Real Adverse far below our event model trained with no frame degradation at all (65.0 in \cref{tab:ablation_fusion}).
Together, these results validate our synthetic training recipe and confirm that image augmentation cannot substitute for physical event sensing.}

\noindent\textbf{Data Sources and Frame Count.}
\revnew{Although the evaluation set contains only physical event recordings, adding calibrated simulated data from nuScenes and Argoverse~2 in \cref{tab:ablation_all} improves Clean accuracy by +2.1 points while matching real-only training on Real Adverse and Degraded, confirming zero sim-to-real penalty while supplying large-scale 3D and HD-map supervision.
Varying frame count exposes a sharp modality contrast: restricting Ours (RGB) to a single frame causes severe 6.5 to 12.7 point drops across all conditions, whereas our event model changes by under 0.8 points, proving that continuous events capture nearly all inter-frame motion carried by earlier RGB frames.}

\noindent\textbf{How the Model Uses Events.}
\revnew{To verify which temporal cues our trained model relies on, \cref{tab:ablation_probes} perturbs only the test-time event stream.
Reversing event time flips all motion directions and slashes accuracy by 10.3 points on Clean and 12.9 on Real Adverse, far exceeding intra-step 5\,ms bin shuffling (1.5 and 3.1 points), demonstrating primary reliance on cross-step temporal order with secondary sensitivity to sub-step timing.
Zeroing out events drops accuracy below Ours (RGB) by over 14 points, confirming genuine reliance on event features over RGB shortcuts.}

\subsection{Further Planning Results}
\label{sec:app_res_planning}

\begin{table}[t]
\centering
\caption{\textbf{Retrained planners with and without ego status.} Average L2 (m) over 1 to 3\,s as in ST-P3~\cite{hu2022stp3} on all uncorrupted test frames, combining Clean and Real Adverse frames on M3ED and DDD20. All methods are trained on our planning data with front-camera inputs and evaluated on the same samples.}
\label{tab:planning_retrained}
\setlength{\tabcolsep}{1pt}
\renewcommand{\arraystretch}{1.08}
\footnotesize
\begin{tabularx}{\linewidth}{@{}l *{8}{C}@{}}
\toprule
\rowcolor{tabhead}
 & \multicolumn{4}{c}{\rgrp{With ego status}} & \multicolumn{4}{c}{\rgrp{Without ego status}} \\
\cmidrule(lr){2-5}\cmidrule(l){6-9}
\rowcolor{tabhead}
\rhead{Method} & \rhead{nuS.} & \rhead{AV2} & \rhead{M3ED} & \rhead{DDD} & \rhead{nuS.} & \rhead{AV2} & \rhead{M3ED} & \rhead{DDD} \\
\midrule
Impromptu~\cite{chi2025impromptu} & \second{0.40} & \second{0.53} & \second{0.43} & \second{0.65} & 2.26 & 2.40 & 1.89 & 6.18 \\
FSDrive~\cite{zeng2025fsdrive} & 1.99 & 2.29 & 2.47 & 5.60 & 2.08 & 2.31 & 2.52 & 6.12 \\
PWM~\cite{zhao2025pwm} & 0.82 & 0.94 & 0.80 & 1.92 & \second{0.84} & \second{1.01} & \second{0.79} & \second{4.82} \\
\midrule
\rowcolor{oursrow}
\textbf{Ours} & \best{0.39} & \best{0.50} & \best{0.38} & \best{0.57} & \best{0.73} & \best{0.89} & \best{0.65} & \best{4.43} \\
\bottomrule
\end{tabularx}
\end{table}

\begin{table}[t]
\centering
\caption{\textbf{Open-loop planning comparison on nuScenes.} L2 error (m) is averaged over waypoints up to each horizon. Published results serve as references under differing model sizes and training data, while $^\dagger$ marks planners retrained on our data with identical inputs. Best in bold and second best underlined per block. Cam.\ denotes camera views, and UniAD without ego status follows~\cite{li2024egostatus}.}
\label{tab:planning_nuscenes_full}
\setlength{\tabcolsep}{2.5pt}
\renewcommand{\arraystretch}{1.0}
\footnotesize
\begin{tabularx}{\linewidth}{@{}l cc CCCC@{}}
\toprule
\rowcolor{tabhead}
 & & & \multicolumn{4}{c}{\rgrp{L2 (m)}\,$\downarrow$} \\
\cmidrule(l){4-7}
\rowcolor{tabhead}
\rhead{Method} & \rhead{Cam.} & \rhead{Ego} & \rhead{1\,s} & \rhead{2\,s} & \rhead{3\,s} & \rhead{Avg.} \\
\midrule
\tabcat{7}{catNeutral}{Ego status only}
AD-MLP~\cite{zhai2023admlp} & -- & \byes & 0.33 & 0.48 & 0.66 & 0.49 \\
Ego-MLP$^\dagger$~\cite{li2024egostatus} & -- & \byes & 0.14 & 0.35 & 0.68 & 0.39 \\
\midrule
\tabcat{7}{catGen}{With ego status}
PWM~\cite{zhao2025pwm} & 1 & \byes & 0.20 & 0.38 & \best{0.65} & 0.41 \\
PWM$^\dagger$ & 1 & \byes & 0.42 & 0.80 & 1.23 & 0.82 \\
ExploreVLA~\cite{sheng2026explorevla} & 1 & \byes & 0.28 & 0.40 & \best{0.65} & 0.44 \\
Impromptu-VLA$^\dagger$~\cite{chi2025impromptu} & 1 & \byes & \best{0.14} & \best{0.36} & 0.71 & \second{0.40} \\
\rowcolor{oursvar}
Ours (RGB) & 1 & \byes & 0.17 & 0.38 & 0.67 & 0.41 \\
\rowcolor{oursrow}
\textbf{Ours} & 1 & \byes & \second{0.16} & \second{0.37} & \second{0.66} & \best{0.39} \\
\midrule
\tabcat{7}{catEvent}{Without ego status}
UniAD~\cite{hu2023uniad} & 6 & \bno & 0.59 & 1.01 & 1.48 & 1.03 \\
OmniDrive~\cite{wang2025omnidrive} & 6 & \bno & 1.15 & 1.96 & 2.84 & 1.98 \\
PWM~\cite{zhao2025pwm} & 1 & \bno & \second{0.41} & \second{0.75} & \second{1.17} & \second{0.78} \\
PWM$^\dagger$ & 1 & \bno & 0.44 & 0.82 & 1.27 & 0.84 \\
Impromptu-VLA$^\dagger$~\cite{chi2025impromptu} & 1 & \bno & 1.34 & 2.24 & 3.19 & 2.26 \\
\rowcolor{oursvar}
Ours (RGB) & 1 & \bno & \best{0.39} & \second{0.75} & 1.22 & 0.79 \\
\rowcolor{oursrow}
\textbf{Ours} & 1 & \bno & \best{0.39} & \best{0.71} & \best{1.09} & \best{0.73} \\
\bottomrule
\end{tabularx}
\end{table}

Complementing the main paper's without-ego-status evaluation, we complete our planning study across five dimensions: same-data comparisons with and without ego status, published nuScenes benchmarks under both ST-P3 and UniAD metrics, highway robustness, and inference latency.

\noindent\textbf{Retrained Planners with and without Ego Status.}
\revnew{Under identical planning data, front-camera inputs, and all uncorrupted test frames in \cref{tab:planning_retrained}, our planner ranks first on every dataset in both settings.
With ego status, our model leads Impromptu-VLA, PWM, and FSDrive across all four datasets.
Without ego status, the advantage widens markedly: single-frame Impromptu-VLA degrades severely on nuScenes (2.26\,m) and DDD20 (6.18\,m), whereas our planner recovers ego motion from continuous events to rank first on every benchmark.}

\noindent\textbf{Published Results on nuScenes.}
\revnew{\Cref{tab:planning_nuscenes_full} situates our front-camera planner alongside published methods and ego-status baselines on nuScenes under the ST-P3 metric.
With ego status, our planner attains the lowest average error in its block at 0.39\,m, outperforming all single-camera planners while matching Ego-MLP.
Without ego status, our model ranks first at every horizon (0.73\,m average), surpassing single-camera PWM as well as the six-camera surround-view planners UniAD and OmniDrive, demonstrating that events narrow the gap to multi-camera systems.}

\begin{table}[t]
\centering
\caption{\textbf{Open-loop planning on nuScenes at single horizons.} L2 error (m) at each exact horizon as in UniAD~\cite{hu2023uniad}, unlike the averaged L2 of the main paper. Best in bold, second best underlined. Cam.: number of cameras.}
\label{tab:planning_uniad}
\setlength{\tabcolsep}{2.5pt}
\renewcommand{\arraystretch}{1.0}
\footnotesize
\begin{tabularx}{\linewidth}{@{}l cc CCCC@{}}
\toprule
\rowcolor{tabhead}
 & & & \multicolumn{4}{c}{\rgrp{L2 (m)}\,$\downarrow$} \\
\cmidrule(l){4-7}
\rowcolor{tabhead}
\rhead{Method} & \rhead{Cam.} & \rhead{Ego} & \rhead{1\,s} & \rhead{2\,s} & \rhead{3\,s} & \rhead{Avg.} \\
\midrule
\tabcat{7}{catGen}{With ego status}
UniAD~\cite{hu2023uniad} & 6 & \byes & 0.48 & 0.96 & 1.65 & 1.03 \\
Doe-1~\cite{zheng2024doe1} & 1 & \byes & 0.50 & 1.18 & 2.11 & 1.26 \\
Epona~\cite{zhang2025epona} & 1 & \byes & 0.61 & 1.17 & 1.98 & 1.25 \\
UniUGP~\cite{lu2025uniugp} & 1 & \byes & 0.58 & 1.14 & 1.95 & 1.23 \\
\rowcolor{oursvar}
Ours (RGB) & 1 & \byes & \second{0.24} & \second{0.72} & \second{1.48} & \second{0.81} \\
\rowcolor{oursrow}
\textbf{Ours} & 1 & \byes & \best{0.23} & \best{0.70} & \best{1.43} & \best{0.79} \\
\midrule
\tabcat{7}{catEvent}{Without ego status}
\rowcolor{oursvar}
Ours (RGB) & 1 & \bno & \best{0.52} & 1.22 & 2.13 & 1.29 \\
\rowcolor{oursrow}
\textbf{Ours} & 1 & \bno & \best{0.52} & \best{1.21} & \best{2.10} & \best{1.28} \\
\bottomrule
\end{tabularx}
\end{table}

\begin{table}[t]
\centering
\caption{\textbf{Planning on DDD20 with ego status.} Average L2 (m) as in ST-P3~\cite{hu2022stp3}. Constant velocity repeats the last ego motion.}
\label{tab:planning_ddd20}
\setlength{\tabcolsep}{3pt}
\renewcommand{\arraystretch}{1.0}
\footnotesize
\begin{tabularx}{\linewidth}{@{}l CCC@{}}
\toprule
\rowcolor{tabhead}
\rhead{Method} & \rhead{Clean} & \rhead{Real Adv.} & \rhead{Degraded} \\
\midrule
Constant velocity & 1.22 & 1.24 & 1.22 \\
\midrule
\rowcolor{oursvar}
Ours (RGB) & \second{0.78} & \second{0.47} & \second{0.73} \\
\rowcolor{oursrow}
\textbf{Ours} & \best{0.75} & \best{0.43} & \best{0.72} \\
\bottomrule
\end{tabularx}
\end{table}

\noindent\textbf{Errors at Single Horizons.}
\revnew{Because several front-camera world models report exact single-horizon errors instead of cumulative averages, \cref{tab:planning_uniad} evaluates planners under the UniAD metric.
With ego status, our planner ranks first at every horizon (0.79\,m average), substantially outperforming six-camera UniAD (1.03\,m) and the front-camera world models Doe-1~\cite{zheng2024doe1}, Epona~\cite{zhang2025epona}, and UniUGP~\cite{lu2025uniugp} (1.23 to 1.26\,m).
Even without ego status, our model reaches 1.28\,m, matching them despite their ego inputs.}

\noindent\textbf{Highway Driving on DDD20.}
\revnew{High-speed highway driving on DDD20 poses the hardest test for visual velocity estimation, where events yield their largest without-ego-status gain in \cref{tab:planning_nuscenes} (cutting Degraded error from 6.22 to 3.53\,m).
Even when ego status is provided in \cref{tab:planning_ddd20}, our planner cuts error well below constant-velocity extrapolation and outperforms Ours (RGB) under all three conditions, reaching 0.43\,m on Real Adverse.}

\noindent\textbf{Latency.}
\revnew{As shown in \cref{tab:latency}, our recurrent event encoder takes 48.4\,ms per sample, running over $6\times$ faster than the four-frame E2VID reconstruction of EvQA while adding only 47.4\,ms of end-to-end latency over Ours (RGB).
Regressing all six waypoints in one pass yields a total latency of 160.7\,ms, a $23\times$ speedup over autoregressive text decoding while retaining multimodal reasoning.}

\subsection{Qualitative Results}
\label{sec:app_res_qual}

\begin{table}[t]
\centering
\caption{\textbf{Planning latency.} Median single-GPU time (ms) per sample, with each row measured independently. The planning head regresses all waypoints in one pass, while text decoding generates coordinates sequentially.}
\label{tab:latency}
\setlength{\tabcolsep}{3pt}
\renewcommand{\arraystretch}{1.0}
\footnotesize
\begin{tabularx}{\linewidth}{@{}l CCC@{}}
\toprule
\rowcolor{tabhead}
\rhead{Stage} & \rhead{EvQA} & \rhead{Ours (RGB)} & \rhead{Ours} \\
\midrule
\tabcat{4}{catNeutral}{Components}
\quad Event encoding & -- & -- & 48.4 \\
\quad E2VID reconstruction & 300.7 & -- & -- \\
\quad Input embedding & 61.0 & 34.5 & 36.9 \\
\quad Language model prefill & \multirow{2}{*}{3,753} & 77.7 & 76.5 \\
\quad Planning head & & 0.3 & 0.3 \\
\midrule
\tabcat{4}{catNeutral}{Total}
\quad Waypoints from the head & -- & 113.3 & \textbf{160.7} \\
\quad Waypoints as text & 4,107 & 3,761 & 3,756 \\
\bottomrule
\end{tabularx}
\end{table}

\newcommand{\suppqual}[2]{%
\begin{figure*}[p]
\centering
\IfFileExists{assets/supp/qual_#1.pdf}{\includegraphics[width=\linewidth]{assets/supp/qual_#1.pdf}}{\figplaceholder{Qualitative results: #2}{0.8\textheight}}
\caption{\textbf{Qualitative results on #2.} Each card shows the current frame, the preceding events, an abridged question with its ground truth (GT), and the predictions of the compared methods and our model.}
\label{fig:qual_#1}
\end{figure*}}
\suppqual{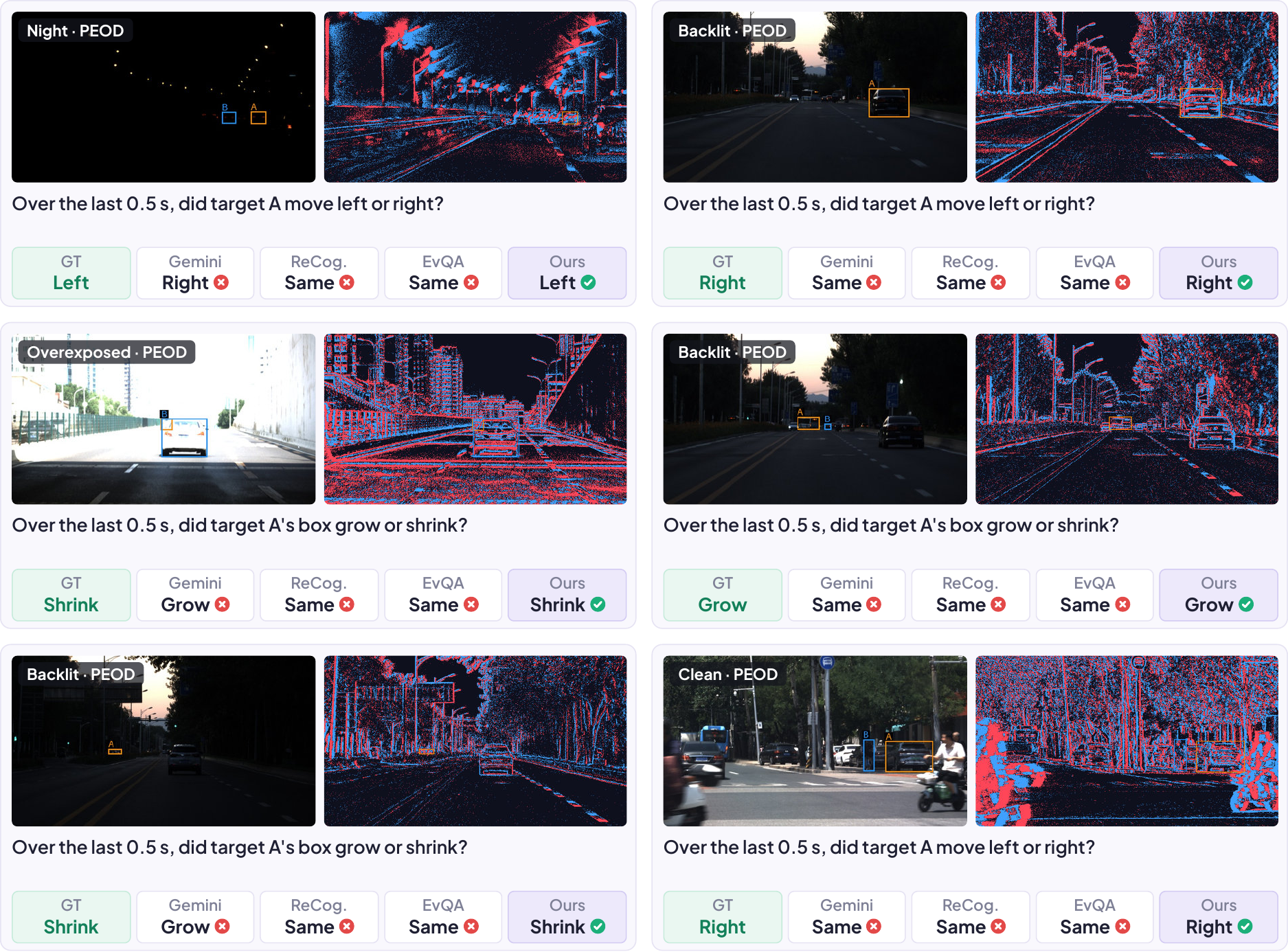}{2D object motion}
\suppqual{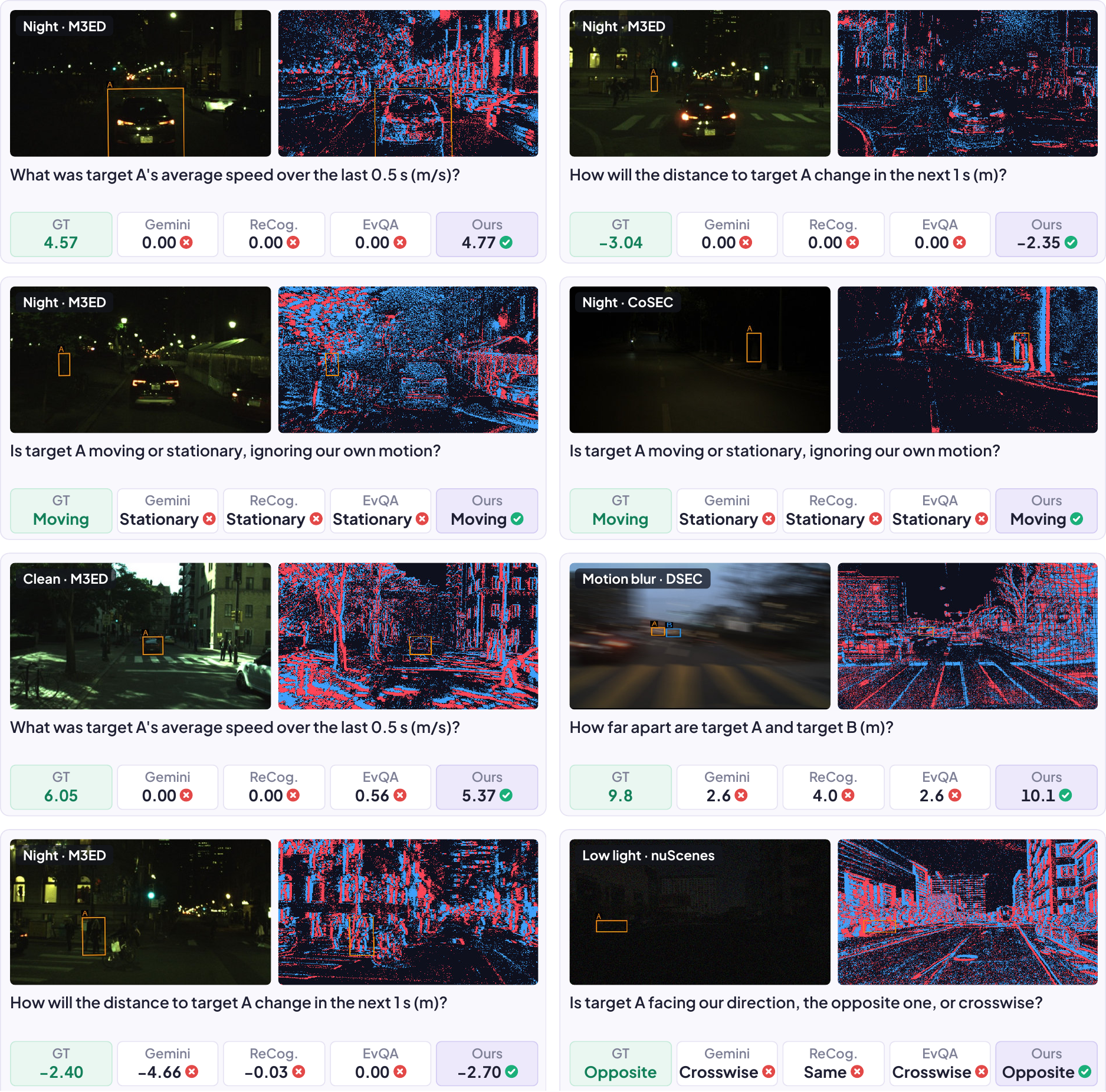}{3D object state}
\suppqual{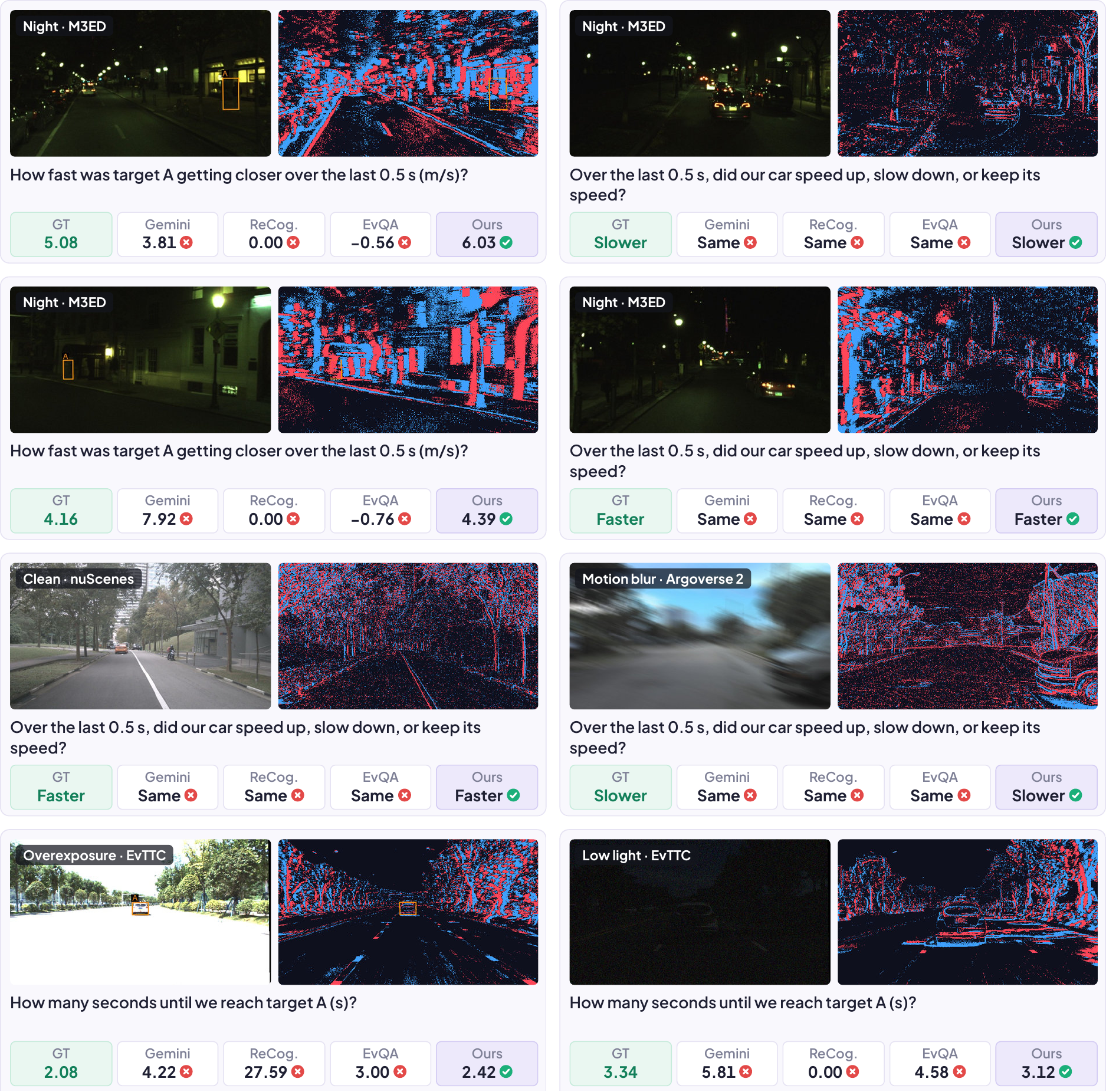}{ego motion and interaction}
\suppqual{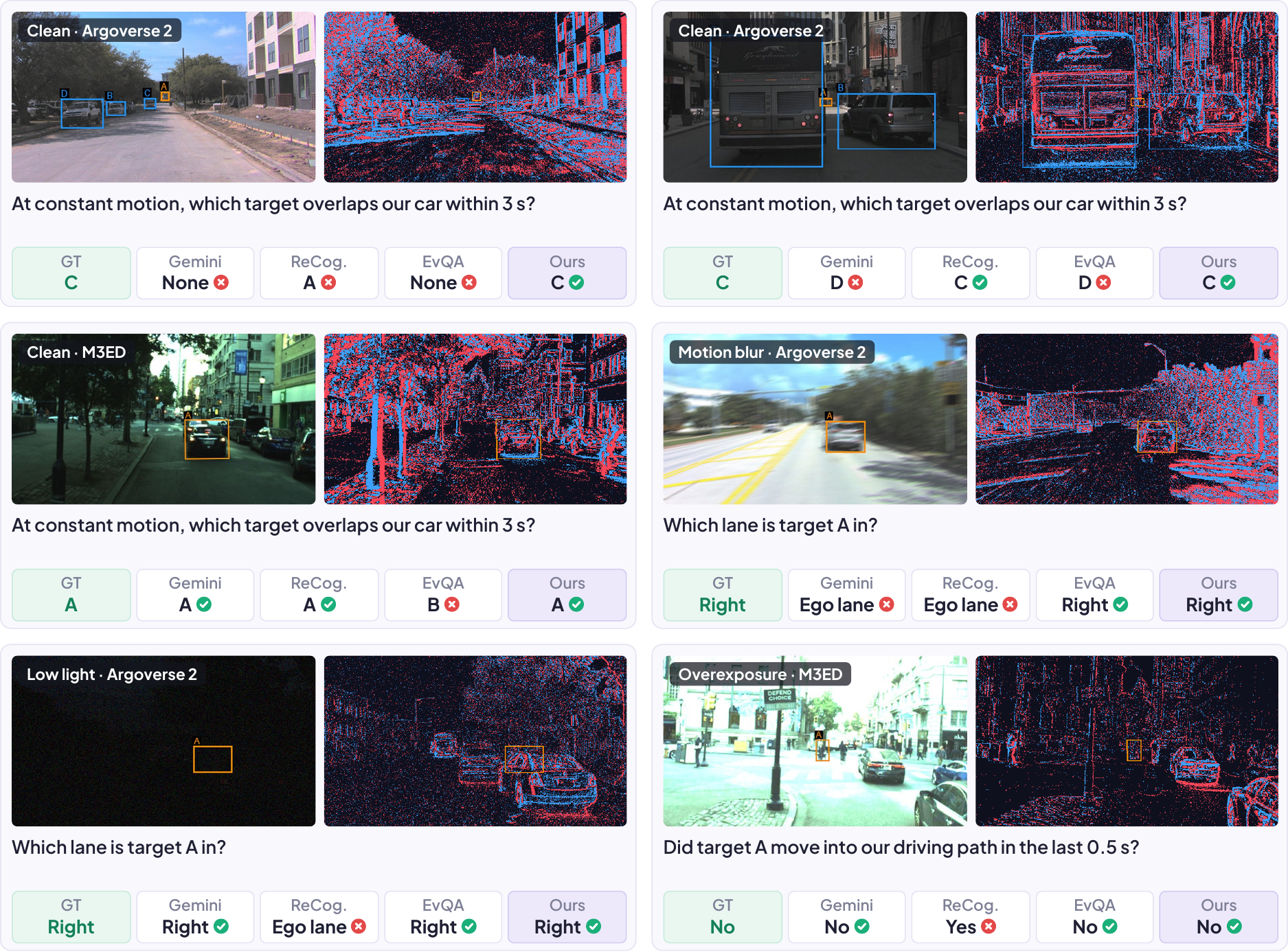}{traffic events}
\suppqual{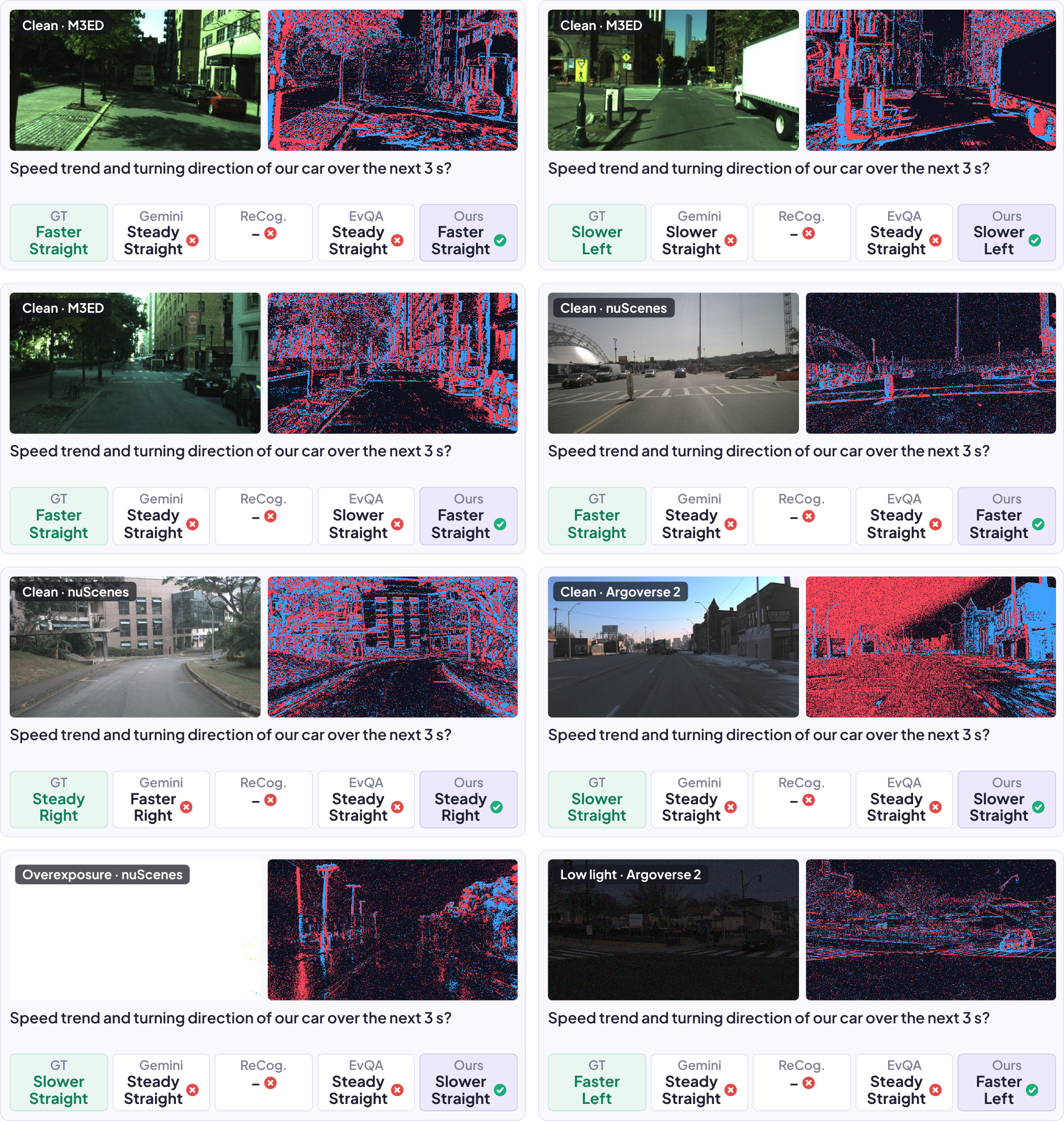}{ego planning}
\suppqual{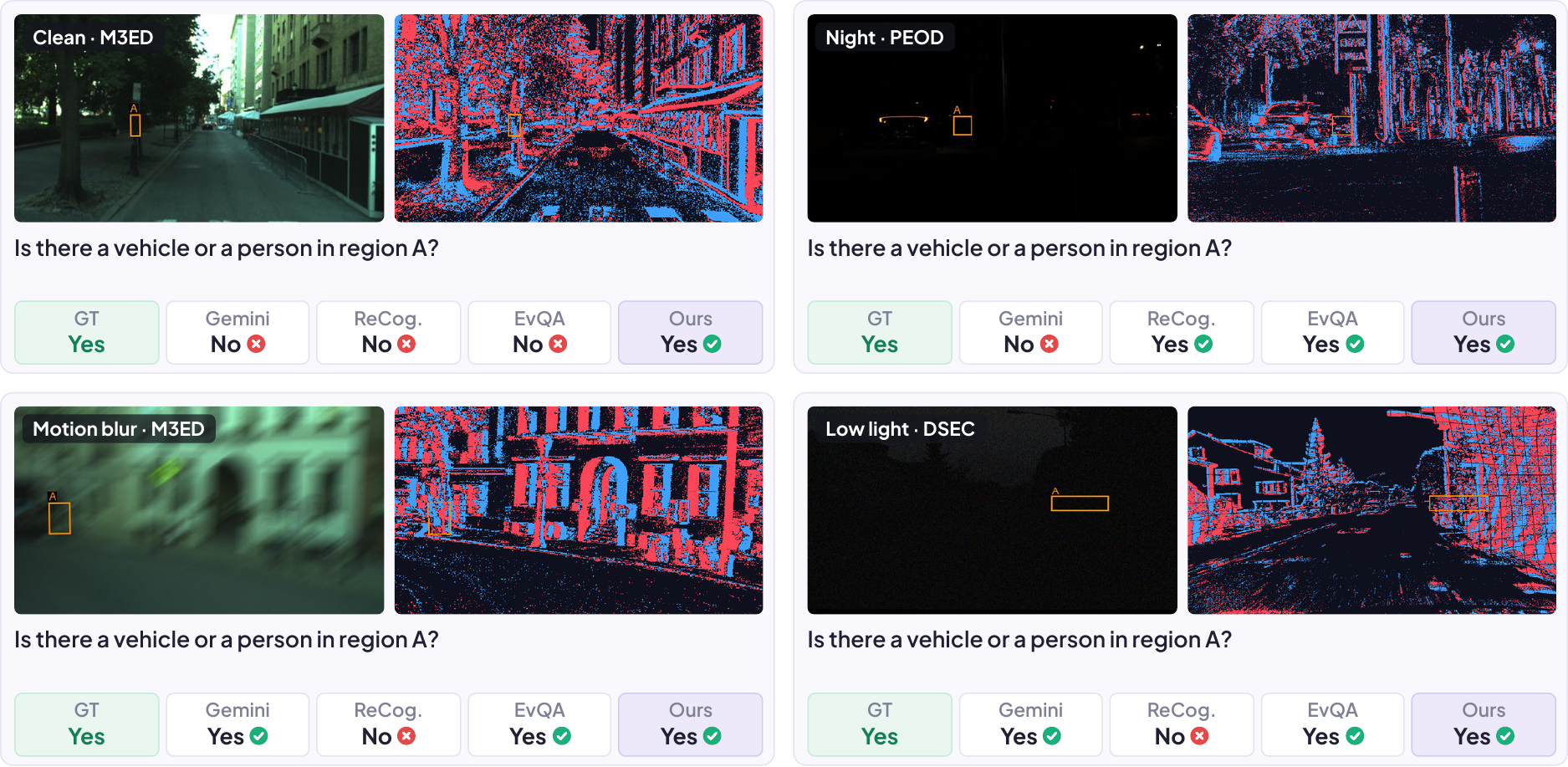}{hard-to-see targets}
\begin{figure*}[p]
\centering
\includegraphics[width=0.49\linewidth]{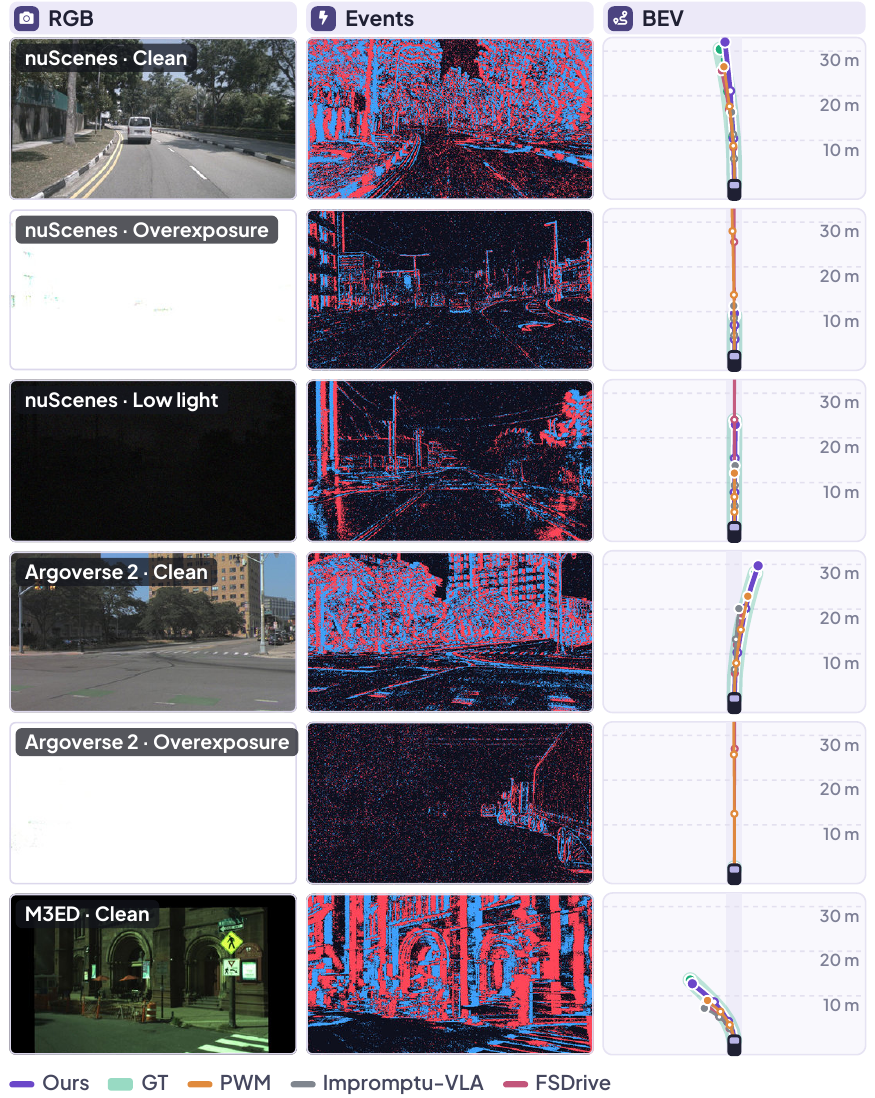}\hfill
\includegraphics[width=0.49\linewidth]{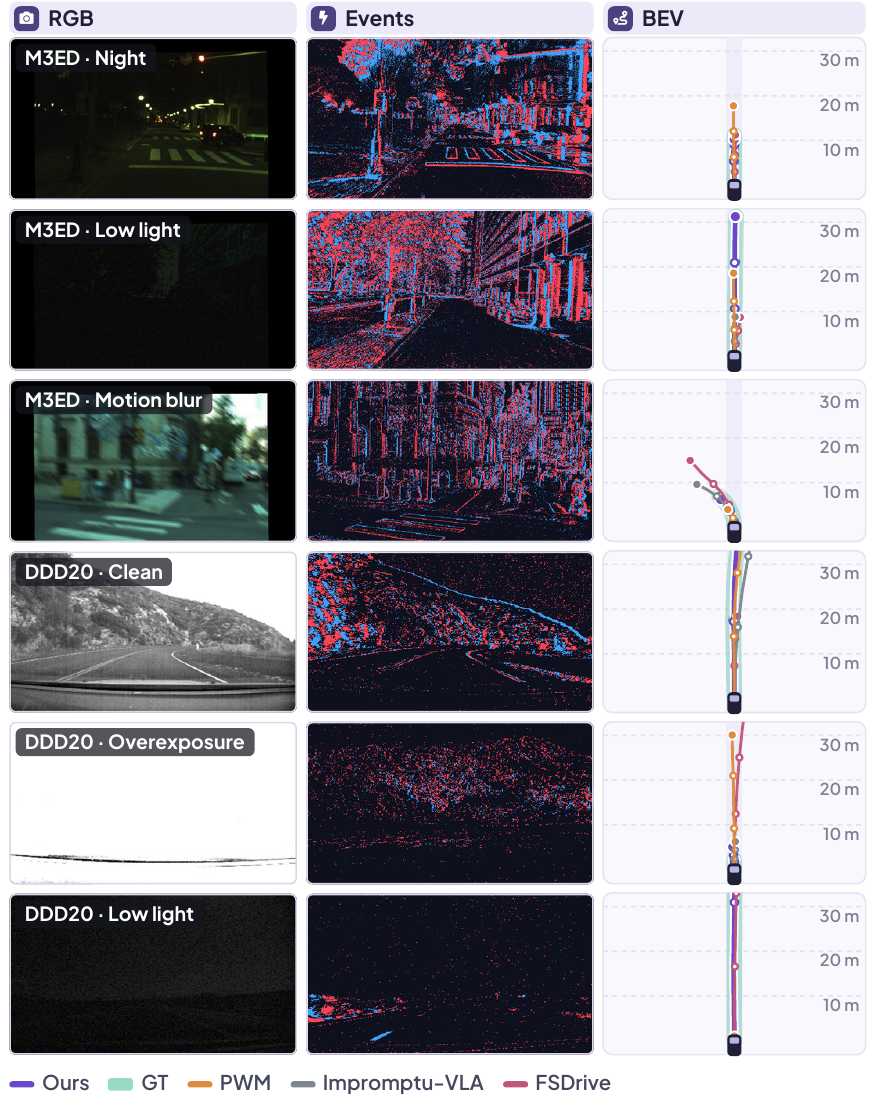}
\caption{\textbf{Further planning results without ego status.} Each row shows the front-camera frame, the events, and the bird's-eye-view trajectories on nuScenes and Argoverse~2 (left) and on the real event recordings of M3ED and DDD20 (right).}
\label{fig:qual_planning}
\end{figure*}

\Cref{fig:qual_famA,fig:qual_famB,fig:qual_famC,fig:qual_famD,fig:qual_famE,fig:qual_famF} present qualitative comparisons across all six families on clean, degraded, and real adverse frames where our model succeeds while compared methods fail, and \cref{fig:qual_planning} shows additional planning trajectories.

\section{Limitations and Public Resources}
\label{sec:app_limitations}

\noindent\textbf{Limitations.}
Following standard practice, we evaluate planning open-loop on recorded driving logs, as closed-loop evaluation with event streams would require a real-time event simulator.
\ours focuses on the front camera shared across all eight source datasets, and extending the benchmark to surround-view rigs would capture lateral and rear interactions.
Finally, because every label is derived from source ground truth, answer precision is bounded by annotation quality, which we mitigate using dead-zone thresholds above each dataset's label noise floor.

\noindent\textbf{Public Datasets.}
We build on DSEC~\cite{gehrig2021dsec} and DSEC-3DOD~\cite{dsec3dod}, M3ED~\cite{chaney2023m3ed} with Pi3DET~\cite{pi3det} annotations, PEOD~\cite{peod}, EvTTC~\cite{sun2025evttc}, DDD20~\cite{hu2020ddd20}, CoSEC~\cite{peng2024cosec}, nuScenes~\cite{caesar2020nuscenes}, Argoverse~2~\cite{wilson2021argoverse2}, and EventDrive~\cite{lu2026eventdrive}, each used in accordance with its research license.

\noindent\textbf{Public Implementations.}
We use Qwen3.5~\cite{qwen35}, RVT~\cite{gehrig2023rvt}, v2e~\cite{hu2021v2e}, and E2VID~\cite{rebecq2019e2vid}, together with the official code and weights of all compared methods.

\clearpage
{
    \small
    \bibliographystyle{ieeenat_fullname}
    \bibliography{main}
}

\end{document}